\documentclass[10pt,twocolumn,letterpaper]{article}
\ifdefined\pdfminorversion
\fi
\usepackage[T1]{fontenc}
\usepackage[pagenumbers]{cvpr}
\usepackage{amsmath,amssymb,graphicx,booktabs,array}
\usepackage[pagebackref,breaklinks,colorlinks,allcolors=black]{hyperref}
\usepackage[capitalize]{cleveref}
\newcommand{\methodname}{JaCA}

\title{The Answer Lies Within: Inferring Hidden Physics from \\a World Model's Own Jacobian}
\author{%
  Chenxu Zhang\textsuperscript{1,*}, Yirui Yuan\textsuperscript{1,*},
  Chenyang Zheng\textsuperscript{1,*}, Wolin Liang\textsuperscript{1},\\
  Chen Li\textsuperscript{2}, Zhanpeng Jin\textsuperscript{1},
  Yang Gao\textsuperscript{1}\\[5pt]
  {\normalsize\textsuperscript{1}\,South China University of Technology
    \qquad\textsuperscript{2}\,Tianjin University of Technology}\\[2pt]
  {\small\textsuperscript{*}Equal contribution and shared first authorship.}%
}
\hypersetup{%
  pdftitle={The Answer Lies Within: Inferring Hidden Physics from a World Model's Own Jacobian},
  pdfauthor={Chenxu Zhang, Yirui Yuan, Chenyang Zheng, Wolin Liang, Chen Li, Zhanpeng Jin, Yang Gao}
}
\usepackage{pgfplots,pgfplotstable}
\usepgfplotslibrary{groupplots,statistics}
\pgfplotsset{compat=1.18}
\usepackage{algorithm,algpseudocode}
\begin{document}
\maketitle
\begin{abstract}
Latent world models plan by predicting action outcomes, but in a new environment, physical properties such as mass and friction cannot be read from images, and predictions degrade. Existing adaptation methods can raise planning success without reliably using evidence from the current environment. We ask what a world model lacks. Analyzing trained models, we find that it lacks conditions, not laws: adjusting only the environment condition of a frozen predictor is comparable to retraining it and recovers the error reduction obtained with the true physical parameters, and the model's own local response to the condition indicates how to correct it. JaCA uses the model's Jacobian with respect to an environment latent to turn each prediction residual into a linear constraint, aggregates the constraints into a closed-form Gaussian estimate, and conditions the full nonlinear predictor on it. Training through this inference shapes the model's sensitivities for identification, without a separate context encoder or physical labels. The resulting adaptation is order-invariant and improves as evidence accumulates. Across Reacher, Two-Puck, PushT, and PointMaze, JaCA reaches mean planning success of 58.2\% and 60.5\% with two and four interactions, exceeding the strongest baseline by 7.9 and 9.6 points, respectively. With four interactions on Reacher, it recovers 96.6\% of the prediction gain available with known physics.
\end{abstract}
\section{Introduction}
\label{sec:intro}

\begin{figure}[t]
  \centering
  \includegraphics[width=\linewidth]{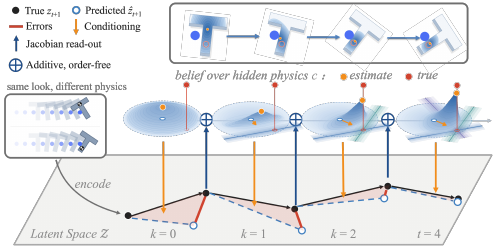}
  \vspace{-1.5em}
  \caption{\textbf{Adaptation as physical inference.}
  Visually identical environments can differ in hidden physics, such as the centre of mass.
  \methodname{} reads each interaction through the world model's own Jacobian and adds it to a closed-form belief over the physical variable.
  As evidence accumulates, the belief sharpens and the prediction error shrinks.}
  \label{fig:teaser}
  \vspace{-1em}
\end{figure}

World models let embodied agents predict the consequences of candidate actions before acting~\cite{worldmodels,planet,dreamer}. Planning in a new environment requires accounting for latent conditions---such as mass, friction, and damping---that may not be identifiable from a single image~\cite{hamrick2016inferring,galileo,physicalworld}. Visually similar scenes can therefore produce different action outcomes, and a world model deployed in a new environment must adapt from limited interaction~\cite{uposi,rma,cadm}.

\begin{figure*}[t]
  \centering
  \includegraphics[width=\textwidth]{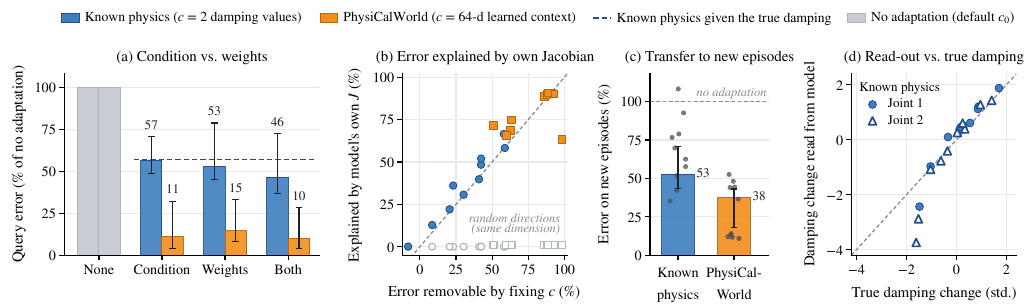}
  \vspace{-1.5em}
  \caption{\textbf{A frozen world model lacks conditions, not laws} (Reacher).
(a)~Query error relative to no adaptation; dashed: LeWM with true damping.
(b)~Per environment, error removed by fitting $c$ vs.\ error explained along
the model's own Jacobian; gray: random directions.
(c)~Error on held-out episodes after the calibration-fitted correction.
(d)~Read-out vs.\ true damping change (LeWM).}
  \label{fig:missing}
  \vspace{-1em}
\end{figure*}

Recent work adapts world models by encoding interaction histories, updating
model parameters at test time, or optimizing an environment latent variable
from interactions~\cite{physicalworld,adajepa,jepattt,t2z,wmlan}. They improve planning using a context encoder or iterative updates of weights or latents.
This raises our research question: \emph{\textbf{Does a world model in a
new environment lack the laws or the conditions, and if the latter, can the
model itself tell us how to find them?}} We examine trained predictors
directly (\cref{fig:missing}). Adjusting only a few condition values of a
frozen predictor matches retraining the whole predictor. The model's local
response to the condition also indicates which change of condition accounts
for an observed deviation; the correction read out along it transfers to new
trajectories in the same environment and agrees with the true physical change.
The model lacks conditions, not laws, and already contains the knowledge to find them.

Our core insight is that \textbf{a world model contains the means to update its own environment belief} (\cref{fig:teaser}). Its condition sensitivity indicates how observed motion should update this belief. Viewed as posterior inference, this is no coincidence: environments share one
family of dynamics and differ only in the belief over the condition, and that
belief is updated through the model's own likelihood. We introduce
\methodname{}, which uses the model's own Jacobian to turn each interaction's
prediction residual into a linear constraint on the condition, aggregates the
constraints in closed form, and conditions the full nonlinear predictor on the
estimate. Unlike a separately learned context encoder, \methodname{} lets the
world model's own sensitivities determine what each interaction means; unlike
iterative optimization, it lets the evidence alone set the size of the update. Unlike both, it shapes the predictor itself, rather than an auxiliary network or an optimizer, to make the environment identifiable.

We evaluate JaCA on Reacher, Two-Puck, PushT, and PointMaze. With two and four interactions, it raises mean planning success by 7.9 and 9.6 points over
the strongest baseline, PhysiCalWorld, and achieves the highest success
on Reacher, Two-Puck, and PointMaze at both budgets. Our contributions are:
\begin{itemize}
\item We show that, in a new environment, a world model lacks conditions, not
  laws: its own sensitivity to the condition already indicates how to correct it.
\item We ground this insight in posterior inference and introduce
  \methodname{}, which aggregates Jacobian-derived constraints in closed form
  and trains the model the way it is read.
\item Across four visual dynamics tasks, JaCA uses two and four interactions to
  improve mean planning success over the strongest baseline by 7.9 and 9.6
  points, respectively, and recovers 96.6\% of the known-physics prediction gain on
  Reacher with four interactions.
\end{itemize}

\section{Missing Conditions, Not Laws}
\label{sec:missing}
A world model can mispredict in a new environment for two reasons: its
learned laws of motion no longer hold, or they hold but the model does not
know the current conditions. The former calls for changing the model; the
latter only for telling it which environment it is in. Which does a world
model lack?

\subsection{Problem Setup}
\label{sec:formulation}
We consider a family of environments that obey the same physical laws but
differ in properties such as mass, friction, or damping. Let $\xi$ denote
these properties: they are fixed across the trajectories of a given
environment and unobserved at test time.

At time $t$, the agent observes $o_t$, takes action $a_t$, and receives
$o_{t+1}$. The world model encodes observations as $z_t=E_\phi(o_t)$. Let
$x_t$ contain the encoded observation history up to time $t$ together with
the corresponding actions (including $a_t$), and let the prediction target be
$y_t=z_{t+1}$. The predictor uses an environment condition $c$ to account for
why the same input $x_t$ can lead to different outcomes in different
environments~\cite{cadm,cavia}:
\begin{equation}
  \hat y_t=f_\phi(x_t,c).
  \label{eq:conditioned-predictor}
\end{equation}

At test time, the agent observes $K$ transitions
$D_K=((x_1,y_1),\ldots,(x_K,y_K))$ in a new environment, with $D_0=()$
denoting the empty calibration sequence. With the model
parameters $\phi$ fixed, the task is to infer an environment condition
$\hat c_K$ from $D_K$ and use it to predict on another trajectory from the
same environment, $\hat y_q=f_\phi(x_q,\hat c_K)$. The query outcome $y_q$ is
held out for evaluation. When $K=0$, the model uses a reference condition
$c_0$ (notation in Appendix~A).

\subsection{Empirical Analysis}
\label{sec:observations}
We study two predictors in Reacher, a planar two-joint arm controlled by
joint torques. Its environments look identical and differ only in the
damping of the two joints. The first predictor is LeWM~\cite{lewm} conditioned on the
two damping values. The second is the PhysiCalWorld~\cite{physicalworld} predictor conditioned
on a 64-dimensional context, which we fit directly to observed transitions.
In each test environment, we fit on calibration trajectories and measure
one-step prediction error on held-out query trajectories. Full details are
in the appendix.

\textbf{Observation 1: Adjusting only the condition reduces prediction error
in a new environment.}
Given the same calibration data, we adjust only the environment condition,
only the predictor weights, or both. On LeWM, the three yield query errors of
57\%, 53\%, and 46\% of the unadapted error; supplying the true damping
directly also gives 57\%. On PhysiCalWorld, they yield 11\%, 15\%, and 10\%
(\cref{fig:missing}a). In these test environments, adjusting the condition
of a frozen predictor removes a substantial share of the prediction error.
This raises a question: can the predictor itself tell how the condition
should change?

\textbf{Observation 2: The predictor's local response reads out condition
corrections that transfer to new trajectories.}
For each calibration interaction, we compute the residual at the reference
condition, $r_i=y_i-f_\phi(x_i,c_0)$, and the Jacobian $J_i$ of the
prediction with respect to the condition. For a candidate correction
$\Delta c$, $J_i\Delta c$ describes how that prediction would change with the
condition. We fit a single shared $\Delta c$ so that $J_i\Delta c$ explains
the residual of each interaction as well as possible.

\Cref{fig:missing}b compares two error fractions: the error removed by
fitting the condition directly (horizontal axis) and the error explained
through the model's own local Jacobian (vertical axis). On LeWM, the local
Jacobian explains 37\% of the error on average, while fitting the condition
removes 32\%; on PhysiCalWorld, the two are 79\% and 78\%. Random directions
of the same dimension explain only 0.03\% and 1.1\%. The predictor's local
response to the condition thus supplies directions that account for the
observed deviations.

We next ask whether these directions carry condition information that can be
reused within the same environment. We fix the $\Delta c$ obtained from
calibration trajectories and predict independent query trajectories from the
same environment with $c_0+\Delta c$; query outcomes are used only for
scoring. Query error falls to 53\% and 38\% of the unadapted error for LeWM
and PhysiCalWorld, respectively (\cref{fig:missing}c). For LeWM, the
condition coordinates have a physical meaning, so we can check the read-out
correction against the true damping: the estimated change broadly agrees with
the true one (\cref{fig:missing}d).

In a new environment, the model mainly lacks the condition, and its own local response already points to the correction, even though nothing in its training asked for this read-out. This raises two questions: can we run the predictor in reverse to infer the condition from multiple interactions, and can we train it so that this inference becomes reliable?

\section{Reading the Condition from the Model}
\label{sec:insight}
A world model learns how environment conditions determine the outcomes of
actions; the same knowledge, run in reverse, can infer the current
condition from observed outcomes.

\subsection{Core Insight}
\label{sec:core-insight}
Our core insight is that \textbf{the conditional dynamics learned by a world model
can be used in reverse to infer environment conditions.} Through the model's
local response to the condition on each interaction, different prediction
residuals become constraints on one and the same condition correction. This
echoes human physical intuition: Hamrick \etal{} show that people infer the
relative mass of blocks from observed motion by imagining how a tower would
fall under different masses \cite{hamrick2016inferring}.

Take Reacher as an example. For an action that mainly drives the first
joint, if the joint turns more slowly than predicted, the model's local
response indicates that raising the first joint's damping explains the
deviation, while the second joint's damping barely matters. Another action,
mainly driving the second joint, informs only the second joint's damping.
A single interaction constrains only the directions it excites, as in system identification~\cite{ljung1999,hjalmarsson2009}; but both
interactions occur on the same arm with the same damping, and together they
determine the full condition correction. Indeed, as \cref{fig:missing}c
shows, a correction estimated from calibration interactions also reduces
prediction error on independent trajectories from the same environment.

Building on this insight, we use the Jacobian of each interaction to turn
its prediction residual into a constraint on the environment condition,
combine these constraints into a single shared correction, and return the
corrected condition to the same world model to predict new interactions.

\subsection{Inference from the Model Itself}
\label{sec:inference}
Let $x$ be the query input, $c$
a latent variable describing the current environment, and $\phi_0$ the
parameters of the pretrained dynamics model. In the ideal setting, the
model parameters stay fixed during interaction, and the model updates its
belief about the current environment,
$\pi_K := p_{\phi_0}(\cdot\mid x,D_K)$, using the joint likelihood of the
new calibration transition $(x_K,y_K)$ via Bayesian conditioning~\cite{sarkka2013}:
\begin{equation}
\begin{gathered}
  \phi_K=\phi_0,\quad
  \pi_0(dc)=p_{\phi_0}(dc\mid x),\\
  \pi_K(dc)\propto p_{\phi_0}(x_K,y_K\mid c,x,D_{K-1})\,\pi_{K-1}(dc).
\end{gathered}
\label{eq:posterior}
\end{equation}
Assume the model correctly describes the data-generating distribution, and
that given $(x,c)$ the conditional mean of $Y$ is $f_{\phi_0}(x,c)$,
independent of $D_K$. Under squared loss, the optimal prediction is then the
posterior predictive mean
\begin{equation}
  m_K=\mathbb E[Y\mid x,D_K]=\int f_{\phi_0}(x,c)\,\pi_K(dc).
  \label{eq:posterior-mean}
\end{equation}
All environments share the same dynamics function $f_{\phi_0}$, and
environmental differences are captured by the latent $c$. Interactive
adaptation is realized by updating the posterior $\pi_K$ over $c$, with the
update rule set by the evidence likelihood of the fixed model. These two
points correspond, respectively, to the two observations in
\cref{sec:missing} on what adaptation changes and where its update rule
comes from.

Let $Y$ and any prediction $\hat y_K$ based on $(x,D_K)$ be square
integrable. By the orthogonality of conditional expectation,
\begin{equation}
  \mathbb E\|Y-\hat y_K\|^2
  =\underbrace{\mathbb E\|Y-m_K\|^2}_{\mathcal R_K}
  +\underbrace{\mathbb E\|\hat y_K-m_K\|^2}_{\mathcal E_K}.
  \label{eq:utilization}
\end{equation}
Given the prediction target and the interaction-collection mechanism,
$\mathcal R_K$ is the minimum risk attainable from $(x,D_K)$, and $\mathcal E_K$ is
the excess risk incurred by using $\hat y_K$, with $\mathcal E_K=0$ if and only if
$\hat y_K=m_K$ almost surely. \Cref{eq:posterior,eq:posterior-mean} give the
ideal update and prediction that attain this minimum risk (see Appendix~B).
\section{JaCA}
\label{sec:method}
\begin{figure*}[t]
\centering
\includegraphics[width=\textwidth]{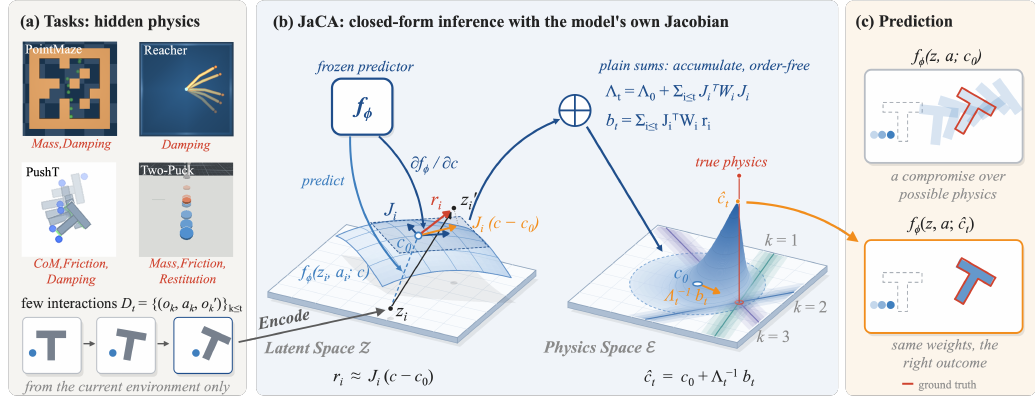}
\vspace{-1.5em}
\caption{\textbf{Overview of JaCA.}
(a)~Look-alike environments differ in hidden physics.
(b)~The frozen predictor turns each residual $r_i$, via its Jacobian $J_i$, into a linear constraint on $c$; the constraints are summed and solved in closed form for $\hat c_K$.
(c)~Conditioned on $\hat c_K$, the same predictor gives the correct outcome.}
\label{fig:jaca}
\vspace{-1em}
\end{figure*}

Turning our core insight
into a method requires two things: computing an estimate of the condition
from multiple interactions, and making the model's knowledge readable in
this way. JaCA (Jacobian Context Aggregation) addresses each in turn
(\cref{fig:jaca}).

\subsection{Inferring the Physical Variable}
\label{sec:physical-variable}
The predictor takes a condition $c\in\mathbb R^p$ as input, and its weights
$\phi$ stay frozen at deployment. A reference condition $c_0$, learned
jointly with the model, gives the prediction made without knowledge of the
current environment.

The posterior in \cref{eq:posterior} is generally intractable. JaCA treats
the calibration inputs as given and uses the observed outcomes through
their prediction residuals. To relate these residuals to the condition, we
expand the predictor to first order around $c_0$:
\begin{equation}
  r_i:=z'_i-f_\phi(z_i,a_i;\,c_0)\;\approx\;J_i\,(c-c_0),
  \label{eq:constraint}
\end{equation}
The residual $r_i$ is what the model has yet to explain; the Jacobian
$J_i$ is the model's own answer to how the outcome would change if the
condition were different. Each interaction thus places one linear
constraint on $c$. A single constraint speaks only to the directions that
interaction excites and cannot determine $c$ on its own. We seek the $c$
that best satisfies all constraints at once while staying at $c_0$ along
directions no interaction has touched. With a prior
$c\sim\mathcal N(c_0,\Lambda_0^{-1})$ and noise precision $W_i$ for the
$i$-th interaction, the maximum a posteriori estimate under this
linearized conditional observation model is
\begin{equation}
  \hat c_K=\arg\min_{c}\;\tfrac12\|c-c_0\|_{\Lambda_0}^2
  +\tfrac12\sum_{i\le K}\bigl\|r_i-J_i(c-c_0)\bigr\|_{W_i}^2 ,
  \label{eq:objective}
\end{equation}
with the closed-form solution
\begin{equation}
\begin{gathered}
  \hat c_K=c_0+\Lambda_K^{-1}b_K,\qquad
  b_K=\sum_{i\le K}J_i^\top W_i\,r_i,\\
  \Lambda_K=\Lambda_0+\sum_{i\le K}J_i^\top W_iJ_i .
\end{gathered}
\label{eq:aggregation}
\end{equation}
For positive-definite $W_i$, the linearized likelihood identifies $c$ if and only if the vertically stacked Jacobians $J_1,\ldots,J_K$ have full column rank (see Appendix~B).
$b_K$ indicates the direction of the accumulated residual signal; $\Lambda_K$ records how firmly
the interactions have pinned down each direction. Since the linearized
posterior is Gaussian, $\hat c_K$ is also its mean, and the read-out is a
belief $\tilde{\pi}_K := \mathcal N(\hat c_K,\Lambda_K^{-1})$ under the linearized
conditional observation model.

\Cref{eq:aggregation} has the classical linear-Gaussian form of an
extended-Kalman-filter measurement update linearized at
$c_0$~\cite{sarkka2013}, the same local linearization that underlies
linearized-Laplace prediction~\cite{immer2021} and Bayesian regression on
learned features~\cite{alpaca}; what differs is that $r_i$ and $J_i$ come
neither from a given physical model nor from a separately learned feature
network, but from $f_\phi$ itself. $\hat c_K$ thus lives in the space the
predictor uses to tell environments apart, and whatever alignment is
needed is imposed on the predictor itself (\cref{sec:training}).
Solving in closed form also removes the loss incurred by the solver: $k$
steps of gradient descent on \cref{eq:objective} from $c_0$ recover only a
fraction $1-(1-\eta\lambda_j)^k$ of the correction along each
eigendirection $(\lambda_j,v_j)$ of $\Lambda_K$. Weakly excited directions
lag behind, while stability requires $\eta<2/\lambda_{\max}$, which grows
with the evidence, so no fixed step size serves all numbers of
interactions; \cref{eq:aggregation} is the $k\to\infty$ limit.

\textbf{What the belief records.}
Because $\Lambda_K$ and $b_K$ are sums of terms all taken at $c_0$, the
read-out is order invariant; it returns $c_0$ without evidence; an
interaction with small $J_i$ adds little to either sum and barely moves
the estimate, whatever its residual; and $\Lambda_K$ only grows, so the
belief only sharpens. \Cref{sec:environment-inference} evaluates the inferred conditions and predictions.
To see what error remains, let $c^\ast$ be the condition that best
explains the environment, $z'_i=f_\phi(z_i,a_i;c^\ast)+\varepsilon_i$, so
that $r_i=J_i(c^\ast-c_0)+\rho_i+\varepsilon_i$ with remainder
$\rho_i=O(\|c^\ast-c_0\|^2)$. Then exactly:
\begin{equation}
  \hat c_K-c^\ast=\Lambda_K^{-1}\Lambda_0(c_0-c^\ast)
  +\Lambda_K^{-1}\textstyle\sum_{i\le K}J_i^\top W_i(\rho_i+\varepsilon_i).
  \label{eq:error-decomp}
\end{equation}
The prior term vanishes as $\Lambda_K$ grows, and for independent noise of
precision $W_i$ the $\varepsilon$ part has covariance
$\preceq\Lambda_K^{-1}$ (see Appendix~B). The $\rho$ part need not vanish: more
interaction drives the error toward a floor set by how far $f_\phi$
departs from linear in $c$, not to zero.

\subsection{Prediction and Training}
\label{sec:training}
For prediction and planning, JaCA rolls out the full nonlinear predictor
$f_\phi(z,a;\,\hat c_K)$ using the mean $\hat c_K$ of $\tilde{\pi}_K$ as the
condition. The planner is unchanged. This plug-in prediction is a first-order
approximation to the predictive mean under $\tilde{\pi}_K$,
$\int f_\phi(z,a;\,c)\,\tilde{\pi}_K(dc)$, obtained by expanding the predictor
around $\hat c_K$ and averaging the linear term, which vanishes (see Appendix~B).

Following episodic meta-learning~\cite{maml,cavia,alpaca}, the model is trained the way it is used. For each training environment we
draw two disjoint sets of interactions from separate episodes: a support
set $S$ yields $\hat c_S$ through \cref{eq:aggregation}, and a query set
$Q$ supervises predictions conditioned on it,
\begin{equation}
  \mathcal L=\mathbb E_{\xi}\,\mathbb E_{S,Q}
  \sum_{q\in Q}\bigl\|y_q-f_\phi(q;\hat c_S)\bigr\|^2 .
  \label{eq:loss}
\end{equation}
Gradients flow through \cref{eq:aggregation}; the support size is
randomized, and no physical parameter labels are used. Because $\hat c_S$
depends on $\phi$ through the Jacobians, \cref{eq:loss} asks two things of
the model: that it predict accurately when conditioned on $c$, and that
its sensitivity at $c_0$ suffice to identify $c$ from a few interactions.
The second requirement is absent from ordinary conditional prediction. The
Jacobian is not a by-product of training here; it is what training shapes. Training supplies no new knowledge of the environment; it makes the knowledge the predictor already has readable.
See Appendices~A.2 and A.3 for pseudocode and architecture.


\section{Experiments}\label{sec:experiments}
We first test how training and evidence aggregation shape the condition read out by JaCA. We then vary the support budget to measure how quickly prediction improves, and evaluate whether a short support sequence improves closed-loop control.

\subsection{Basic Setup}\label{sec:setup}

\noindent\textbf{Tasks.} We evaluate Reacher (joint damping), Two-Puck (ball masses, restitution, and friction), PushT (center of mass and friction), and PointMaze (mass and damping). These hidden variations span articulated motion, collisions, contact, and navigation, testing condition inference across different forms of dynamics.

\noindent\textbf{Baselines.} LeWM predicts without test-time adaptation. JEPA-TTT and AdaJEPA update model parameters, while PhysiCalWorld maps interactions to a condition through a context encoder. JaCA instead keeps the predictor fixed and infers its condition using the predictor's own Jacobian. For prediction, we additionally evaluate a model supplied with the true physical parameters, labeled \emph{Known physics}.

\subsection{Ablations and Evidence Aggregation}\label{sec:environment-inference}
The closed-form update assigns each interaction a contribution through the condition Jacobian. We test how training shapes this read-out, how it responds to low-information transitions, and how complementary interactions constrain a weakly observed direction. Additional ablations on the inference solver, relinearization at $\hat{c}_K$, the condition dimension $p$, and the prior and noise precisions $(\Lambda_0, W_i)$ are reported in Appendix~C.

\begin{figure}[!t]\centering
\includegraphics[width=\linewidth]{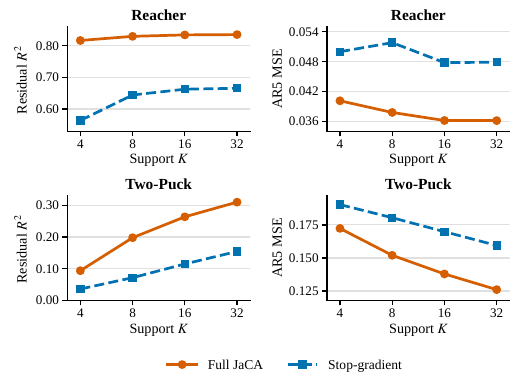}
\caption{Effect of differentiable inference training. Query-residual explanation and five-step autonomous prediction error, averaged over 300 queries and three support draws; support budgets are $K=4,8,16,32$.}\label{fig:jacobian-fidelity}
\end{figure}

\noindent\textbf{Training through inference improves transfer.} Stop-gradient retains JaCA's condition inference but detaches its output during training. The predictor still receives the direct query-loss gradient; only the path through inference is removed. Initialization, data, support draws, and the ten-epoch budget are matched. 

We measure transfer by the held-out residual explained by the Jacobian correction ($R^2$), and five-step prediction accuracy from one real frame (AR5). Both use 300 queries per task and three support draws.

Full JaCA explains more of the held-out residual and produces more accurate autonomous rollouts at every support budget (\cref{fig:jacobian-fidelity}). Yet the stop-gradient variant, whose Jacobian is never trained for the read-out, already explains 56--67\% of the held-out residual on Reacher, and its $R^2$ rises with K on both tasks, as Sec. 2 suggests. Training through inference sharpens this read-out: on Two-Puck at K = 32, residual $R^2$ approximately doubles, from 0.15 to 0.31. Both variants use the same inference, so the gain comes from improved predictor readability. Additional diagnostics appear in Appendix~C.

\begin{figure}[!t]\centering
\includegraphics[width=\linewidth]{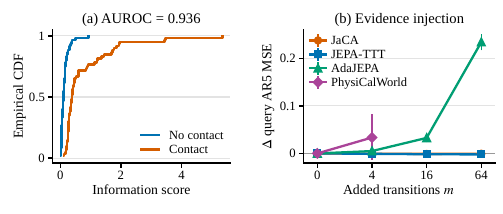}
\caption{PushT evidence selection. (a) Information scores of matched contact and no-contact transitions. (b) Query-error change after adding low-information transitions to four informative ones, with paired 95\% intervals.}\label{fig:evidence-pusht}
\end{figure}

\noindent\textbf{Visible motion need not provide useful evidence.} In PushT, a moving pusher can leave the T-block stationary without contact. We pair them with transitions that move the block, matching pusher displacement within episodes. Across 60 pairs from ten configurations, the information score $s_i=\operatorname{tr}(J_i^\top W_iJ_i)$ separates the groups with AUROC 0.936, while displacement alone remains near chance (\cref{fig:evidence-pusht}a). The model's sensitivity therefore reflects more than the amount of visible pusher motion.

To test the consequence for aggregation, we fix four informative transitions and append up to 64 no-contact transitions from the same configuration. Query error is measured on 117 independent windows. JaCA's error remains stable even when the added low-information transitions outnumber the initial evidence sixteen to one (\cref{fig:evidence-pusht}b). JEPA-TTT also remains stable, whereas AdaJEPA's error increases as such transitions accumulate. 

\begin{figure}[!t]\centering
\includegraphics[width=\linewidth]{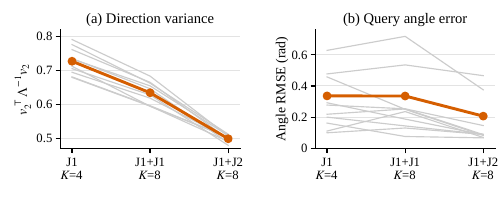}
\caption{Complementary evidence in Reacher. Four J1 transitions are followed by four J1 or J2 transitions; orange is the aggregate, gray the individual configurations. At equal $K=8$, J1+J2 lowers both joint-2 variance and query angle error.}\label{fig:evidence-reacher}
\end{figure}

\noindent\textbf{Complementary evidence resolves a missing direction.} Simulator interventions identify J1-driven supports with low sensitivity to joint-2 damping and J2-driven supports with high sensitivity. After four J1 transitions, the model receives either four more J1 transitions or four J2 transitions. Both extensions reach $K=8$, so the comparison changes the evidence direction while holding its amount fixed.

A damping probe fitted on training configurations and selected on validation configurations defines a unit direction $v_2$. Along it, we measure $v_2^\top\Lambda_K^{-1}v_2$, using $\Lambda_K=I+\sum_iJ_i^\top W_iJ_i$. Across ten test configuration pairs and three seeds, adding J2 evidence reduces this directional variance more than adding further J1 evidence (\cref{fig:evidence-reacher}). The same intervention improves independent queries that are sensitive to joint-2 damping: angle-readout RMSE drops by about 38\%, accompanied by lower latent prediction error. At the same support budget, evidence that excites the missing direction thus sharpens the condition estimate where it matters and improves the corresponding prediction. Probe results and further diagnostics appear in Appendix~C.

\begin{table*}[!t]\centering\scriptsize
\caption{Planning success rate (percent) and mean terminal error on 300 fixed goals per task. Each cell reports SR / error. Budgets $K=2$ and $K=4$ use nested prefixes of the same continuous support trajectory. LeWM uses $K=0$, shared across both budgets.}\label{tab:planning}
\setlength{\tabcolsep}{2.5pt}\resizebox{\textwidth}{!}{\begin{tabular}{@{}lcc@{\hspace{10pt}}cc@{\hspace{10pt}}cc@{\hspace{10pt}}cc@{}}\toprule
Method / (SR $\uparrow$ / Error $\downarrow$) & \multicolumn{2}{c}{Reacher (\% / rad)} & \multicolumn{2}{c}{Two-Puck (\% / cm)} & \multicolumn{2}{c}{PushT (\% / px)} & \multicolumn{2}{c}{PointMaze (\% / env. units)} \\
\cmidrule(lr){2-3}\cmidrule(lr){4-5}\cmidrule(lr){6-7}\cmidrule(lr){8-9}
 & $K=2$ & $K=4$ & $K=2$ & $K=4$ & $K=2$ & $K=4$ & $K=2$ & $K=4$ \\\midrule
LeWM & 77.3 / 0.219 & --- & 19.7 / 16.900 & --- & 34.7 / 60.080 & --- & 62.0 / 1.657 & --- \\
JEPA-TTT & 76.0 / 0.231 & 79.3 / 0.212 & 19.7 / 15.423 & 21.3 / 15.860 & 39.3 / 57.310 & 35.0 / 58.550 & 56.7 / 1.763 & 58.0 / 1.745 \\
AdaJEPA & 75.3 / 0.232 & 79.7 / 0.210 & 20.3 / 16.260 & 21.7 / 16.040 & 34.0 / 57.690 & 35.0 / 56.870 & 64.3 / 1.538 & 60.3 / 1.688 \\
PhysiCalWorld & 76.3 / 0.235 & 81.3 / 0.106 & 15.3 / {\fontencoding{T1}\fontfamily{ptm}\bfseries 13.890} & 11.7 / 15.440 & {\fontencoding{T1}\fontfamily{ptm}\bfseries 46.0} / {\fontencoding{T1}\fontfamily{ptm}\bfseries 49.747} & {\fontencoding{T1}\fontfamily{ptm}\bfseries 49.0} / {\fontencoding{T1}\fontfamily{ptm}\bfseries 47.930} & 63.3 / 1.472 & 61.7 / 1.581 \\
JaCA & {\fontencoding{T1}\fontfamily{ptm}\bfseries 96.7} / {\fontencoding{T1}\fontfamily{ptm}\bfseries 0.033} & {\fontencoding{T1}\fontfamily{ptm}\bfseries 98.0} / {\fontencoding{T1}\fontfamily{ptm}\bfseries 0.032} & {\fontencoding{T1}\fontfamily{ptm}\bfseries 22.3} / 15.665 & {\fontencoding{T1}\fontfamily{ptm}\bfseries 29.0} / {\fontencoding{T1}\fontfamily{ptm}\bfseries 12.390} & 42.7 / 50.715 & 40.7 / 53.540 & {\fontencoding{T1}\fontfamily{ptm}\bfseries 71.0} / {\fontencoding{T1}\fontfamily{ptm}\bfseries 1.194} & {\fontencoding{T1}\fontfamily{ptm}\bfseries 74.3} / {\fontencoding{T1}\fontfamily{ptm}\bfseries 1.143} \\
\bottomrule\end{tabular}}\end{table*}

\begin{figure*}[!t]\centering
\includegraphics[width=.93\textwidth]{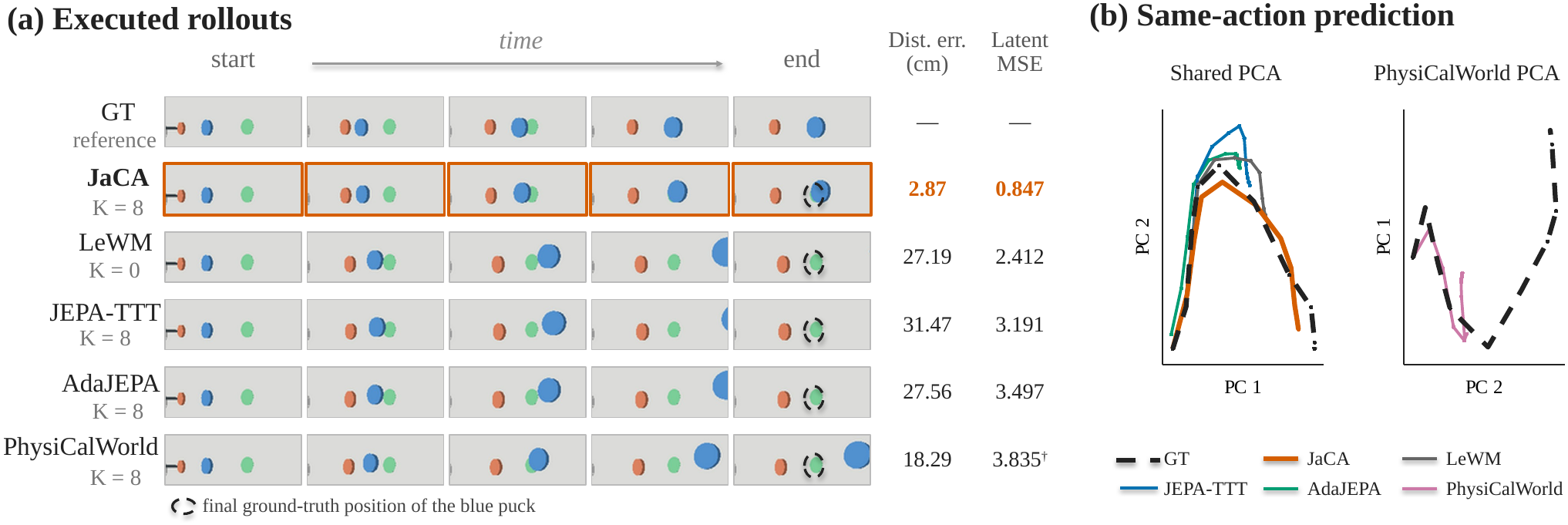}
\caption{Two-Puck qualitative example ($K=8$): executed trajectories under separately planned actions (left) and same-action predictions (right). PhysiCalWorld uses its own PCA space.}\label{fig:two-puck-case}
\end{figure*}

\subsection{Interaction Efficiency}\label{sec:adaptation-efficiency}
The evidence interventions show why interaction content matters. The budget curves reveal how quickly ordinary support sequences supply enough evidence for useful prediction.

\noindent\textbf{Early gains and continued refinement.} We vary support from zero to 64 transitions while holding query trajectories and actions fixed. Supports are nested through $K=8$, with complete segments appended thereafter; scoring uses a shared frozen LeWM representation.

\begin{figure}[!t]\centering
\includegraphics[width=\linewidth]{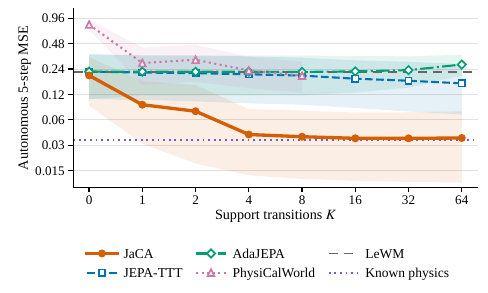}
\caption{Prediction sample efficiency on Reacher (five-step autonomous MSE, log scale). Shading: 95\% intervals over physical configurations and support draws. LeWM and known physics use no support. Two-Puck: see Appendix~C.}\label{fig:adapt-efficiency}
\end{figure}

On Reacher, prediction improves sharply within the first four transitions and then approaches a plateau (\cref{fig:adapt-efficiency}). To quantify that early gain, we use a learned reference supplied with the true joint damping. With $L_0$, $L_K$, and $L_{\rm phys}$ denoting unadapted, adapted, and known-physics AR5, respectively,
\begin{equation}G_{\rm pred}(K)=\frac{L_0-L_K}{L_0-L_{\rm phys}}.\end{equation}
Four transitions recover 96.6\% of this reference improvement. Much of the prediction gain obtained by supplying damping can therefore be recovered from a short interaction sequence alone. On Two-Puck, error instead continues to decrease beyond the initial eight-transition segment (in Appendix~C), so the same aggregation rule supports both rapid adaptation and continued refinement as evidence accumulates.

\subsection{Planning Performance}\label{sec:downstream}
We evaluate whether a condition inferred from short support improves planned execution. We report success rate (SR) together with terminal error to measure goal attainment and execution accuracy.

\noindent\textbf{Protocol.} Methods share 300 fixed goals per task, initial states, CEM settings, planning seeds, and execution budgets; checkpoints are fixed before evaluation. Each configuration supplies one continuous support trajectory, with $K=2$ the prefix of $K=4$. Increasing the budget adds evidence from the same trajectory. LeWM uses no support. Full task settings appear in Appendix~C.

\noindent\textbf{Metrics.} Table~\ref{tab:planning} reports SR / terminal error. Error measures joint angles for Reacher, final puck distance for Two-Puck, pusher and block positions for PushT, and goal distance for PointMaze. These errors complement task-specific success criteria.

\noindent\textbf{Two interactions already improve control.} With two support transitions, JaCA reaches 58.17\% mean SR, 7.92 percentage points above the strongest baseline (\cref{tab:planning}). Four transitions raise mean SR to 60.50\% and the advantage to 9.58 points. At both budgets, JaCA achieves the highest SR on Reacher, Two-Puck, and PointMaze, while PhysiCalWorld leads on PushT. JaCA also obtains the lowest terminal error on Reacher and PointMaze at both budgets, and on Two-Puck at $K=4$. PhysiCalWorld has the lowest Two-Puck terminal error at $K=2$ but lower SR; one possible explanation is insufficient training for long-horizon autonomous prediction, whose accumulated errors can affect collision planning. Appendix~C discusses this interpretation in detail.

\Cref{fig:two-puck-case} connects these aggregate results to an individual collision task. The executed trajectories on the left show the outcome of each method's own planned actions; the predictions on the right hold the initial state and actions fixed. JaCA's successful execution is accompanied by a prediction that follows the reference dynamics.

\noindent\textbf{Effect of support size.} Increasing support from two to four transitions improves JaCA's SR on Reacher, Two-Puck, and PointMaze. PushT attains higher SR with two transitions. Across tasks, the additional evidence raises mean SR by 2.33 percentage points.

\section{Related Work}
\label{sec:related}
\noindent\textbf{Latent world models.}
World Models~\cite{worldmodels}, PlaNet~\cite{planet}, Dreamer~\cite{dreamer,dreamerv3}, and TD-MPC2~\cite{tdmpc2} learn latent dynamics for planning or policy learning. I-JEPA~\cite{ijepa} and V-JEPA~\cite{vjepa} predict features instead of pixels; DINO-WM~\cite{dinowm} plans over frozen DINOv2 features~\cite{dinov2}, V-JEPA~2~\cite{vjepa2} adds action-conditioned post-training, and LeWM~\cite{lewm} learns predictive embeddings end-to-end from pixels. These models supply the predictive backbone; we focus on inferring the hidden environment condition from limited interaction.

\noindent\textbf{Test-time adaptation of world models.}
Test-time training~\cite{ttt}, entropy minimization~\cite{tent}, and continual adaptation~\cite{cotta} update visual predictors under distribution shift. For world models, AdaJEPA adapts inside the planning loop~\cite{adajepa} and JEPA-TTT accumulates predictor updates across episodes~\cite{jepattt}. PhysiCalWorld encodes exploratory interactions into a physics descriptor~\cite{physicalworld}, while T2-z~\cite{t2z} and WM-LAN~\cite{wmlan} keep the predictor frozen and iteratively search for the latent that best explains observed transitions. JaCA also freezes the predictor, but combines its residuals and condition sensitivities in a single closed-form solve.

\noindent\textbf{Environment inference and meta-adaptation.}
Inferring hidden physics from motion relates to simulation-based physical inference~\cite{galileo,hamrick2016inferring} and system identification~\cite{ljung1999,hjalmarsson2009}. UP-OSI~\cite{uposi}, RMA~\cite{rma}, and CaDM~\cite{cadm} condition policies or dynamics on inferred context; meta-learned dynamics~\cite{nagabandi} and CAVIA~\cite{cavia} adapt weights or context by gradient steps; PEARL~\cite{pearl} and VariBAD~\cite{varibad} infer latent task beliefs. JaCA derives environment constraints from the predictor used for rollouts, without physical labels or a separate history encoder.

\noindent\textbf{Closed-form context aggregation.}
Deep Sets~\cite{deepsets} and (Conditional) Neural Processes~\cite{cnp,np} learn to aggregate observation sets. ALPaCA~\cite{alpaca} and BCA~\cite{volpp} perform Gaussian inference in learned feature spaces, giving incremental, order-invariant updates. JaCA keeps this linear-Gaussian form~\cite{sarkka2013} but derives each interaction's contribution from the dynamics predictor itself. Whereas Maddox \etal~\cite{maddox2021} and Immer \etal~\cite{immer2021} linearize networks in their weights, JaCA linearizes in a low-dimensional environment input and feeds the estimate back to the full nonlinear predictor.

 
\section{Limitations}
JaCA assumes that calibration and query trajectories share a fixed environment condition and that the frozen predictor already captures the relevant dynamics. When these assumptions fail, condition adaptation alone cannot eliminate prediction errors. Moreover, inference relies on linearization around a reference condition. Strong nonlinearities can bias the estimate, while insufficiently informative interactions leave certain condition directions unresolved, reflecting excitation requirements in system identification~\cite{hjalmarsson2009,ljung1999}. Increasing posterior precision therefore does not necessarily guarantee better prediction or control.

These limitations are reflected in PushT, where JaCA underperforms PhysiCalWorld at both $K=2$ (42.7\% vs.\ 46.0\%) and $K=4$ (40.7\% vs.\ 49.0\%), with success declining as more interactions are added. Contact nonlinearities may contribute to this gap, although its precise cause remains unclear. Our evaluation is also limited to four simulated tasks with low-dimensional physical variation. Generalization to real-world observations and higher-dimensional conditions remains untested, while Jacobian computation may become costly as condition dimensionality grows.

\section{Conclusion}
\label{sec:conclusion}
A trained world model lacks the condition, not the laws; its condition sensitivity indicates the correction. JaCA converts residuals through the model's Jacobian into linear constraints, aggregated into a Gaussian belief whose mean conditions the full nonlinear predictor. Training through this read-out enables environment identification without a context encoder or physical labels. The read-out is order-invariant, robust to uninformative interactions, and sharpens with evidence. With two and four interactions, JaCA improves mean planning success over the strongest baseline by 7.9 and 9.6 points, respectively. With four interactions, it recovers 96.6\% of the known-physics prediction gain on Reacher.
\section*{LLM Usage Statement}
The authors used large language models (Claude by Anthropic and GPT by OpenAI) as assistive tools for writing and debugging code and for editing and polishing the manuscript. All model outputs were reviewed, verified, and revised by the authors. The authors designed the study, conducted all experiments, and take full responsibility for the content of this paper.

{\small
\bibliographystyle{ieeenat_fullname}
\bibliography{references}

@article{adajepa,
  author = {Wang, Ying and Bounou, Oumayma and LeCun, Yann and Ren, Mengye},
  title = {{AdaJEPA}: An Adaptive Latent World Model},
  journal = {arXiv preprint arXiv:2606.32026},
  year = {2026},
  eprint = {2606.32026},
  archivePrefix = {arXiv},
  url = {https://arxiv.org/abs/2606.32026}
}

@inproceedings{alpaca,
  author = {Harrison, James and Sharma, Apoorva and Pavone, Marco},
  title = {Meta-learning Priors for Efficient Online Bayesian Regression},
  booktitle = {Algorithmic Foundations of Robotics XIII},
  series = {Springer Proceedings in Advanced Robotics},
  volume = {14},
  pages = {318--337},
  year = {2020},
  publisher = {Springer},
  doi = {10.1007/978-3-030-44051-0_19},
  url = {https://link.springer.com/chapter/10.1007/978-3-030-44051-0_19},
  note = {Proceedings of WAFR 2018}
}

@inproceedings{cadm,
 author = {Lee, Kimin and Seo, Younggyo and Lee, Seunghyun and Lee, Honglak and Shin, Jinwoo},
 title = {Context-aware Dynamics Model for Generalization in Model-Based Reinforcement Learning},
 booktitle = {Proceedings of the 37th International Conference on Machine Learning},
 series = {Proceedings of Machine Learning Research}, volume = {119}, pages = {5757--5766}, year = {2020},
 url = {https://proceedings.mlr.press/v119/lee20g.html}
}

@inproceedings{cavia,
 author={Zintgraf, Luisa and Shiarlis, Kyriacos and Kurin, Vitaly and Hofmann, Katja and Whiteson, Shimon},
 title={Fast Context Adaptation via Meta-Learning},
 booktitle={Proceedings of the 36th International Conference on Machine Learning},
 series={Proceedings of Machine Learning Research}, volume={97}, pages={7693--7702}, year={2019},
 url={https://proceedings.mlr.press/v97/zintgraf19a.html}
}

@inproceedings{cnp,
  author = {Garnelo, Marta and Rosenbaum, Dan and Maddison, Christopher and Ramalho, Tiago and Saxton, David and Shanahan, Murray and Teh, Yee Whye and Rezende, Danilo and Eslami, S. M. Ali},
  title = {Conditional Neural Processes},
  booktitle = {Proceedings of the 35th International Conference on Machine Learning},
  series = {Proceedings of Machine Learning Research},
  volume = {80}, pages = {1704--1713}, year = {2018},
  url = {https://proceedings.mlr.press/v80/garnelo18a.html}
}

@inproceedings{cotta,
  author = {Wang, Qin and Fink, Olga and Van Gool, Luc and Dai, Dengxin},
  title = {{Continual Test-Time Domain Adaptation}},
  year = {2022},
  booktitle = {Proceedings of the IEEE/CVF Conference on Computer Vision and Pattern Recognition},
  url = {https://openaccess.thecvf.com/content/CVPR2022/html/Wang_Continual_Test-Time_Domain_Adaptation_CVPR_2022_paper.html},
  pages = {7201--7211},
}

@inproceedings{deepsets,
  author = {Zaheer, Manzil and Kottur, Satwik and Ravanbakhsh, Siamak and P{\'o}czos, Barnab{\'a}s and Salakhutdinov, Ruslan and Smola, Alexander},
  title = {Deep Sets},
  booktitle = {Advances in Neural Information Processing Systems}, volume = {30}, year = {2017},
  url = {https://arxiv.org/abs/1703.06114}
}

@article{dinov2,
  author = {Oquab, Maxime and Darcet, Timoth{\'e}e and Moutakanni, Th{\'e}o and Vo, Huy V. and Szafraniec, Marc and Khalidov, Vasil and Fernandez, Pierre and Haziza, Daniel and Massa, Francisco and El-Nouby, Alaaeldin and Assran, Mahmoud and Ballas, Nicolas and Galuba, Wojciech and Howes, Russell and Huang, Po-Yao and Li, Shang-Wen and Misra, Ishan and Rabbat, Michael and Sharma, Vasu and Synnaeve, Gabriel and Xu, Hu and J{\'e}gou, Herv{\'e} and Mairal, Julien and Labatut, Patrick and Joulin, Armand and Bojanowski, Piotr},
  title = {{DINOv2}: Learning Robust Visual Features without Supervision},
  journal = {Transactions on Machine Learning Research}, year = {2024},
  url = {https://openreview.net/forum?id=a68SUt6zFt}
}

@inproceedings{dinowm,
  author = {Zhou, Gaoyue and Pan, Hengkai and LeCun, Yann and Pinto, Lerrel},
  title = {{DINO-WM}: World Models on Pre-trained Visual Features Enable Zero-shot Planning},
  booktitle = {Proceedings of the 42nd International Conference on Machine Learning},
  series = {Proceedings of Machine Learning Research},
  volume = {267},
  pages = {79115--79135},
  year = {2025},
  url = {https://proceedings.mlr.press/v267/zhou25t.html}
}

@inproceedings{dreamer,
  author = {Hafner, Danijar and Lillicrap, Timothy and Ba, Jimmy and Norouzi, Mohammad},
  title = {Dream to Control: Learning Behaviors by Latent Imagination},
  booktitle = {International Conference on Learning Representations},
  year = {2020},
  url = {https://arxiv.org/abs/1912.01603}
}

@article{dreamerv3,
  author = {Hafner, Danijar and Pasukonis, Jurgis and Ba, Jimmy and Lillicrap, Timothy},
  title = {Mastering Diverse Control Tasks through World Models},
  journal = {Nature}, volume = {640}, pages = {647--653}, year = {2025},
  doi = {10.1038/s41586-025-08744-2},
  url = {https://www.nature.com/articles/s41586-025-08744-2}
}

@inproceedings{galileo,
  author = {Wu, Jiajun and Yildirim, Ilker and Lim, Joseph J. and Freeman, Bill and Tenenbaum, Josh},
  title = {{Galileo}: Perceiving Physical Object Properties by Integrating a Physics Engine with Deep Learning},
  booktitle = {Advances in Neural Information Processing Systems}, volume = {28}, year = {2015},
  url = {https://papers.nips.cc/paper_files/paper/2015/hash/d09bf41544a3365a46c9077ebb5e35c3-Abstract.html}
}

@article{hamrick2016inferring,
  author = {Hamrick, Jessica B. and Battaglia, Peter W. and Griffiths, Thomas L. and Tenenbaum, Joshua B.},
  title = {Inferring Mass in Complex Scenes by Mental Simulation},
  journal = {Cognition}, volume = {157}, pages = {61--76}, year = {2016},
  doi = {10.1016/j.cognition.2016.08.012},
  url = {https://www.sciencedirect.com/science/article/pii/S0010027716302025}
}

@article{hjalmarsson2009,
  author = {Hjalmarsson, H{\aa}kan},
  title = {System Identification of Complex and Structured Systems},
  journal = {European Journal of Control},
  volume = {15},
  number = {3-4},
  pages = {275--310},
  year = {2009},
  doi = {10.3166/ejc.15.275-310},
  url = {https://doi.org/10.3166/ejc.15.275-310}
}

@inproceedings{ijepa,
  author = {Assran, Mahmoud and Duval, Quentin and Misra, Ishan and Bojanowski, Piotr and Vincent, Pascal and Rabbat, Michael and LeCun, Yann and Ballas, Nicolas},
  title = {Self-Supervised Learning from Images with a Joint-Embedding Predictive Architecture},
  booktitle = {Proceedings of the IEEE/CVF Conference on Computer Vision and Pattern Recognition},
  pages = {15619--15629}, year = {2023},
  url = {https://openaccess.thecvf.com/content/CVPR2023/html/Assran_Self-Supervised_Learning_From_Images_With_a_Joint-Embedding_Predictive_Architecture_CVPR_2023_paper.html}
}

@article{jepattt,
  author = {Zhang, Zheyuan and Ye, Suyu and Agarwal, Nakul and Mahjoub, Hossein Nourkhiz and Pari, Ehsan Moradi and Khashabi, Daniel and Shu, Tianmin and Tadiparthi, Vaishnav},
  title = {{JEPA-TTT}: Persistent Test-Time Training of Latent World Models for Planning under Dynamics Shifts},
  journal = {arXiv preprint arXiv:2610.00722},
  year = {2026},
  eprint = {2610.00722},
  archivePrefix = {arXiv},
  url = {https://arxiv.org/abs/2610.00722}
}

@article{lewm,
  author = {Maes, Lucas and Le Lidec, Quentin and Scieur, Damien and LeCun, Yann and Balestriero, Randall},
  title = {{LeWorldModel}: Stable End-to-End Joint-Embedding Predictive Architecture from Pixels},
  journal = {arXiv preprint arXiv:2603.19312},
  year = {2026},
  eprint = {2603.19312},
  archivePrefix = {arXiv},
  url = {https://arxiv.org/abs/2603.19312}
}

@inproceedings{maddox2021,
 author = {Maddox, Wesley J. and Tang, Shuai and Garcia Moreno, Pablo and Wilson, Andrew Gordon and Damianou, Andreas},
 title = {Fast Adaptation with Linearized Neural Networks},
 booktitle = {Proceedings of the 24th International Conference on Artificial Intelligence and Statistics},
 series = {Proceedings of Machine Learning Research}, volume = {130}, pages = {2737--2745}, year = {2021},
 url = {https://proceedings.mlr.press/v130/maddox21a.html}
}

@inproceedings{maml,
  author = {Finn, Chelsea and Abbeel, Pieter and Levine, Sergey},
  title = {Model-Agnostic Meta-Learning for Fast Adaptation of Deep Networks},
  booktitle = {Proceedings of the 34th International Conference on Machine Learning},
  series = {Proceedings of Machine Learning Research},
  volume = {70}, pages = {1126--1135}, year = {2017},
  url = {https://proceedings.mlr.press/v70/finn17a.html}
}

@inproceedings{nagabandi,
  author = {Nagabandi, Anusha and Clavera, Ignasi and Liu, Simin and Fearing, Ronald S. and Abbeel, Pieter and Levine, Sergey and Finn, Chelsea},
  title = {Learning to Adapt in Dynamic, Real-World Environments through Meta-Reinforcement Learning},
  booktitle = {International Conference on Learning Representations}, year = {2019},
  url = {https://arxiv.org/abs/1803.11347}
}

@article{np,
  author = {Garnelo, Marta and Schwarz, Jonathan and Rosenbaum, Dan and Viola, Fabio and Rezende, Danilo J. and Eslami, S. M. Ali and Teh, Yee Whye},
  title = {{Neural Processes}},
  year = {2018},
  journal = {arXiv preprint arXiv:1807.01622},
  url = {https://arxiv.org/abs/1807.01622}
}

@inproceedings{pearl,
  author = {Rakelly, Kate and Zhou, Aurick and Finn, Chelsea and Levine, Sergey and Quillen, Deirdre},
  title = {{Efficient Off-Policy Meta-Reinforcement Learning via Probabilistic Context Variables}},
  year = {2019},
  booktitle = {International Conference on Machine Learning},
  url = {https://proceedings.mlr.press/v97/rakelly19a.html},
  series = {Proceedings of Machine Learning Research},
  volume = {97},
  pages = {5331--5340},
}

@article{physicalworld,
  author = {Luo, Yunhao and He, Wentao and Dai, Yinpei and Nam, Hyelin and Fu, Hongze and Chai, Joyce and Fazeli, Nima and Park, Jeong Joon},
  title = {{PhysiCalWorld}: In-Context Physics Calibration for World Models},
  journal = {arXiv preprint arXiv:2610.30125},
  year = {2026},
  eprint = {2610.30125},
  archivePrefix = {arXiv},
  url = {https://arxiv.org/abs/2610.30125}
}

@inproceedings{planet,
  author = {Hafner, Danijar and Lillicrap, Timothy and Fischer, Ian and Villegas, Ruben and Ha, David and Lee, Honglak and Davidson, James},
  title = {Learning Latent Dynamics for Planning from Pixels},
  booktitle = {Proceedings of the 36th International Conference on Machine Learning},
  series = {Proceedings of Machine Learning Research},
  volume = {97}, pages = {2555--2565}, year = {2019},
  url = {https://proceedings.mlr.press/v97/hafner19a.html}
}

@inproceedings{rma,
 author = {Kumar, Ashish and Fu, Zipeng and Pathak, Deepak and Malik, Jitendra},
 title = {{RMA}: Rapid Motor Adaptation for Legged Robots},
 booktitle = {Proceedings of Robotics: Science and Systems}, year = {2021},
 doi = {10.15607/RSS.2021.XVII.011},
 url = {https://www.roboticsproceedings.org/rss17/p011.html}
}

@book{sarkka2013,
 author = {S{\"a}rkk{\"a}, Simo}, title = {Bayesian Filtering and Smoothing},
 publisher = {Cambridge University Press}, year = {2013}, isbn = {9781107030657},
 doi = {10.1017/CBO9781139344203},
 url = {https://doi.org/10.1017/CBO9781139344203}
}

@article{t2z,
  author = {Zhou, Chenyuan and Hong, Yining and Huang, Huang and Jiang, Yunfan and Huang, Wenlong and Held, David and Guizilini, Vitor Campagnolo and Wang, Yue and Li, Fei-Fei and Wu, Jiajun and Guibas, Leonidas and Choi, Yejin},
  title = {{T2-z}: Test-Time Optimization of Environment Latents for Robotic World Models},
  journal = {arXiv preprint arXiv:2610.22364},
  year = {2026},
  eprint = {2610.22364},
  archivePrefix = {arXiv},
  url = {https://arxiv.org/abs/2610.22364}
}

@inproceedings{tdmpc2,
  author = {Hansen, Nicklas and Su, Hao and Wang, Xiaolong},
  title = {{TD-MPC2}: Scalable, Robust World Models for Continuous Control},
  booktitle = {International Conference on Learning Representations},
  year = {2024},
  url = {https://openreview.net/forum?id=Oxh5CstDJU}
}

@inproceedings{tent,
  author = {Wang, Dequan and Shelhamer, Evan and Liu, Shaoteng and Olshausen, Bruno and Darrell, Trevor},
  title = {{Tent: Fully Test-Time Adaptation by Entropy Minimization}},
  year = {2021},
  booktitle = {International Conference on Learning Representations},
  url = {https://openreview.net/forum?id=uXl3bZLkr3c}
}

@inproceedings{ttt,
  author = {Sun, Yu and Wang, Xiaolong and Liu, Zhuang and Miller, John and Efros, Alexei and Hardt, Moritz},
  title = {{Test-Time Training with Self-Supervision for Generalization under Distribution Shifts}},
  year = {2020},
  booktitle = {International Conference on Machine Learning},
  url = {https://proceedings.mlr.press/v119/sun20b.html},
  series = {Proceedings of Machine Learning Research},
  volume = {119},
  pages = {9229--9248},
}

@inproceedings{uposi,
 author = {Yu, Wenhao and Tan, Jie and Liu, C. Karen and Turk, Greg},
 title = {Preparing for the Unknown: Learning a Universal Policy with Online System Identification},
 booktitle = {Proceedings of Robotics: Science and Systems}, year = {2017},
 doi = {10.15607/RSS.2017.XIII.048},
 url = {https://roboticsproceedings.org/rss13/p48.html}
}

@inproceedings{varibad,
  author = {Zintgraf, Luisa and Shiarlis, Kyriacos and Igl, Maximilian and Schulze, Sebastian and Gal, Yarin and Hofmann, Katja and Whiteson, Shimon},
  title = {{VariBAD: A Very Good Method for Bayes-Adaptive Deep RL via Meta-Learning}},
  year = {2020},
  booktitle = {International Conference on Learning Representations},
  url = {https://arxiv.org/abs/1910.08348}
}

@article{vjepa,
  author = {Bardes, Adrien and Garrido, Quentin and Ponce, Jean and Chen, Xinlei and Rabbat, Michael and LeCun, Yann and Assran, Mahmoud and Ballas, Nicolas},
  title = {Revisiting Feature Prediction for Learning Visual Representations from Video},
  journal = {arXiv preprint arXiv:2404.08471}, year = {2024},
  url = {https://arxiv.org/abs/2404.08471}
}

@article{vjepa2,
 author = {Assran, Mido and Bardes, Adrien and Fan, David and Garrido, Quentin and Howes, Russell and Komeili, Mojtaba and Muckley, Matthew and Rizvi, Ammar and Roberts, Claire and Sinha, Koustuv and Zholus, Artem and Arnaud, Sergio and Gejji, Abha and Martin, Ada and Hogan, Francois Robert and Dugas, Daniel and Bojanowski, Piotr and Khalidov, Vasil and Labatut, Patrick and Massa, Francisco and Szafraniec, Marc and Krishnakumar, Kapil and Li, Yong and Ma, Xiaodong and Chandar, Sarath and Meier, Franziska and LeCun, Yann and Rabbat, Michael and Ballas, Nicolas},
 title = {{V-JEPA 2}: Self-Supervised Video Models Enable Understanding, Prediction and Planning},
 journal = {arXiv preprint arXiv:2506.09985}, year = {2025}, url = {https://arxiv.org/abs/2506.09985}
}

@inproceedings{volpp,
 author={Volpp, Michael and Fl{\"u}renbrock, Fabian and Gro{\ss}berger, Lukas and Daniel, Christian and Neumann, Gerhard},
 title={Bayesian Context Aggregation for Neural Processes},
 booktitle={International Conference on Learning Representations}, year={2021},
 url={https://openreview.net/forum?id=ufZN2-aehFa}
}

@article{worldmodels,
  author = {Ha, David and Schmidhuber, J{\"u}rgen},
  title = {World Models},
  journal = {arXiv preprint arXiv:1803.10122},
  year = {2018},
  url = {https://arxiv.org/abs/1803.10122}
}

@inproceedings{wmlan,
  author = {Bhattarai, Ankit and Macfarlane, Matthew and Bonnet, Clem and Fischer, Florian and Kristensson, Per O.},
  title = {{WM-LAN}: Test-Time Adaptation of World Models through Latent Refinement},
  booktitle = {NeurIPS Workshop on Continual World Models},
  year = {2026},
  url = {https://openreview.net/forum?id=QEvaXgizsm}
}

@inproceedings{immer2021,
  author = {Immer, Alexander and Korzepa, Maciej and Bauer, Matthias},
  title = {Improving Predictions of {Bayesian} Neural Nets via Local Linearization},
  booktitle = {Proceedings of the 24th International Conference on Artificial Intelligence and Statistics},
  series = {Proceedings of Machine Learning Research},
  volume = {130}, pages = {703--711}, year = {2021},
  url = {https://proceedings.mlr.press/v130/immer21a.html}
}

@book{ljung1999,
  author = {Ljung, Lennart},
  title = {System Identification: Theory for the User},
  edition = {2nd}, publisher = {Prentice Hall},
  address = {Upper Saddle River, NJ}, year = {1999}, isbn = {0136566952}
}
}
\clearpage
\maketitlesupplementary
\appendix
\setcounter{table}{0}
\renewcommand*{\theHtable}{supp.\theHsection.\arabic{table}}
\renewcommand*{\theHfigure}{supp.\theHsection.\arabic{figure}}
\renewcommand*{\theHequation}{supp.\theHsection.\arabic{equation}}
\setlength{\emergencystretch}{1em}
\renewcommand{\arraystretch}{1.12}
\noindent\textbf{Overview.} Appendix~A specifies the model, inference, and
training of JaCA. Appendix~B derives every result that Secs.~3--4 of the main
paper state without proof. Appendix~C gives the full protocol and the complete
evidence behind Secs.~2 and~5, and evaluates all methods on the benchmark
released with PhysiCalWorld. Together they make one case: everything JaCA
needs to adapt, the residual, the Jacobian, and the precisions, comes from the
world model itself. \Cref{tab:s-guide} collects the main findings.

\renewcommand{\thetable}{S\arabic{table}}
\begin{table}[!htb]
\centering\footnotesize
\caption{\textbf{Main findings at a glance.} Each finding holds in every
setting we evaluated. Brackets: 95\% intervals. Planning rows pool the four
tasks; per-task values are in \cref{tab:c5-matched-diff}.}
\label{tab:s-guide}
\setlength{\tabcolsep}{3pt}
\begin{tabular}{@{}>{\raggedright\arraybackslash}p{0.33\linewidth}>{\raggedright\arraybackslash}p{0.5\linewidth}l@{}}
\toprule
Finding & Result & Sec.\\
\midrule
A world model lacks conditions, not laws & Remaining error, condition only vs.\ all weights: 56.6\% vs.\ 53.1\% and 11.3\% vs.\ 14.7\% & C.3.2\\
The model's own Jacobian yields corrections that transfer & Remaining error on new trajectories: 52.7\% [43.6, 70.7] and 37.8\% [18.2, 43.1] & C.3.2\\
Only the condition Jacobian carries such a correction & Over a same-rank action span: $+34.4$ [21.6, 46.4] and $+77.7$ [70.6, 84.7] points & C.3.2\\
The correction belongs to the current environment & Beats no adaptation and another configuration's correction on all four tasks & C.3.3\\
Training through inference aligns the Jacobian with real residuals & Residual $R^2$ higher in all 8 task--budget pairs, \eg, $+0.255$ [0.233, 0.278] & C.4.1\\
The model's sensitivity singles out informative interactions & AUROC 0.936 [0.872, 0.986], vs.\ 0.503 for displacement & C.4.3\\
Complementary interactions resolve a missing direction & Variance lower in 10/10 configurations; angle RMSE lower by 38.4\% [21.2, 57.0] & C.4.3\\
Four interactions are worth knowing the physics & Planning success 98.0\% vs.\ 97.0\% and 29.0\% vs.\ 27.7\% for Known physics & C.5.3\\
Planning gains come from current-environment evidence & Correct vs.\ mismatched support: $+9.8$ [4.9, 15.2] points, $p=0.003$ & C.5.3\\
Inference adds to rollout training & Over a training-matched control: $+6.0$ [1.8, 10.4] points, $p=0.024$ & C.5.3\\
\bottomrule
\end{tabular}
\end{table}

\section{Method Details}
\label{app:method}
\setcounter{algorithm}{0}
\renewcommand{\thealgorithm}{A.\arabic{algorithm}}
\setcounter{equation}{0}
\renewcommand{\theequation}{A.\arabic{equation}}
\setcounter{table}{0}
\renewcommand{\thetable}{A.\arabic{table}}

This appendix fixes the notation (\cref{app:notation}) and describes the
model and inference (\cref{app:model}) and training (\cref{app:training}) of
JaCA, with implementation details in \cref{app:efficient_training}.
Derivations are in Appendix~\ref{app:proofs}; tasks, baselines, and protocols
are in Appendix~\ref{app:exp}.

\subsection{Notation}
\label{app:notation}
Numbers without a letter, such as Eq.~(7), refer to the main paper. The main
paper writes the predictor as $f_\phi(x,c)$ in Secs.~2--3 and as
$f_\phi(z_i,a_i;c)$ in Sec.~4; both denote the same function, with $x_i$
containing $(z_i,a_i)$ and $y_i=z_i'=z_{i+1}$. We write $f_{\phi_0}$ for the
trained predictor frozen at deployment and $f_\phi$ when its weights are
being trained. For interaction $i$,
\begin{equation}
r_i=y_i-f_{\phi_0}(x_i,c_0),\qquad
J_i=\partial_cf_{\phi_0}(x_i,c)\big|_{c=c_0},
\label{eq:a-res}
\end{equation}
and $r_q,J_q$ are defined likewise for a query. The condition $c$ is an
input of the predictor and carries no prescribed physical meaning; the
best-fitting condition of an environment is
\begin{equation}
c^\ast\in\arg\min_c\ \mathbb E\,\|y-f_{\phi_0}(x,c)\|_W^2 .
\label{eq:a-cstar}
\end{equation}
The symbols below are used across the appendices; those needed in a single
derivation are defined where they appear.

\medskip\noindent\textbf{Main symbols.}\par\nopagebreak\smallskip
\begingroup\raggedright
\newcommand{\sym}[2]{\par\noindent\hangindent=0.22\linewidth\hangafter=1%
\makebox[0.22\linewidth][l]{#1}#2\par\vspace{1pt}}
\sym{$\xi$}{Hidden physical properties of an environment.}
\sym{$\phi,\phi_0$}{Current model weights during training; trained weights frozen at deployment.}
\sym{$E_\phi,z_t,d$}{Observation encoder, encoded observation, and latent dimension.}
\sym{$p,h$}{Condition dimension and maximum causal history length.}
\sym{$x_i,\ y_i$}{Input and next latent of interaction $i$.}
\sym{$D_K$}{Sequence of $K$ calibration interactions; $D_0=()$.}
\sym{$S,\ Q$}{Support and query sets used in training.}
\sym{$P_K,K_S$}{Training distribution of support size and sampled number of support records.}
\sym{$\mathcal L$}{Query rollout prediction loss.}
\sym{$\beta$}{Unconstrained residual-variance parameters.}
\sym{$\vartheta$}{Trainable predictor components and inference parameters, defined in \cref{app:training}.}
\sym{$c\in\mathbb R^p$}{Environment condition.}
\sym{$c_0$}{Reference condition, used at $K=0$ and as the linearization point; $c_0=0$ in all reported runs.}
\sym{$\delta c$}{Offset $c-c_0$ (written $\Delta c$ in main-paper Sec.~2).}
\sym{$c^\ast$}{Best-fitting condition, \cref{eq:a-cstar}.}
\sym{$r_i,\ J_i$}{Residual and condition Jacobian, \cref{eq:a-res}.}
\sym{$\Lambda_0,\ W_i$}{Prior precision; noise precision of interaction $i$.}
\sym{$\Lambda_K,\ b_K$}{Posterior precision and accumulated residual signal, Eq.~(7); $\Sigma_K=\Lambda_K^{-1}$.}
\sym{$\hat c_K,\ \tilde\pi_K$}{Closed-form estimate and linearized posterior $\mathcal N(\hat c_K,\Sigma_K)$.}
\endgroup

\subsection{Model and Inference}
\label{app:model}
\label{sec:supp-model-architecture}
\label{sec:supp-model-inference}
JaCA augments LeWM with a low-dimensional environment condition.
The observation encoder processes
$224\times224$ RGB images using a ViT-Tiny/14 with 12 layers,
three attention heads, and hidden width 192. The native visual projector
produces the 192-dimensional latent $z_t\in\mathbb R^{192}$, so the world
model sees the scene through pixels alone. The observation encoder and visual
projector remain frozen during JaCA training. The dynamics predictor is a causal
Transformer with six layers, 16 attention heads of dimension 64, and
feed-forward width 2048, followed by the native prediction projector.
Its input $x_t$ comprises up to $h=3$ latent states and aligned actions;
short histories retain their actual length.

The condition has dimension $p=8$. A bias-free linear map sends
$c\in\mathbb R^p$ to the 192-dimensional action-embedding space.
Its output is added to the output of the native condition projection of
the action embeddings. The resulting features modulate the attention and
feed-forward residual branches through adaptive layer normalization.
Condition coordinates are learned without physical-parameter annotations.
The reference $c_0$ may be learned with the predictor (main-paper
Sec.~4.1); in all reported runs we fix $c_0=0$ and $\Lambda_0=I_p$, the unit
prior that also defines the directional variance in main-paper Fig.~6.
Fixing $\Lambda_0$ costs no expressiveness: only its ratio to $W_i$ enters
$\hat c_K$, and any other Gaussian prior is absorbed by reparameterizing the
learned condition map (\cref{eq:b-inv}). Only the residual precision is
learned,
\begin{equation}
W_i=\operatorname{diag}\bigl(\operatorname{softplus}(\beta)+\epsilon\bigr)^{-1},
\end{equation}
where $\beta\in\mathbb R^d$ and $\epsilon=10^{-4}$. It is shared across
transitions and initialized so that each residual variance is $0.02$.

At deployment, the trained weights $\phi_0$ and the residual precision are
fixed. For each complete calibration record $(x_i,y_i)$,
the residual $r_i$ and Jacobian $J_i$ are defined as in
\cref{eq:a-res}. Their contributions give
\begin{align}
\Lambda_K&=\Lambda_0+\sum_{i=1}^KJ_i^\top W_iJ_i,\\
b_K&=\sum_{i=1}^KJ_i^\top W_ir_i,\\
\Lambda_K\delta\hat c_K&=b_K,\qquad
\hat c_K=c_0+\delta\hat c_K.
\end{align}
For $K=0$, $\hat c_0=c_0$. The estimate conditions the full nonlinear
predictor $f_{\phi_0}(x,\hat c_K)$ and remains fixed throughout the
associated query rollouts. Because both statistics are sums, the estimate
is invariant to the order of the records, each of which carries its own
causal history and aligned actions. The recursion in \cref{eq:b-rec} is
algebraically identical to this batch solve and lets evidence be added one
transition at a time at constant cost (\cref{app:c6-cost}).

Algorithm~\ref{alg:supp-closed-form} is used with current weights $\phi$
during training and frozen weights $\phi_0$ at deployment. In the
pseudocode, $\phi$ denotes the supplied weights, which are not updated
within the inference routine.
\label{sec:supp-jaca-pseudocode}
\begin{algorithm}[H]
\caption{Closed-form condition inference}
\label{alg:supp-closed-form}
\begin{algorithmic}[1]
\Require Predictor $f_\phi$, reference $c_0$, precisions
$\Lambda_0,\{W_i\}$, records $D_K=((x_i,y_i))_{i=1}^K$
\Ensure Condition estimate $\hat c_K$ and precision $\Lambda_K$
\State $\Lambda\gets\Lambda_0$, $b\gets0\in\mathbb R^p$
\For{$i=1,\ldots,K$}
\State $r_i\gets y_i-f_\phi(x_i,c_0)$
\State $J_i\gets\left.\partial_cf_\phi(x_i,c)\right|_{c=c_0}$
\State $\Lambda\gets\Lambda+J_i^\top W_iJ_i$
\State $b\gets b+J_i^\top W_ir_i$
\EndFor
\State Solve $\Lambda\delta\hat c_K=b$ by Cholesky factorization
\State $\hat c_K\gets c_0+\delta\hat c_K$, $\Lambda_K\gets\Lambda$
\State \Return $\hat c_K,\Lambda_K$
\end{algorithmic}
\end{algorithm}

\subsection{Training}
\label{app:training}
\label{sec:supp-training}
Training optimizes query prediction through the condition-inference
procedure (Algorithm~\ref{alg:supp-training}). Each query episode is paired with a support budget
\[
K_S\in\{0,1,2,3,4,5,8,11\}
\]
drawn from $P_K$ with probabilities $0.05$, $0.05$, $0.07$, $0.08$, $0.55$,
$0.08$, $0.07$, and $0.05$, respectively.
A nonempty support is a contiguous clip of $K_S$ transitions from one other
episode of the same physical configuration. With probability 0.8, the clip
is drawn only from clips whose cumulative motion reaches a task-specific
threshold (\cref{tab:a-config}), so that most supports contain visible
motion. Environment identifiers serve only this pairing; they are never
network inputs or supervision targets.
The inferred condition $\hat c_S$ is reused for an autonomous query
rollout of five model steps on Reacher, PushT, and PointMaze and up to twelve
valid steps on Two-Puck. Predicted latents are fed back into the
predictor, whereas future observations serve only as targets.
The loss $\mathcal L(Q;\phi,\hat c_S)$ averages the latent MSE over valid
steps, followed by an average over query episodes. Queries are grouped by initial history
length and valid horizon so that unavailable future targets and actions
are excluded from the computation.

Reverse-mode differentiation through vectorized forward-mode
Jacobian--vector products and the FP64 Cholesky solve propagates the
query-loss gradient through both $r_i$ and $J_i$. This includes the mixed
derivatives $\partial_\phi\partial_cf_\phi$ required by differentiable
condition inference (\cref{app:efficient_training}). For comparison, the stop-gradient variant is defined
by replacing the inferred condition with $\operatorname{sg}(\hat c_S)$
before query prediction. It removes the inference-mediated gradient
while retaining the direct query-loss gradient to the predictor.

\Cref{tab:a-config} lists the configuration of every checkpoint reported in
the main paper and this appendix. Each run initializes from the selected
LeWM checkpoint of its task (\cref{tab:c-ckpt}), adds a fresh condition branch
whose entries are drawn from $\mathcal N(0,0.02^2/p)$, and trains for ten
additional epochs with AdamW (weight decay $10^{-3}$, gradient norm clipped
at 1, seed 0). The peak learning rate is $5\times10^{-5}$, with linear warmup
over the first $\lfloor T/100\rfloor$ updates and cosine decay thereafter,
where $T$ is the number of JaCA updates; the update count restarts at the
LeWM checkpoint. All experiments use the final, epoch-10 checkpoint. The
trainable parameters are denoted
$\vartheta=(\phi_{\mathrm{tr}},\beta)$, where
$\phi_{\mathrm{tr}}$ comprises the dynamics predictor, action encoder,
prediction projector, and condition map; observation-encoding parameters
remain fixed. No physical label enters training at any point.

\begin{table}[!htb]
\centering\small
\caption{\textbf{Configuration of the reported JaCA checkpoints.} Updates
count only the JaCA stage after loading LeWM (ten epochs). Jacobian: exact JVP
or centered differences with step 0.25. Support motion is accumulated
over the clip: Reacher, $\|\Delta q\|_2+0.04\,\mathrm{s}\,\|\Delta\dot q\|_2$
(rad); Two-Puck, both puck positions and $0.2\,\mathrm{s}\times$velocities
(m); PushT, T-block displacement plus $45\,\mathrm{px/rad}\times$rotation
(px); PointMaze, $\|\Delta p\|_2+\|\Delta v\|_2$ in native units. All tasks
use $c_0=0$, $\Lambda_0=I$, and the support distribution $P_K$ above.}
\label{tab:a-config}
\footnotesize\setlength{\tabcolsep}{4pt}
\begin{tabular}{@{}lcccc@{}}
\toprule
& Reacher & Two-Puck & PushT & PointMaze\\
\midrule
Updates          & 10{,}620 & 1{,}890 & 59{,}050 & 22{,}780\\
Warmup updates   & 106 & 18 & 590 & 227\\
Global batch     & 128 & 64 & 128 & 128\\
Query horizon    & 5 & $\le12$ & 5 & 5\\
Jacobian         & JVP & diff.\ 0.25 & JVP & JVP\\
Motion threshold & 0.10 & 0.005 & 3.0 & 0.25\\
\bottomrule
\end{tabular}
\end{table}

\begin{algorithm}[t]
\caption{Episodic training through condition inference}
\label{alg:supp-training}
\begin{algorithmic}[1]
\Require Pretrained LeWM, support distribution $P_K$, epochs $E=10$
\Ensure Trained parameters $\vartheta$
\State Initialize $\vartheta$ and optimizer; freeze observation-encoding modules
\For{$e=1,\ldots,E$}
\For{each minibatch $\mathcal B$ of query episodes}
\For{each query episode $n\in\mathcal B$}
\State $K_{S_n}\sim P_K$
\State Sample a $K_{S_n}$-step clip $S_n$ from another episode of the same configuration
\State Construct the query rollout $Q_n$
\State $\hat c_{S_n}\gets\textsc{Infer}(S_n;\vartheta)$ using Algorithm~\ref{alg:supp-closed-form}; retain its graph
\If{stop-gradient variant}
\State $\hat c_{S_n}\gets\operatorname{sg}(\hat c_{S_n})$
\EndIf
\State $\ell_n\gets\mathcal L(Q_n;\phi,\hat c_{S_n})$
\EndFor
\State Accumulate $\nabla_\vartheta|\mathcal B|^{-1}\sum_{n\in\mathcal B}\ell_n$ over microbatches
\State Clip the gradient and update $\vartheta$ with AdamW
\EndFor
\EndFor
\State \Return $\vartheta$
\end{algorithmic}
\end{algorithm}

\subsection{Efficient Jacobian Computation and Training}
\label{app:efficient_training}
We construct $J_i\in\mathbb R^{d\times p}$ with vectorized forward-mode
Jacobian--vector products (\texttt{vmap} over \texttt{jvp}) at $c_0=0$ on
Reacher, PushT, and PointMaze. On Two-Puck, $J_i$ is formed by centered
differences with step 0.25 along each condition coordinate.
The math backend of scaled-dot-product attention supports forward-mode AD
and its differentiation during training.
Support transitions with the same causal history length are evaluated
jointly, and indexed reductions assign their precision and residual
contributions to the corresponding query tasks. The full Jacobian
remains connected to the query-loss graph.

Frozen observation representations and actions are precomputed and loaded
into GPU memory once. Training batches are assembled by indexed gathers;
query rollouts are grouped by initial history length and valid horizon.
Microbatches contribute proportionally scaled gradients to each
optimizer update, limiting peak activation memory while retaining the
global batch objective. Network computation uses FP32 with TF32 disabled.
Normal-equation accumulation and the full $8\times8$ condition solve use
FP64 and Cholesky factorization through \texttt{cholesky\_solve}, without
explicit inversion. At deployment, \texttt{no\_grad} suppresses
reverse-mode graph recording while preserving the forward-mode
AD required for Jacobian construction. Adaptation is kept outside
\texttt{inference\_mode}, which would disable forward-mode AD.

\section{Derivations and Proofs}
\label{app:proofs}
\setcounter{equation}{0}
\renewcommand{\theequation}{B.\arabic{equation}}

Sections~3--4 of the main paper state their results without derivation.
This appendix supplies the reasoning along a single line. If the learned
laws still hold and only the condition is missing, ideal adaptation is
Bayesian inference over the condition (\cref{app:b-ideal}). This inference
is generally intractable, but the model's own sensitivity to the condition
yields a closed-form approximation (\cref{app:b-linear}). Under this
approximation, we can state exactly how each interaction changes the
prediction and where the error eventually settles (\cref{app:b-evidence}).
Finally, the estimate is fed back to the nonlinear predictor, and training
through the inference shapes the very sensitivities it relies on
(\cref{app:b-training}). Besides the notation of Appendix~\ref{app:notation}, we write
\begin{equation*}
\begin{gathered}
\delta c=c-c_0,\quad \delta\hat c_K=\hat c_K-c_0,\quad \Sigma_K=\Lambda_K^{-1},\\
\nu_i=r_i-J_i\,\delta\hat c_{i-1},\quad S_i=W_i^{-1}+J_i\Sigma_{i-1}J_i^\top .
\end{gathered}
\end{equation*}

\subsection{Ideal Adaptation: Inference over the Condition}
\label{app:b-ideal}
The main paper starts from the premise that, in a new environment, the laws
learned by the world model still hold and only the current condition is
unknown. We state this as two assumptions:
\begin{equation*}
\begin{aligned}
&\textbf{(A1)}\ \ p(Y\mid x,c,D)=p(Y\mid x,c),\\
&\phantom{\textbf{(A1)}}\ \ \mathbb E[Y\mid x,c]=f_{\phi_0}(x,c);\\
&\textbf{(A2)}\ \ p(c\mid x)=p(c).
\end{aligned}
\end{equation*}
(A1) says that the dynamics are fully described by the model once the
condition is known; (A2) says that the query input reveals nothing about the
condition, so the prior $\pi_0$ in main-paper Eq.~(2) does not depend on $x$.
Adaptation then reduces to inferring $c$ from interaction, which raises two
questions.

\paragraph{Can interaction data be used directly?}
The support is a continuous trajectory: later inputs depend on earlier
outcomes, which themselves depend on $c$. This dependence is harmless as long
as the choice of actions carries no additional information about $c$,
\begin{equation*}
\textbf{(A3)}\ \ p(x_i\mid D_{i-1},c)=p(x_i\mid D_{i-1}).
\end{equation*}
Under (A1) and (A3), the input terms do not involve $c$ and cancel:
\begin{equation}
\begin{aligned}
p(D_K\mid c)&=\textstyle\prod_{i\le K}p(x_i\mid D_{i-1})\,p(y_i\mid x_i,c)\\
&\propto_c\textstyle\prod_{i\le K}p(y_i\mid x_i,c),\\
\pi_K(dc)&\propto p(y_K\mid x_K,c)\,\pi_{K-1}(dc).
\end{aligned}
\label{eq:b-lik}
\end{equation}
Treating the calibration inputs as given and updating the belief one
transition at a time (main-paper Eq.~(2)) is therefore valid.

\paragraph{How should one predict from the posterior?}
By the tower property, the optimal prediction is the posterior predictive
mean of main-paper Eq.~(3),
\begin{equation}
m_K=\mathbb E\big[\mathbb E[Y\mid x,c]\mid x,D_K\big]
=\int f_{\phi_0}(x,c)\,\pi_K(dc).
\label{eq:b-mean}
\end{equation}
For any square-integrable $\hat y_K$ that depends only on $(x,D_K)$, the
cross term vanishes,
\begin{equation*}
\begin{aligned}
&\mathbb E\langle Y-m_K,\,m_K-\hat y_K\rangle\\
&\quad=\mathbb E\big\langle\mathbb E[Y-m_K\mid x,D_K],\,m_K-\hat y_K\big\rangle=0,
\end{aligned}
\end{equation*}
which gives main-paper Eq.~(4):
\begin{equation}
\mathbb E\|Y-\hat y_K\|^2
=\underbrace{\mathbb E\|Y-m_K\|^2}_{\mathcal R_K}
+\underbrace{\mathbb E\|\hat y_K-m_K\|^2}_{\mathcal E_K}.
\label{eq:b-risk}
\end{equation}
Thus $m_K$ attains the minimum risk $\mathcal R_K$, and any other prediction
pays the excess $\mathcal E_K$.

The same orthogonality also provides a yardstick for evidence. Let
$\mathcal F_k=\sigma(x,D_k)$. Squaring
$Y-m_{k-1}=(Y-m_k)+(m_k-m_{k-1})$ and taking expectations, the cross term
again vanishes, so
\begin{equation}
\begin{aligned}
\mathcal R_{k-1}-\mathcal R_k&=\mathbb E\|m_k-m_{k-1}\|^2\ge0,\\
\mathcal R_0-\mathcal R_K&=\textstyle\sum_{k\le K}\mathbb E\|m_k-m_{k-1}\|^2 .
\end{aligned}
\label{eq:b-seq}
\end{equation}
An interaction is worth exactly the mean-square change it induces in the
optimal prediction. Yet $\pi_K$ is generally intractable, so the question
becomes whether the model itself can supply a tractable approximation.

\subsection{The Model's Own Approximation}
\label{app:b-linear}
Observation~2 of the main paper shows that the model's local response to
the condition already indicates how a deviation should be corrected.
Formalizing this means linearizing at $c_0$ as in main-paper Eq.~(5) and
adding a noise model for the residuals:
\begin{equation*}
\begin{aligned}
&\textbf{(A4)}\ \ r_i=J_i\,\delta c+\varepsilon_i,\quad
\varepsilon_i\sim\mathcal N(0,W_i^{-1})\ \text{indep.},\\
&\phantom{\textbf{(A4)}}\ \ \delta c\sim\mathcal N(0,\Lambda_0^{-1}).
\end{aligned}
\end{equation*}
The negative log-posterior, i.e., the objective of main-paper Eq.~(6)
written in $\delta c$, is then quadratic,
\begin{equation}
\begin{aligned}
&\tfrac12\|\delta c\|_{\Lambda_0}^2
+\tfrac12\textstyle\sum_{i\le K}\|r_i-J_i\delta c\|_{W_i}^2\\
&\quad=\tfrac12\,\delta c^\top\Lambda_K\delta c-b_K^\top\delta c+\text{const},
\end{aligned}
\label{eq:b-quad}
\end{equation}
and completing the square gives main-paper Eq.~(7):
\begin{equation}
\tilde\pi_K=\mathcal N(\hat c_K,\Sigma_K),\qquad
\hat c_K=c_0+\Sigma_Kb_K .
\label{eq:b-closed}
\end{equation}
Every quantity involved---residuals, Jacobians, and the two
precisions---comes from the predictor itself.

\paragraph{Which properties of ideal inference survive?}
First, the belief accumulates. From
$\Lambda_i\delta\hat c_i=b_{i-1}+J_i^\top W_ir_i$ and the Woodbury identity,
\begin{equation}
\begin{aligned}
\delta\hat c_i&=\delta\hat c_{i-1}+\Sigma_{i-1}J_i^\top S_i^{-1}\nu_i,\\
\Sigma_i&=\Sigma_{i-1}-\Sigma_{i-1}J_i^\top S_i^{-1}J_i\Sigma_{i-1}.
\end{aligned}
\label{eq:b-rec}
\end{equation}
This mirrors the sequential update in \cref{eq:b-lik}, coincides with the
batch solution \cref{eq:b-closed} for every $i$, and only $(\hat c_i,\Sigma_i)$
needs to be stored. Because $\Lambda_K$ and $b_K$ are sums, the result does
not depend on the order of interactions; since $\Lambda_i\succeq\Lambda_{i-1}$,
uncertainty never grows; and an interaction with $J_i=0$ changes nothing.
These are the three properties listed under ``What the belief records'' in
main-paper Sec.~4.1.

\paragraph{When does evidence determine the condition?}
For any direction $v$,
\begin{equation}
v^\top(\Lambda_K-\Lambda_0)v=\textstyle\sum_{i\le K}\|J_iv\|_{W_i}^2 .
\label{eq:b-ident}
\end{equation}
The likelihood leaves $v$ unconstrained if and only if $J_iv=0$ for all $i$,
and it determines all of $\delta c$ if and only if the stacked matrix
$[J_1;\dots;J_K]$ has full column rank, as stated in main-paper Sec.~4.1.
Identifiability has two limits:
\begin{equation}
\begin{aligned}
&(\Lambda_0,W_i)\mapsto(\alpha\Lambda_0,\alpha W_i)\\
&\quad\Rightarrow\ \hat c_K\ \text{unchanged},\ \ \Sigma_K\mapsto\alpha^{-1}\Sigma_K;\\
&(\delta c,J,\Lambda_0)\mapsto(M\delta c,\,JM^{-1},\,M^{-\top}\Lambda_0M^{-1})\\
&\quad\Rightarrow\ J_q\delta\hat c_K\ \text{unchanged}.
\end{aligned}
\label{eq:b-inv}
\end{equation}
The first means that only the ratio between $\Lambda_0$ and $W_i$ affects the
estimate. The second means that the condition is identifiable only up to an
invertible linear map, so its physical content must be assessed with probes
rather than by matching coordinates.

\paragraph{Why solve once instead of iterating?}
Let $(\lambda_j,v_j)$ be the eigenpairs of $\Lambda_K$. Running $k$ steps of
gradient descent with step size $\eta$ on \cref{eq:b-quad} from $\delta c=0$
gives
\begin{equation}
\begin{aligned}
\delta c^{(k)}-\delta\hat c_K=-(I-\eta\Lambda_K)^k\,\delta\hat c_K,\\
v_j^\top\delta c^{(k)}=\big[1-(1-\eta\lambda_j)^k\big]\,v_j^\top\delta\hat c_K,
\end{aligned}
\label{eq:b-gd}
\end{equation}
which converges if and only if $0<\eta<2/\lambda_{\max}$. Progress is limited
by the weakest direction, while $\lambda_{\max}$ grows with the evidence, so no
fixed step size suits every $K$; the closed form is the limit $k\to\infty$
(main-paper Sec.~4.1).
It is also the first Gauss--Newton step on the nonlinear MAP objective
\begin{equation*}
\Psi(c)=\tfrac12\|c-c_0\|_{\Lambda_0}^2
+\tfrac12\textstyle\sum_i\|y_i-f_{\phi_0}(x_i,c)\|_{W_i}^2 .
\end{equation*}
With $\bar J_i=\partial_cf_{\phi_0}(x_i,\bar c)$, a step from $\bar c$ reads
\begin{equation}
\begin{aligned}
c^+&=\bar c+\bar\Lambda^{-1}\Big[\textstyle\sum_i\bar J_i^\top W_i
\big(y_i-f_{\phi_0}(x_i,\bar c)\big)\\
&\qquad\qquad\quad-\Lambda_0(\bar c-c_0)\Big],\\
\bar\Lambda&=\Lambda_0+\textstyle\sum_i\bar J_i^\top W_i\bar J_i .
\end{aligned}
\label{eq:b-gn}
\end{equation}
Setting $\bar c=c_0$ recovers $\hat c_K$. Iterating gives the relinearized
inference evaluated in \cref{app:c4-ablation}, and any fixed point satisfies
$\nabla\Psi=0$. This completes the JaCA estimate.

\subsection{How Evidence Acts and Where Error Settles}
\label{app:b-evidence}
Observation~2 found that a correction fitted on calibration trajectories
transfers to new trajectories from the same environment (main-paper
Figs.~2b--c). In the linearized model this can be written exactly. Let $J_q$ be
the query Jacobian and
$\tilde m_i=f_{\phi_0}(x_q,c_0)+J_q\delta\hat c_i$ the linearized
prediction. By \cref{eq:b-rec},
\begin{equation}
\tilde m_i-\tilde m_{i-1}
=\underbrace{J_q\Sigma_{i-1}J_i^\top}_{\text{posterior cross-covariance}}
S_i^{-1}\nu_i .
\label{eq:b-transfer}
\end{equation}
Whether a correction transfers to another trajectory depends on the
posterior cross-covariance between the two in condition space, not on
whether their motions look alike.

\paragraph{How much is each interaction worth?}
$J_i$ depends only on $x_i$ and is known before $y_i$ is observed; under the
model, $\nu_i\sim\mathcal N(0,S_i)$. Measuring with \cref{eq:b-seq},
\begin{equation}
\begin{aligned}
g_i(q)&:=\mathbb E\|\tilde m_i-\tilde m_{i-1}\|^2\\
&\ =\operatorname{tr}\big[J_q(\Sigma_{i-1}-\Sigma_i)J_q^\top\big],\\
\Delta_i(v)&:=v^\top(\Sigma_{i-1}-\Sigma_i)v\\
&\ =\big\|S_i^{-1/2}J_i\Sigma_{i-1}v\big\|^2,\\
s_i&:=\operatorname{tr}(J_i^\top W_iJ_i)
=\operatorname{tr}(\Lambda_i-\Lambda_{i-1}).
\end{aligned}
\label{eq:b-value}
\end{equation}
Two findings of the main paper follow directly. If $J_i\approx0$, then
$g_i\approx0$: such a transition leaves the belief unchanged however much
visible motion it contains, which is why the information score $s_i$
separates it (main-paper Fig.~5). If $J_i\Sigma_{i-1}v=0$, the variance along
$v$ does not decrease; only evidence that excites $v$ reduces it (main-paper
Fig.~6). As a minimal example, with $\Lambda_0=I$, $J_i=(1,0)$,
$W_i=\sigma^{-2}$, and $J_q=(\cos\varphi,\sin\varphi)$, we obtain
$g_1=\cos^2\varphi/(1+\sigma^2)$: the same interaction can be fully, partly,
or not at all useful for different future actions.

\paragraph{What shape does accumulated evidence take?}
Let $U=[W_i^{1/2}J_i\Lambda_0^{-1/2}]_{i\le K}$ and let $(\kappa_j,u_j)$ be the
eigenpairs of $U^\top U$. Then
\begin{equation}
\begin{aligned}
\Sigma_K=\Lambda_0^{-1/2}(I+U^\top U)^{-1}\Lambda_0^{-1/2},\\
\operatorname{tr}(J_q\Sigma_KJ_q^\top)
=\sum_{j=1}^p\frac{\|J_q\Lambda_0^{-1/2}u_j\|^2}{1+\kappa_j}.
\end{aligned}
\label{eq:b-curve}
\end{equation}
Since $\kappa_j$ grows linearly with the excitation of direction $j$, gains
concentrate early; directions that are never excited keep their prior
variance, and a query needs only the directions it reads to be identified.
This matches the sharp early improvement in main-paper Fig.~8.

\paragraph{Where does the error settle?}
So far the linearization has been treated as exact. To describe the actual
estimate, let $c^\ast$ be the best-fitting condition and
$\rho_i=f_{\phi_0}(x_i,c^\ast)-f_{\phi_0}(x_i,c_0)-J_i(c^\ast-c_0)$ the
linearization remainder, so that $r_i=J_i(c^\ast-c_0)+\rho_i+\varepsilon_i$.
Substituting into \cref{eq:b-closed} gives main-paper Eq.~(8) with its terms
separated:
\begin{equation}
\begin{aligned}
\hat c_K-c^\ast
&=
\underbrace{\Sigma_K\Lambda_0(c_0-c^\ast)}_{\text{prior}}
+\underbrace{\Sigma_K\textstyle\sum_iJ_i^\top W_i\rho_i}_{\text{linearization}}\\
&\quad+\underbrace{\Sigma_K\textstyle\sum_iJ_i^\top W_i\varepsilon_i}_{\text{noise}} .
\end{aligned}
\label{eq:b-err}
\end{equation}
The prior term is bounded by
$\lambda_{\max}(\Lambda_0)\lambda_{\min}(\Lambda_K)^{-1}\|c_0-c^\ast\|$, and
for independent noise the last term has covariance
$\Sigma_K(\Lambda_K-\Lambda_0)\Sigma_K\preceq\Sigma_K$; both vanish as evidence
grows. Controlling the remainder requires bounded curvature:
\begin{equation*}
\begin{aligned}
&\textbf{(A5)}\ \ \big\|f_{\phi_0}(x,c')-f_{\phi_0}(x,c)\\
&\qquad\ \ -\partial_cf_{\phi_0}(x,c)(c'-c)\big\|\le\tfrac\beta2\|c'-c\|^2 .
\end{aligned}
\end{equation*}
Then $\|\rho_i\|\le\frac\beta2\|c^\ast-c_0\|^2$. With
$A=[W_i^{1/2}J_i]_i$ we have $A\Sigma_KA^\top\preceq I$, hence
\begin{equation}
\begin{aligned}
&\Big\|\Sigma_K\textstyle\sum_iJ_i^\top W_i\rho_i\Big\|
\le\lambda_{\min}(\Lambda_K)^{-1/2}
\big(\textstyle\sum_i\|\rho_i\|_{W_i}^2\big)^{1/2}\\
&\qquad\le\tfrac\beta2\|c^\ast-c_0\|^2\sqrt{K\bar w/\lambda_{\min}(\Lambda_K)},
\end{aligned}
\label{eq:b-floor}
\end{equation}
where $\bar w=\max_i\lambda_{\max}(W_i)$. Under persistent excitation,
$\lambda_{\min}(\Lambda_K)\ge\alpha K$, and the bound becomes
$\frac\beta2\|c^\ast-c_0\|^2\sqrt{\bar w/\alpha}$, independent of $K$. More
evidence therefore shrinks the prior and noise terms, but the error settles on
a floor whose height is set by how strongly $f_{\phi_0}$ bends in $c$ and how
far $c^\ast$ lies from $c_0$. Together with \cref{eq:b-curve}, this explains
the rapid drop followed by a plateau in main-paper Fig.~8, and it is the
nonlinearity referred to in the Limitations.

Finally, the monotonicity in \cref{eq:b-seq} holds only on average over
environments. For a single environment, averaging over the noise alone,
\begin{equation}
\begin{aligned}
\mathbb E_\varepsilon\|\hat c_K-c^\ast\|^2
&=\big\|\Sigma_K\Lambda_0(c_0-c^\ast)\\
&\qquad+\Sigma_K\textstyle\sum_iJ_i^\top W_i\rho_i\big\|^2\\
&\quad+\operatorname{tr}\big[\Sigma_K(\Lambda_K-\Lambda_0)\Sigma_K\big].
\end{aligned}
\label{eq:b-single}
\end{equation}
With $c^\ast=c_0$, $\rho_i=0$, and all quantities scalar and equal to one, the
error is $0$ at $K=0$ but $1/4$ at $K=1$.

\subsection{Back to Prediction and Training}
\label{app:b-training}
The preceding sections yield a Gaussian belief over the condition, but
planning uses only its mean, fed back to the full nonlinear predictor. How
far is this from the optimal prediction \cref{eq:b-mean}? Expanding
$f_{\phi_0}(x_q,c)$ around $\hat c_K$, the linear term integrates to zero
under $\tilde\pi_K$, and the second-order remainder $R_q$ is controlled by
(A5):
\begin{equation}
\begin{aligned}
&\Big\|\int f_{\phi_0}(x_q,c)\,\tilde\pi_K(dc)-f_{\phi_0}(x_q,\hat c_K)\Big\|\\
&\qquad=\Big\|\int R_q\,d\tilde\pi_K\Big\|
\le\tfrac\beta2\operatorname{tr}(\Sigma_K).
\end{aligned}
\label{eq:b-plugin}
\end{equation}
This justifies the plug-in prediction of main-paper Sec.~4.2. The gap
shrinks as the belief concentrates, and \cref{eq:b-curve} shows that
this concentration is exactly what evidence provides. Every step of a
multi-step rollout uses the same $\hat c_K$, consistent with the shared
condition in (A2).

\paragraph{Why train through the inference?}
By \cref{eq:b-ident,eq:b-value}, both identifiability and the value of each
interaction are governed by $J_i$, so training should shape $J_i$. With
$\theta=(\phi,c_0)$ and the per-environment loss of main-paper Eq.~(9),
$\mathcal L=\sum_{q\in Q}\|y_q-f_\phi(x_q,\hat c_S)\|^2$ (implemented as the
rollout loss of \cref{app:training}),
\begin{equation}
\begin{aligned}
\frac{d\mathcal L}{d\theta}
&=\frac{\partial\mathcal L}{\partial\theta}\Big|_{\hat c_S}
+\frac{\partial\mathcal L}{\partial\hat c_S}\frac{d\hat c_S}{d\theta},\\
d\hat c_S&=dc_0+\Sigma_S\big(db_S-d\Lambda_S\,\delta\hat c_S\big),
\end{aligned}
\label{eq:b-grad}
\end{equation}
where
\begin{equation*}
\begin{aligned}
d\Lambda_S&=\textstyle\sum_{i\in S}\big(dJ_i^\top W_iJ_i+J_i^\top W_i\,dJ_i\big),\\
db_S&=\textstyle\sum_{i\in S}\big(dJ_i^\top W_ir_i+J_i^\top W_i\,dr_i\big),\\
dJ_i&=\frac{\partial^2 f_\phi(x_i,c)}{\partial c\,\partial\theta}\Big|_{c_0}d\theta .
\end{aligned}
\end{equation*}
In the reported runs $c_0$ is fixed, so $dc_0=0$; terms from the learned
$W_i$ are omitted for brevity. The stop-gradient variant sets
$d\hat c_S\equiv0$ and keeps only the first term. The mixed second derivative appears only in the second term, so only
full training adjusts $J_i$ directly, such that the condition inferred from
the support lowers the query loss. This is the source of the gap in
main-paper Fig.~4.

\paragraph{How does this relate to existing methods?}
Several classical estimators are special cases of JaCA. If $f$ is exactly
affine in $c$, $f(x,c)=g(x)+J(x)(c-c_0)$, the linearization is exact:
\begin{equation}
\tilde\pi_K=\pi_K,\qquad m_K=f(x_q,\hat c_K).
\label{eq:b-affine}
\end{equation}
JaCA then reduces to Bayesian linear regression with features $J(x)$, the
form used by ALPaCA and BCA, and \cref{eq:b-rec}
is the measurement update of an extended Kalman filter with a static state
and no process noise. In function space, a Bayesian update
linearized in the weights, as in linearized Laplace, and
JaCA induce the prior kernels
\begin{equation}
\begin{aligned}
k_\theta(x,x')&=\partial_\theta f(x)\,\Sigma_\theta\,\partial_\theta f(x')^\top,
&&\operatorname{rank}\le\dim\theta,\\
k_c(x,x')&=J(x)\,\Lambda_0^{-1}J(x')^\top,
&&\operatorname{rank}\le p.
\end{aligned}
\label{eq:b-kernel}
\end{equation}
The former adapts within the function space spanned by all weights; the
latter only within the $p$-dimensional subspace spanned by $J(x)$. This
restriction is the design, not a limitation: in the terms of the main paper,
JaCA changes the condition, not the laws. When $f$ is nonlinear in $c$, JaCA
goes beyond these methods in three respects: its features come from the
predictor itself, its estimate is fed back to the full nonlinear predictor
(\cref{eq:b-plugin}), and training passes through the inference to shape $J$
directly (\cref{eq:b-grad}).

To return to the thread of this appendix: if the laws hold, optimal
adaptation is inference over the condition (\cref{app:b-ideal}); the model's
sensitivity turns this inference into a single closed-form solve
(\cref{app:b-linear}); that solve determines how evidence transfers, how
gains accumulate, and where the error settles (\cref{app:b-evidence}); and the
sensitivity itself is what training through the inference shapes
(\cref{app:b-training}).

\section{Experimental Details}
\label{app:exp}
\setcounter{equation}{0}\renewcommand{\theequation}{C.\arabic{equation}}
\setcounter{table}{0}\renewcommand{\thetable}{C.\arabic{table}}
\setcounter{figure}{0}\renewcommand{\thefigure}{C.\arabic{figure}}
This appendix first describes the tasks and data (\cref{app:c-env}) and the
baselines and evaluation protocol (\cref{app:c-baselines}). The next four
sections follow the order of the main paper: they supplement the analysis of
Sec.~2 (\cref{app:c3}), the ablations and evidence-aggregation experiments of
Sec.~5.2 (\cref{app:c4}), the interaction-efficiency and planning results of
Secs.~5.3--5.4 (\cref{app:c5}), and the limitations in Sec.~7
(\cref{app:c6}). The last section evaluates all methods on the benchmark
released with PhysiCalWorld (\cref{app:c7}). Unless stated otherwise,
intervals are 95\% bootstrap intervals with paired resampling over test
physical configurations.

\subsection{Environments and Data}
\label{app:c-env}
\begin{figure*}[t]
\centering
\includegraphics[width=\textwidth]{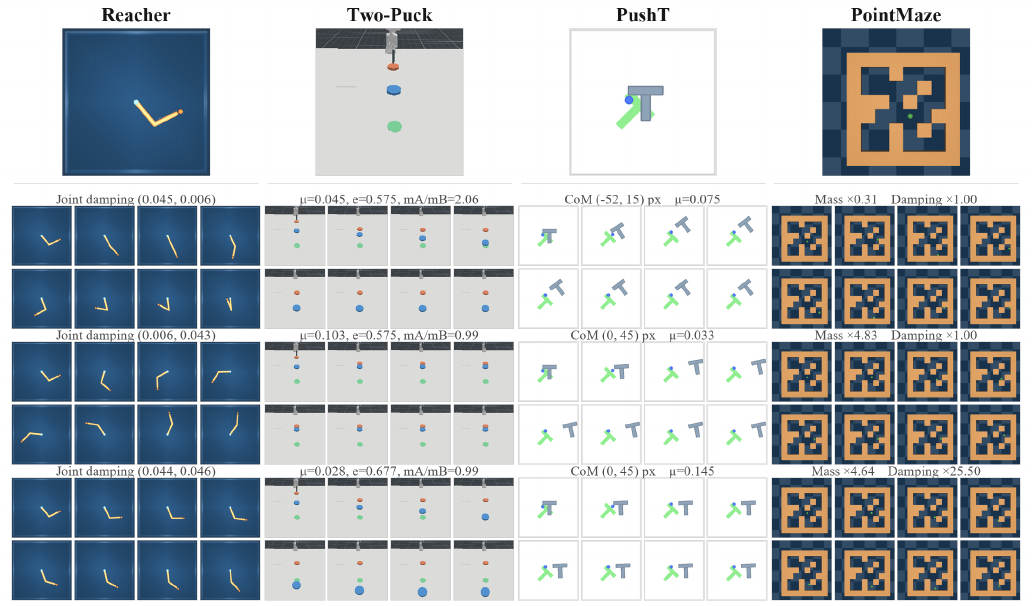}
\caption{\textbf{Environments.} Top: initial observations of Reacher,
Two-Puck, PushT, and PointMaze. Below: for each task, three rollouts that share
the initial state and the executed actions but differ in the physical
parameters given above each strip; each rollout reads left to right, then top
to bottom.}
\label{fig:c-envs}
\end{figure*}

We use physics-varying versions of four tasks: Reacher, Two-Puck, PushT, and
PointMaze. Within a task, the visible geometry, colors, scene layout, and
camera are fixed; only a few hidden physical parameters change. Each physical
configuration has a fixed parameter vector $\xi$ shared by all of its
trajectories. The model receives only $224\times224$ RGB images and the
executed actions; neither $\xi$ nor the configuration index is given to it.
\Cref{fig:c-envs} shows the four environments and how changing their physics
alters the motion.

\subsubsection{Tasks and Physical Parameters}

\paragraph{Reacher.}
A two-link planar arm from the DeepMind Control Suite must reach a target joint
configuration. Link lengths, masses, and appearance are fixed; only the damping
of the two joints varies, which changes how the arm accelerates and how its
motion decays. Data are collected with a random policy that samples both action
components independently from $\mathcal U[-1,1]$ at every control step.

\paragraph{Two-Puck.}
A tabletop collision task we build in ManiSkill: an RM75 arm strikes puck A so
that it hits puck B and drives B toward a goal. The action is a single 2-D
strike; afterwards the arm retracts along a fixed routine and the pucks move
until they stop. The planner neither controls the joints nor strikes again
after observing the outcome. Four quantities vary: table friction $\mu$,
restitution $e$, and the two puck masses, parameterized by the total mass $M$
and the mass ratio $r$,
\begin{equation}
m_A=\frac{Mr}{1+r},\qquad m_B=\frac{M}{1+r}.
\end{equation}
Trajectories are generated by a simulator-assisted search over strike
candidates. We store the images and transitions that the selected strike
produces in the simulator, including strikes that miss the goal. The model
records the action as the 8-D vector $[a_x,a_y,0,0,a_x,a_y,0,0]$, constant
within a trajectory; it encodes a single strike with two decision variables.

\paragraph{PushT.}
A continuous 2-D pushing task in which a circular pusher moves a T-shaped block
toward a target pose. We use the original Pymunk environment released with
DINO-WM and keep its background, walls, object geometry, and target pose
$(256,256,\pi/4)$. The center of mass of the T and a drag parameter $\mu$ vary;
the moment of inertia is not changed separately. The center of mass is drawn,
in the block's local frame, from the union of the crossbar and stem regions,
\begin{equation}
\mathcal C_{\rm ID}=\bigl([-40,40]\times[8,22]\bigr)\cup\bigl([-9,9]\times[35,90]\bigr).
\end{equation}
The parameter $\mu$ controls an approximate Coulomb drag that damps both
translational and rotational velocity. It is not calibrated as a physical
friction coefficient and corresponds to both the friction and the damping
labels in main-paper Fig.~3. When only the drag varies, the center of mass is
fixed at $(0,45)$; when only the center of mass varies, $\mu=0.075$.

Data come from a PPO expert trained with penalties on contact deceleration and
fast rotation. The expert sets the direction of each action, while its
magnitude follows reference amplitude sequences; every action is re-executed in
the simulator. The expert reads the simulator state and the physical
parameters, none of which is given to the world model. Successful and failed
trajectories are both kept. To cover dynamics away from the expert policy, we
also branch 2,400 segments off the main trajectories: each keeps 10 steps of
real history, applies up to 25 perturbed actions (half-magnitude, zero,
reversed, or piecewise random), and then up to 75 steps of expert recovery.

\begin{table*}[t]
\centering\small
\caption{\textbf{Tasks, hidden physical parameters, and data.} Ranges are
those used for training and validation.}
\label{tab:c-tasks}
\begin{tabular}{@{}l>{\raggedright\arraybackslash}p{5.3cm}c>{\raggedright\arraybackslash}p{2.4cm}c>{\raggedright\arraybackslash}p{4.0cm}@{}}
\toprule
Task & Hidden physics $\xi$ & $\dim\xi$ & Action & Step & Raw data\\
\midrule
Reacher & joint damping $d_1,d_2\in[0.005,0.05]$ & 2 & 2-D joint torque & 0.20\,s & 5{,}000 traj.\ $\times$ 200 steps, 25\,Hz\\
Two-Puck & total mass $M\in[0.14,0.30]$\,kg, mass ratio $r\in[0.6,1.6]$, restitution $e\in[0.30,0.75]$, friction $\mu\in[0.025,0.070]$ & 4 & one 2-D strike & 0.20\,s & 20{,}000 traj.\ $\times$ 24--30 frames, 10\,Hz\\
PushT & center of mass $(c_x,c_y)\in\mathcal C_{\rm ID}$, drag $\mu\in[0.05,0.12]$ & 3 & 2-D pusher displacement & 0.50\,s & 20{,}000 traj.\ $\times\le400$ steps, 10\,Hz; 2{,}400 branch segments\\
PointMaze & mass multiplier $s_m\in[0.1,5.0]$, damping multiplier $s_d\in[1,50]$ & 2 & 2-D force & 0.25\,s & 5{,}000 traj.\ $\times$ 100 steps, 20\,Hz\\
\bottomrule
\end{tabular}
\end{table*}

\paragraph{PointMaze.}
A 2-D navigation task built on the DINO-WM environment: a force-controlled
particle moves in a fixed $8\times8$ maze and collides with its walls. Only the
particle's mass multiplier and a damping multiplier shared by both axes vary.
Initial positions are sampled within free cells, initial velocities are random,
and actions are drawn independently from $\mathcal U([-1,1]^2)$.

\paragraph{Time scale and condition dimension.}
For Reacher, PushT, and PointMaze, one model step spans five control steps, and
the five 2-D actions are concatenated in order into a 10-D action rather than
averaged. For Two-Puck, one model step spans two raw frames.
\Cref{tab:c-tasks} lists the resulting step lengths. JaCA uses $p=8$ on every
task, larger than $\dim\xi$; it receives no physical labels and no prescribed
mapping between condition coordinates and physical quantities.

\subsubsection{Data Splits}
We first assign configurations (and, for PushT training and validation,
trajectories) to training, validation, and test sets, and only then cut
training windows. Windows never cross trajectory boundaries, and action
normalization uses training statistics only. \Cref{tab:c-splits} summarizes
the splits.

\begin{table}[!htb]
\centering\small
\caption{\textbf{Data splits} (train / val / test). ID: unseen
configurations within the training range. OOD: configurations outside it.}
\label{tab:c-splits}
\setlength{\tabcolsep}{4pt}
\begin{tabular}{@{}lccc@{}}
\toprule
Task & Configurations & Trajectories & Test\\
\midrule
Reacher   & 80 / 10 / 10 & 4{,}000 / 500 / 500        & ID\\
Two-Puck  & 36 / 4 / 10  & 14{,}400 / 1{,}600 / 4{,}000 & OOD\\
PushT     & 40 / 40 / 10 & 18{,}000 / 1{,}000 / 1{,}000 & OOD\\
PointMaze & 80 / 10 / 10 & 4{,}000 / 500 / 500        & ID\\
\bottomrule
\end{tabular}
\end{table}

\paragraph{In-range test sets.}
Reacher and PointMaze are tested on configurations inside the training range
that never appear in training. Reacher uses 100 damping pairs from Latin
hypercube sampling, with 50 trajectories each. PointMaze uses 100
configurations in three groups, mass only (30), damping only (30), and both
(40), split 24/3/3, 24/3/3, and 32/4/4, with 50 trajectories each and the same
maze throughout.

\paragraph{Out-of-range test sets.}
Two-Puck and PushT are tested outside the training range. For Two-Puck, 40
in-range configurations from stratified Latin hypercube sampling are split
36/4 for training and validation. Each of the 10 test configurations moves a
single factor out of range: mass ratio $r\in[1.9,2.3]$ (3), total mass
$M\in[0.34,0.40]$\,kg (3), friction $\mu\in[0.085,0.105]$ (2), or restitution
$e\in[0.80,0.88]$ (2). Every configuration has 400 trajectories.

For PushT, training and validation share 40 in-range configurations (14 with
only the center of mass varied, 12 with only the drag, and 14 with both). Each
has 450 training and 25 validation trajectories drawn from different
initial-state seeds and amplitude sources, so validation measures new
trajectories on seen configurations. The 10 test configurations (3 center of
mass, 3 drag, 4 both) have 100 trajectories each, with centers of mass such as
$(-52,15)$, $(52,15)$, and $(0,110)$ and drag values $0.0325$, $0.04$, and
$0.145$. These values lie outside the world model's training data; the
data-collecting expert, which reads the true parameters, covers them. Branch
segments inherit the split
of their parent trajectory (2,000 / 200 / 200), giving 20,000 / 1,200 / 1,200
sequences in total.

\subsubsection{Support and Query}
For methods that adapt at test time, the support and the query come from
different trajectories of the same configuration. The support provides real
images and the actions executed between them, from which the current condition
is inferred; the query provides an independent initial state and goal on which
the adapted prediction or plan is evaluated. The configuration index is used
only to pair the two and is never given to the model. The support contains no
future images, outcomes, or hidden simulator state of the query, and it is
never selected according to any model's success on the query. The frozen
test supports are chosen to contain motion: over the four-transition support,
each Reacher joint moves at least 0.05\,rad, puck~B at least 1\,cm, the
T-block at least 5\,px or $5^\circ$, and the PointMaze particle at least
0.10 units. The rule uses simulator states only and is shared by all
methods.

The support size $K$ counts model-step transitions: $K$ transitions comprise
$K+1$ images and $K$ actions. For example, $K=4$ covers 0.8, 0.8, 2.0, and
1.0\,s of observation on Reacher, Two-Puck, PushT, and PointMaze,
respectively. All methods share the same frozen support and query lists, and
comparisons across $K$ use prefixes of the same support sequence.

\subsection{Baselines and Evaluation Protocol}
\label{app:c-baselines}
This section describes how each method is implemented and evaluated. The
comparison follows three principles.
\begin{itemize}[leftmargin=*,itemsep=1pt,parsep=0pt,topsep=2pt]
\item \textbf{Same evidence.} Within a task, all methods share the same frozen
test configurations, query initial states and goals, support data, and
planning seeds. Under budget $K$, every method sees exactly $K$ real
transitions, and different $K$ use nested prefixes of the same support.
\item \textbf{Comparable models.} LeWM, JEPA-TTT, and AdaJEPA start from the
same LeWM checkpoint. The PhysiCalWorld checkpoint is taken at the same
training progress as LeWM and uses the same optimization hyperparameters.
\item \textbf{Same evaluation.} Within a task, the planner, execution budget,
and success criterion are identical for all methods, and prediction errors are
measured in one fixed reference representation.
\end{itemize}
All checkpoints are frozen before any success rate is computed. The
architecture, training, and inference of JaCA are given in
Appendices~\ref{app:model} and~\ref{app:training}. Experiments
run on NVIDIA A800-SXM4-80GB GPUs; each node has 8 GPUs, 64 CPU cores, and
about 503\,GiB of memory. The software stack is Python~3.10.22,
PyTorch~2.6.0, and CUDA~11.8.

\subsubsection{Representations and Training Budgets}
LeWM, JEPA-TTT, and AdaJEPA share the LeWM checkpoint of each task, and JaCA
learns its condition-aware dynamics on the same visual representation. There
are two exceptions: PhysiCalWorld trains its own visual encoder, and AdaJEPA
updates the visual projection head during adaptation. Prediction errors are
therefore mapped into a fixed reference representation before comparison
(\cref{app:c-protocol}).

We measure offline training budgets in optimizer updates, global batch
size, and training progress. \Cref{tab:c-ckpt} lists the LeWM and
PhysiCalWorld checkpoints used for comparison; on each task the two are taken
at the same progress. JaCA loads the selected LeWM weights and trains for the
additional updates in \cref{tab:a-config}; on Reacher, for example, 10,620
JaCA updates follow the 58,120-update LeWM checkpoint. One reference budget
epoch of PointMaze contains 2,278 updates.

\begin{table}[!htb]
\centering\small
\caption{\textbf{Training progress} of the selected LeWM and PhysiCalWorld
checkpoints.}
\label{tab:c-ckpt}
\begin{tabular}{@{}llr@{}}
\toprule
Task & Progress & Updates\\
\midrule
Reacher   & end of epoch 10 & 58{,}120\\
Two-Puck  & end of epoch 10 & 20{,}860\\
PushT     & end of epoch 10 & 322{,}910\\
PointMaze & end of 20 reference epochs & 45{,}560\\
\bottomrule
\end{tabular}
\end{table}

\subsubsection{Baselines}

\paragraph{LeWM.}
LeWM is a JEPA-style world model that learns predictive representations from
RGB observations, and it is the common base of the other baselines. The visual
encoder is a ViT-tiny with $224\times224$ input and $14\times14$ patches,
producing 192-dimensional latents. The predictor is a 6-layer Transformer of
width 192 with 16 heads of dimension 64, a feed-forward width of 2,048, and
dropout 0.1. It reads the latents and actions of up to three past positions and
predicts the next latent; it receives no environment descriptor or physical
parameter. When fewer than three positions are available, it uses the shorter
history and appends its own predictions as it rolls out.

Each training sample contains four consecutive observations and three actions;
the model predicts one step ahead at each of the first three positions and is
matched to the representation shifted by one. The loss is the latent MSE plus
SIGReg with weight 0.09, 17 knots, and 1,024 projections. We use AdamW with
learning rate $5\times10^{-5}$, weight decay $10^{-3}$, global batch size 128,
gradient clipping at 1, and BF16 mixed precision. At test time all parameters
are frozen, no support is read, and no gradient step is taken, so its budget is
$K=0$. LeWM is evaluated once per task and planning configuration and serves as
the common baseline for every support budget.

\paragraph{Known physics.}
Known physics extends LeWM with the true simulator parameters $\xi$ and
measures the prediction error the architecture attains when the physics is
known, i.e., $L_{\rm phys}$ in main-paper Eq.~(10). Each physical property is
standardized with the mean and standard deviation of the training
configurations, which are kept fixed at test time. The standardized parameters
pass through a two-layer MLP (hidden width 32, SiLU) to an 8-dimensional
condition, which a bias-free linear layer projects to 192 dimensions; the
result is added to the action-condition projection and fed to the conditional
branch of the Transformer.

During training each sample carries the true parameters of its configuration.
The visual backbone and projection head are frozen; the action encoder,
predictor, output projection head, physics MLP, and condition mapping are
trained. True physical labels are used only by this reference model and by the
physical probes, never by a compared method. We train Known physics on
Reacher and Two-Puck for 10 epochs (10,620 and 1,890 updates, the same budget
as JaCA), and $G_{\rm pred}$ is defined on these two tasks. At test time it
receives the true parameters and no support ($K=0$).

\paragraph{PhysiCalWorld.}
PhysiCalWorld encodes observations and actions from the same physical
environment into a 64-dimensional descriptor with a context encoder and
conditions its dynamics predictor on this descriptor. Its visual backbone is a
ViT-tiny producing 192-dimensional latents, trained jointly with PhysiCalWorld
rather than shared with LeWM. The conditional predictor is a 6-layer
Transformer of width 256 with 16 heads and a feed-forward width of 2,048,
followed by a projection head to 192 dimensions. The context encoder is trained
on 12 image--action token pairs, and its positional encoding supports at most
12 pairs. Training hyperparameters match those of LeWM: AdamW with learning
rate $5\times10^{-5}$, weight decay $10^{-3}$, batch size 128, clipping at 1,
BF16, one-step prediction at three history positions, and SIGReg with weight
0.09.

At test time the context comes from a different episode of the query's
configuration. To give PhysiCalWorld the same transition budget as the other
methods, we feed the support in its native image--action pairing. On PushT,
Reacher, and PointMaze, $K$ transitions contain $K+1$ images but no action
after the last one, so the first $K$ images are encoded with their real action
chunks. On Two-Puck the strike is a known condition of the whole trajectory,
so all $K+1$ images are paired with the same strike, which still represents a
single strike. Feeding the native 12 images and 12 action chunks on the first
three tasks would add actions beyond the last image, so PhysiCalWorld, like
every other method, sees exactly $K$ transitions. The descriptor is
computed before planning, kept fixed throughout the query, and no gradient step
is taken at test time.

\paragraph{JEPA-TTT.}
JEPA-TTT starts from the LeWM checkpoint of the task and updates the model at
test time with a self-supervised prediction loss on the support. In the
budget-matched comparison, the action encoder, the full Transformer predictor,
and the output projection head are updated, while the visual backbone and
projection head are frozen. Causal sliding windows are built on the contiguous
support: for $K\ge3$, each window uses three past latents and three action
chunks to predict the latents shifted by one, scored by MSE; for $K=2$, a
two-step window is used.

At test time we use AdamW with learning rate $5\times10^{-5}$, weight decay
$10^{-3}$, and clipping at 1, and take exactly five gradient steps per support.
For every new configuration or support, the parameters are first restored from
the base checkpoint, so that the evidence used under budget $K$ is exactly those
$K$ transitions. The adapted model is cached per configuration and support and
shared by its queries; parameters are fixed during planning, and query
trajectories are never added to the adaptation data. This per-support
protocol replaces the original accumulation of updates across episodes,
which would draw on data beyond the budget $K$.

\paragraph{AdaJEPA.}
AdaJEPA also starts from the LeWM checkpoint of the task. It adapts the last
Transformer layer and the final normalization of the predictor together with
the visual projection head, while the visual backbone is frozen. The loss is
the causal one-step latent MSE on the support; targets are detached, and
sources back-propagate through the projection head.

It takes one Adam step with learning rate $5\times10^{-4}$ for the predictor
and $10^{-5}$ for the projection head. Every adaptation starts from a snapshot
of the base parameters and buffers. The adapted state is cached by support
identity and fixed during query planning, so executing several queries never
accumulates updates. The adapter receives only real images and real actions;
the placeholder for the final action, used only to shape tensors, enters
neither the prediction window nor the loss. Adaptation happens once, on the
fixed support, before planning; continuing to adapt during planning would
consume interactions beyond the budget $K$.

\subsubsection{Planning and Evaluation}
\label{app:c-protocol}

\paragraph{Fixed evaluation set.}
The 300 cases of the main table fix the goal, initial state, physical
configuration, and planning seed of every case, and all models share this set.
Every pre-sampled case counts in the denominator.

\paragraph{Planning.}
Each task uses its frozen planning entry point, with CEM settings, execution
budget, and success criterion shared by all methods (\cref{tab:c-plan}). PushT
and Reacher replan from the new real observation after each execution and stop
early on success. PointMaze always plans to the final goal, with temporal
correlation $\rho=0$ in the base CEM. Two-Puck uses only reference trajectories
that have come to rest, taking the final RGB frame and the position of puck B
in that frame as the goal; the horizon is
$H=\lfloor(T_{\rm ref}-1)/2\rfloor$ model steps, CEM optimizes a single 2-D
strike, its final mean is executed, and the simulation runs until the native
stopping condition holds. Every query starts from its current real observation.

\begin{table}[!htb]
\centering\small
\caption{\textbf{Planning settings}, shared by all methods within a task.
CEM: samples / iterations / elites. Horizon in model steps; steps are control
steps, and a model step spans five of them.}
\label{tab:c-plan}
\setlength{\tabcolsep}{4pt}
\begin{tabular}{@{}lcc>{\raggedright\arraybackslash}p{1.9cm}l@{}}
\toprule
Task & CEM & Horizon & Executed per plan & Budget\\
\midrule
Reacher   & 300/30/30 & 5 & $\le$25 steps & 50 steps\\
Two-Puck  & 300/30/30 & $H$ & one strike & until rest\\
PushT     & 300/30/30 & 5 & $\le$25 steps & 50 steps\\
PointMaze & 200/10/30 & 5 & first chunk & 100 steps\\
\bottomrule
\end{tabular}
\end{table}

\paragraph{Success criteria.}
\emph{Reacher}: the absolute angle errors of both joints, without wrapping,
are below 0.05\,rad at any simulator substep during execution. \emph{Two-Puck}:
puck B comes to rest within 3\,cm of the goal; cases that never reach a valid
rest state remain in the denominator. \emph{PushT}: the joint position error
of pusher and block is below
20 original pixels and the block's wrapped angle error is below $\pi/9$,
checked after every control step. \emph{PointMaze}: the distance to the final
goal is below 0.5 environment units, checked every five control steps. Terminal
errors are the per-joint and mean angle errors on Reacher, the final distance
in cm on Two-Puck, the pusher position, block position, and block angle errors
on PushT, and the final Euclidean distance on PointMaze.

\paragraph{Prediction error.}
Let $E_{\rm ref}$ be a fixed reference encoder and
$z_t^{\rm ref}=E_{\rm ref}(o_t)$. Starting from one real observation, the
model rolls out along a fixed action sequence, filling its history with its own
predictions. The one-step and five-step open-loop errors are
\begin{equation}
\begin{aligned}
L_{\rm 1step}&=\frac{1}{Nd}\textstyle\sum_{q=1}^{N}
\big\|\Pi_m(\hat z_{q,1})-z_{q,1}^{\rm ref}\big\|_2^2,\\
L_{\rm AR5}&=\frac{1}{5Nd}\textstyle\sum_{q=1}^{N}\sum_{\tau=1}^{5}
\big\|\Pi_m(\hat z_{q,\tau})-z_{q,\tau}^{\rm ref}\big\|_2^2,
\end{aligned}
\end{equation}
with $d=192$, where $\Pi_m$ maps the output of method $m$ to the reference
representation. $\Pi_m$ is the identity for models verified to share the
reference coordinates. For the separate representation of PhysiCalWorld and
for AdaJEPA after its projection head is updated, $\Pi_m$ is an affine ridge
map fitted on images from training configurations, with the regularization
chosen on separate validation configurations; test configurations and test
queries are never used.

\paragraph{Jacobian explanation of residuals.}
For an independent query with real history $h_q$, action $a_q$, and reference
$c_0$, let $J_q=\partial_cf(h_q,a_q;c)|_{c=c_0}$ and
$\hat r_q=J_q(\hat c_K-c_0)$. We test how well $\hat r_q$ explains two targets,
\begin{equation}
\begin{aligned}
r_q^{\rm shift}&=f(h_q,a_q;\hat c_K)-f(h_q,a_q;c_0),\\
r_q^{\rm real}&=z_{q,t+1}-f(h_q,a_q;c_0).
\end{aligned}
\end{equation}
The first asks whether the Jacobian explains the change in prediction caused by
the condition; the second asks whether it explains the actual prediction
residual. Both are computed on independent queries, and the support is used
only to infer the condition. For each target we report
\begin{equation}
\begin{aligned}
R^2&=1-\frac{\sum_q\|r_q-\hat r_q\|_2^2}{\sum_q\|r_q-\bar r\|_2^2},\\
\mathrm{RelErr}&=\frac{\big(\sum_q\|r_q-\hat r_q\|_2^2\big)^{1/2}}
{\big(\sum_q\|r_q\|_2^2\big)^{1/2}},
\end{aligned}
\end{equation}
together with the cosine similarity.

\paragraph{Recovered prediction gain.}
On tasks with a Known-physics reference, we compute
$G_{\rm pred}(K)=(L_0-L_K)/(L_0-L_{\rm phys})$, where $L_0$ is the method's own
unadapted error and $L_K$ its adapted error on the same queries. We report
$G_{\rm pred}$ wherever Known physics significantly improves on the unadapted
model; on Two-Puck it does not (\cref{app:c5-budget}).

\paragraph{Statistics and reproducibility.}
Under an i.i.d.\ Bernoulli approximation with a true SR of 50\%, the standard
error is about 2.9 points with the 300 goals of main-paper Tab.~1 and 5.8
points with the 75 goals of the PhysiCalWorld suite (\cref{app:c7}).
Efficiency analyses over several configurations and support seeds use paired
resampling over configurations and seeds and report means with 95\%
confidence intervals. Every reported result keeps its per-case trajectories
and is rescored independently from the simulator state.

\providecommand{\vci}[2]{\begin{tabular}[c]{@{}c@{}}#1\\[-2pt]{\scriptsize[#2]}\end{tabular}}
\providecommand{\ci}[1]{\,{\scriptsize[#1]}}
\subsection{Missing Conditions, Not Laws}
\label{app:c3}
This section supplements the analysis of main-paper Sec.~2.2 in three parts:
the experimental setup (\cref{app:c3-setup}), the aggregation and robustness
of the numbers in main-paper Fig.~2 (\cref{app:c3-numbers}), and an extension of the
transfer result from Reacher to all four tasks (\cref{app:c3-cross}). Both
models analyzed in main-paper Sec.~2 are trained only for forward prediction
and share no weights with JaCA. The phenomenon is therefore a property of
forward-trained world models themselves: it emerges from forward prediction
alone, with no objective ever asking for it, and JaCA is built to exploit it.

\subsubsection{Models, Data, and Adaptation}
\label{app:c3-setup}
The analysis is run on Reacher with the two predictors of main-paper
Sec.~2.2: LeWM conditioned on the two damping values, labeled Known physics in
main-paper Fig.~2 and below (\cref{app:c-baselines}), and the PhysiCalWorld
predictor conditioned on its 64-dimensional context. Both predict the 192-dimensional output of
their own frozen encoders, so errors before and after adaptation are always
compared in the same representation space.

Physical configurations are split into 10 development and 10 held-out
configurations. Development configurations are used only to fix
hyperparameters, and all reported numbers come from held-out configurations.
Each held-out configuration provides three disjoint sets of trajectories: 16
calibration trajectories (256 windows mapping three past frames to the next
one), 4 early-stopping trajectories (64 windows), and 30 query trajectories,
each contributing one real window for scoring. Calibration and
early-stopping trajectories have 19 frames each. The model step is 0.2\,s, and
each model action concatenates five consecutive 2-D controls.

The three adaptation modes share the same calibration, early-stopping, and
query data, and the visual encoder and its projection stay frozen. When
weights are adapted, the predictor, the action encoder, and the prediction
projection are updated, together with the damping input map of
Known physics; the context encoder of PhysiCalWorld stays frozen.
All fits run Adam on the calibration set for at most 600 steps, checking the
early-stopping error every 20 steps and stopping after 120 steps without
improvement. Joint adaptation is started both from the reference condition and
from the condition-only solution, and the start with the lower early-stopping
error is kept. \Cref{tab:c3-adapt} lists the learning rates and
regularization.

\begin{table}[!htb]
\centering\small
\caption{\textbf{Adaptation settings} for the analysis of main-paper Sec.~2. Entries are
learning rates for weights\,/\,condition; $\ell_2$ is the penalty on the
condition offset.}
\label{tab:c3-adapt}
\begin{tabular}{@{}lccc@{}}
\toprule
Adapted & Known physics & PhysiCalWorld & $\ell_2$\\
\midrule
Condition & --\,/\,0.01 & --\,/\,0.05 & $10^{-4}$\\
Weights   & $10^{-5}$\,/\,-- & $10^{-5}$\,/\,-- & --\\
Both      & $10^{-5}$\,/\,0.01 & $10^{-5}$\,/\,0.01 & $10^{-4}$\\
\bottomrule
\end{tabular}
\end{table}

\subsubsection{Aggregation and Robustness of Main-Paper Fig.~2}
\label{app:c3-numbers}

\paragraph{The conclusion holds under both aggregations.}
Main-paper Fig.~2a and 2c report the pooled ratio
\begin{equation}
R_m=\frac{\sum_e L^{Q}_{m,e}}{\sum_e L^{Q}_{0,e}},
\end{equation}
i.e., the total query error over the 10 configurations divided by the total
unadapted error on the same queries. Main-paper Fig.~2b instead reports the
per-configuration value, computed within each configuration and averaged with
equal weights, because it asks how much of one environment's error lies along
that environment's Jacobian. \Cref{tab:c3-fig2} gives both aggregations for
every quantity. The pooled ratio weights configurations with high baseline
error more heavily, yet both aggregations tell the same story. Adapting the
condition alone matches adapting the weights (56.6\% vs.\ 53.1\% pooled;
68.3\% vs.\ 72.4\% per configuration) and matches supplying the true damping
(57.0\% and 68.9\%); the same holds for PhysiCalWorld. In Known physics, two
condition values thus do the work of retraining about 12\,M predictor
weights, the set that JEPA-TTT updates (\cref{tab:c6-cost}).

\begin{table*}[t]
\centering\small
\caption{\textbf{Numbers behind main-paper Fig.~2} (\%). 2a and 2c: query error
remaining relative to no adaptation (lower is better); 2b: fraction of query
error removed or explained (higher is better). Pooled: ratio of errors summed
over the 10 configurations; per config.: mean of per-configuration ratios. Bold:
values reported in the main paper. Brackets: 95\% bootstrap intervals over
configurations (10,000 resamples).}
\label{tab:c3-fig2}
\begin{tabular}{@{}cl cc cc@{}}
\toprule
& & \multicolumn{2}{c}{Known physics} & \multicolumn{2}{c}{PhysiCalWorld}\\
\cmidrule(lr){3-4}\cmidrule(l){5-6}
Panel & Setting & Pooled & Per config. & Pooled & Per config.\\
\midrule
2a & Adapt condition    & \textbf{56.6}\ci{48.5, 70.5} & 68.3\ci{56.4, 81.3} & \textbf{11.3}\ci{4.0, 32.1} & 21.9\ci{12.3, 32.0}\\
2a & Adapt weights      & \textbf{53.1}\ci{44.9, 78.7} & 72.4\ci{58.9, 85.3} & \textbf{14.7}\ci{8.3, 33.0} & 24.7\ci{15.6, 35.2}\\
2a & Adapt both         & \textbf{46.5}\ci{36.8, 72.4} & 66.0\ci{51.3, 81.0} & \textbf{10.2}\ci{3.9, 28.3} & 21.0\ci{11.2, 32.0}\\
2a & True damping       & \textbf{57.0}\ci{51.9, 70.8} & 68.9\ci{57.4, 81.2} & -- & --\\
\midrule
2b & Own Jacobian       & 50.8\ci{33.2, 58.9} & \textbf{36.7}\ci{24.2, 48.5} & 70.3\ci{65.4, 86.9} & \textbf{79.4}\ci{72.4, 86.0}\\
2b & Condition fit      & 43.4\ci{29.5, 51.5} & \textbf{31.7}\ci{18.7, 43.6} & 88.7\ci{67.9, 96.0} & \textbf{78.1}\ci{68.0, 87.7}\\
2b & Random directions  & 0.033\ci{0.031, 0.034} & \textbf{0.032}\ci{0.031, 0.034} & 1.102\ci{1.093, 1.109} & \textbf{1.101}\ci{1.089, 1.112}\\
\midrule
2c & Linearized prediction & \textbf{52.7}\ci{43.6, 70.7} & 67.5\ci{54.8, 81.2} & \textbf{37.8}\ci{18.2, 43.1} & 28.7\ci{18.5, 39.2}\\
2c & Nonlinear prediction  & 58.5\ci{44.8, 87.8} & 72.7\ci{57.9, 87.6} & 38.1\ci{21.3, 43.0} & 30.0\ci{21.2, 39.0}\\
\bottomrule
\end{tabular}
\end{table*}

\paragraph{How much does the model's own Jacobian explain?}
Main-paper Fig.~2b measures both quantities as fractions of the same query
error. Let $r_i=y_i-f_\phi(x_i,c_0)$ be the residual of a query interaction
$i\in\mathcal{Q}$. $F_{\rm fit}$ is the fraction removed by the condition
$c_{\rm fit}$ fitted nonlinearly on calibration data; $F_{\rm lin}$ is the
fraction explained along the model's own Jacobian by the shared
least-squares offset of main-paper Sec.~2.2, applied to the query
interactions:
\begin{equation}
\begin{aligned}
F_{\rm fit}&=1-\frac{\sum_{i\in\mathcal{Q}}\|y_i-f_\phi(x_i,c_{\rm fit})\|_2^2}{\sum_{i\in\mathcal{Q}}\|r_i\|_2^2},\\
F_{\rm lin}&=1-\frac{\min_{\Delta c}\sum_{i\in\mathcal{Q}}\|r_i-J_i\Delta c\|_2^2}{\sum_{i\in\mathcal{Q}}\|r_i\|_2^2}.
\end{aligned}
\end{equation}
Placing both fractions on the same query interactions gives them a common
denominator. $F_{\rm lin}$ then measures how much of the query error lies in
the span of the Jacobian; the transfer test below measures how much of it a
correction found on calibration data alone removes.

Per configuration, as in main-paper Fig.~2b, the Jacobian span explains
36.7\% and 79.4\% of the query error, and the condition fitted on calibration
removes 31.7\% and 78.1\% (\cref{tab:c3-fig2}, which also lists pooled
values). The span is far from generic: uniformly random $p$-dimensional
subspaces of the $D=30\times192$-dimensional stacked query-residual space,
fitted the same way on the same queries, explain only 0.03\% and 1.1\%,
matching their expected share $p/D$ and two to three orders of magnitude
less.

\paragraph{Corrections transfer to new trajectories.}
For main-paper Fig.~2c, the offset is fitted on calibration data alone, as in
main-paper Sec.~2.2, and scored on independent queries. With the linearized
prediction the remaining error is 52.7\% and 37.8\%; plugging the same
correction into the full nonlinear predictor gives 58.5\% and 38.1\%. Per
configuration, this calibration-fitted Jacobian correction removes 32.5\% and
71.3\% of the query error, against 31.7\% and 78.1\% for the full nonlinear
condition fit (\cref{tab:c3-fig2}, rows 2c and 2a): the linear read-out
recovers all of the nonlinear fit for Known physics and 91\% of it for
PhysiCalWorld. It is also directly usable by the nonlinear model, which is
exactly how JaCA uses it.

\paragraph{Only the condition correction transfers.}
To test whether any input sensitivity of comparable size would explain the
residual, we apply one shared offset to the 30 normalized action coordinates
of the input history and take the predictor's Jacobian with respect to it, on
the same queries (\cref{tab:c3-action}). A rank-two action subspace, matching
the dimension of the damping condition, explains 2.3\% of the query residual
in sample, against 36.7\% for the condition, a difference of 34.4 [21.6, 46.4]
points; for PhysiCalWorld, the condition exceeds the same-rank action span by
77.7 [70.6, 84.7] points. The full 30-dimensional action span explains more in
sample (49.3\%), but its correction fitted on calibration leaves 80.4\%
[72.0, 101.8] of the independent query error, against 52.7\% for the condition;
for PhysiCalWorld it leaves 100.8\% [87.8, 105.0], against 37.8\%. A large
span is easy to obtain; a correction that transfers is not. Among the input
sensitivities of the predictor, only the condition Jacobian provides one.

\begin{table}[!htb]
\centering\small
\caption{\textbf{Condition vs.\ action Jacobian} (Reacher, \%). Span: in-sample
share of query residual energy (as in main-paper Fig.~2b). Remaining:
query error after a correction fitted on calibration (as in Fig.~2c). Act.\,r2
and Act.\,30: rank-two and full 30-dimensional action spans; the condition has
$p=2$ for Known physics and $p=64$ for PhysiCalWorld.}
\label{tab:c3-action}
\footnotesize\setlength{\tabcolsep}{3pt}
\begin{tabular}{@{}l ccc cc@{}}
\toprule
& \multicolumn{3}{c}{Span\,$\uparrow$} & \multicolumn{2}{c}{Remaining\,$\downarrow$}\\
\cmidrule(lr){2-4}\cmidrule(l){5-6}
Model & Cond. & Act.\,r2 & Act.\,30 & Cond. & Act.\,30\\
\midrule
Known physics  & 36.7 & 2.3 & 49.3 & 52.7 & 80.4\\
PhysiCalWorld  & 79.4 & 1.7 & 48.4 & 37.8 & 100.8\\
\bottomrule
\end{tabular}
\end{table}

\paragraph{The read-out reflects the true physics.}
For Known physics, whose condition coordinates are the two damping values,
the calibration-fitted correction can be read directly as physics
(main-paper Fig.~2d). Obtained from observed transitions alone, the damping
read out this way reaches $R^2=0.80$ for joint~1 and $0.82$ for joint~2
against the true values.

\subsubsection{Cross-Task Extension}
\label{app:c3-cross}
Transfer is not specific to Reacher. We freeze the forward-trained
PhysiCalWorld models of all four tasks. Each task uses 10 test
configurations with 30 queries each; corrections are estimated from 16
calibration trajectories and scored on queries from different episodes. We
compare three procedures: \emph{condition fit} optimizes the condition
nonlinearly; \emph{own Jacobian} applies a single ridge-regression correction
at the reference condition; and \emph{wrong environment} applies the
correction of the next configuration to the current one, with donors fixed by
a cyclic rule in advance. This protocol is self-contained and separate from
that of \cref{app:c3-numbers}.

\begin{table}[!htb]
\centering\small
\caption{\textbf{Cross-task relative query MSE} (\%). No adaptation is 100\%;
lower is better. Brackets: 95\% bootstrap intervals over configurations.}
\label{tab:c3-cross}
\setlength{\tabcolsep}{5pt}
\begin{tabular}{@{}lccc@{}}
\toprule
Task & Condition fit & Own Jacobian & Wrong env.\\
\midrule
Reacher & \vci{11.1}{5.1, 25.6} & \vci{27.4}{16.4, 35.5} & \vci{170.1}{104.2, 317.5}\\[2pt]
Two-Puck & \vci{37.0}{31.9, 56.4} & \vci{51.3}{45.9, 65.9} & \vci{137.0}{116.0, 174.0}\\[2pt]
PushT & \vci{77.2}{57.0, 128.2} & \vci{58.9}{48.8, 78.0} & \vci{139.9}{108.3, 177.4}\\[2pt]
PointMaze & \vci{92.5}{89.7, 96.6} & \vci{91.4}{87.3, 97.0} & \vci{97.3}{93.6, 100.1}\\
\bottomrule
\end{tabular}
\end{table}

\paragraph{The correction belongs to the current environment.}
Another environment's correction is worse than none: as shown in
\cref{tab:c3-cross}, applying the correction of the next configuration raises
the error on Reacher, Two-Puck, and PushT to 170.1\%, 137.0\%, and 139.9\%,
above the unadapted level. With evidence from the same environment, the own-Jacobian
correction lowers the error on all four tasks, and its paired differences to
both no adaptation and the wrong-environment correction have 95\% intervals
below zero. The local response therefore reads out information specific to the
current environment, and this information transfers to new trajectories of
that environment.

\paragraph{One closed-form correction rivals iterative fitting.}
Measured against the error reduction of the condition fit, the own-Jacobian
correction recovers 82\% of it on Reacher and 77\% on Two-Puck, and exceeds it
on PushT. On PointMaze, where this model's condition can correct less than
10\% of the error at all, the closed-form correction still matches the
iterative fit (91.4\% vs.\ 92.5\%).

\paragraph{Our view.} A world model that has learned how hidden physics
shapes motion does not need new laws to adapt; it needs to be read. Across
two models and four tasks, the correction lies along the model's own
Jacobian, is specific to the current environment, and carries over to new
trajectories. JaCA (main-paper Sec.~4) turns this reading into a single
closed-form solve.

\providecommand{\ci}[1]{\,{\scriptsize[#1]}}
\providecommand{\vci}[2]{\begin{tabular}[c]{@{}c@{}}#1\\[-2pt]{\scriptsize[#2]}\end{tabular}}
\subsection{Ablations and Evidence Aggregation}
\label{app:c4}
This section supplements main-paper Sec.~5.2. We examine what training through
inference changes (\cref{app:c4-train}), which physical properties the inferred
condition encodes (\cref{app:c4-probe}), how closed-form aggregation treats
low-information and complementary evidence (\cref{app:c4-evidence}), and how
the inference settings affect the result (\cref{app:c4-ablation}).

\begin{table*}[t]
\centering\small
\caption{\textbf{Full vs.\ Stop-gradient.} Each cell reads Full\,/\,Stop-gradient;
$\Delta$AR5 is Full minus Stop-gradient. Reacher at $K=4,8$: means over three
training initializations (standard deviations at most 0.0009 for the errors
and 0.012 for $R^2$), with paired $t$ intervals over the initialization pairs.
Other rows: one checkpoint pair (initialization~0), with paired bootstrap
intervals over configurations. All rows use three support draws. All eight
differences in residual $R^2$ have 95\% intervals above zero.}
\label{tab:c4-train}
\setlength{\tabcolsep}{6pt}
\begin{tabular}{@{}lr cccc l@{}}
\toprule
Task & $K$ & 1-step MSE\,$\downarrow$ & AR5\,$\downarrow$ & Residual $R^2$\,$\uparrow$ &
Pred.-change $R^2$\,$\uparrow$ & \multicolumn{1}{c}{$\Delta$AR5}\\
\midrule
Reacher  & 4  & 0.0302\,/\,0.0311 & 0.0418\,/\,0.0524 & 0.817\,/\,0.562 & 0.885\,/\,0.596 & $-0.0106$\ci{$-0.0142$, $-0.0070$}\\
         & 8  & 0.0298\,/\,0.0311 & 0.0396\,/\,0.0543 & 0.830\,/\,0.645 & 0.884\,/\,0.760 & $-0.0147$\ci{$-0.0167$, $-0.0127$}\\
         & 16 & 0.0295\,/\,0.0307 & 0.0380\,/\,0.0502 & 0.834\,/\,0.663 & 0.872\,/\,0.762 & $-0.0122$\ci{$-0.0251$, $-0.0045$}\\
         & 32 & 0.0292\,/\,0.0307 & 0.0380\,/\,0.0502 & 0.835\,/\,0.666 & 0.876\,/\,0.771 & $-0.0122$\ci{$-0.0246$, $-0.0047$}\\
\midrule
Two-Puck & 4  & 0.0378\,/\,0.0345 & 0.1749\,/\,0.1921 & 0.094\,/\,0.036 & 0.969\,/\,0.989 & $-0.0172$\ci{$-0.0386$, 0.0052}\\
         & 8  & 0.0346\,/\,0.0333 & 0.1534\,/\,0.1820 & 0.198\,/\,0.071 & 0.944\,/\,0.979 & $-0.0286$\ci{$-0.0408$, $-0.0177$}\\
         & 16 & 0.0326\,/\,0.0321 & 0.1386\,/\,0.1709 & 0.264\,/\,0.115 & 0.914\,/\,0.955 & $-0.0322$\ci{$-0.0429$, $-0.0224$}\\
         & 32 & 0.0309\,/\,0.0311 & 0.1264\,/\,0.1602 & 0.310\,/\,0.154 & 0.849\,/\,0.904 & $-0.0339$\ci{$-0.0451$, $-0.0231$}\\
\bottomrule
\end{tabular}
\end{table*}

\subsubsection{Training Through Inference}
\label{app:c4-train}

\paragraph{Setup.}
Both variants estimate the condition on the support with the same closed-form
rule and differ only in training: Stop-gradient cuts the gradient that the
query loss sends back to the predictor through the closed-form condition. All
other settings are identical. Each task uses 10 unseen configurations and 300
independent queries, with three support draws per configuration shared by both
variants. On the queries, we use $J_q(\hat c_K-c_0)$ to explain two targets:
the true residual $y_q-f_\phi(x_q,c_0)$, whose $R^2$ is reported in main-paper
Fig.~4, and the model's own prediction change
$f_\phi(x_q,\hat c_K)-f_\phi(x_q,c_0)$.

\paragraph{Training through inference wins at every budget.}
Full explains more of the real residual in all eight task--budget pairs of
\cref{tab:c4-train}, with every paired interval above zero: residual $R^2$
rises from 0.56 to 0.82 on Reacher at $K=4$ and doubles on Two-Puck at $K=32$
(0.15 to 0.31). Full also attains the lower AR5 in all eight pairs, by up to
27\% (Reacher, $K=8$), with seven of the eight intervals below zero; the
exception is Two-Puck at $K=4$.

\paragraph{Training changes the direction of the Jacobian, not its linearity.}
For both variants, the Jacobian points along the model's own response, with a
cosine similarity of at least 0.94 in every setting. On Reacher, the response
of Full is also closer to linear. On Two-Puck the opposite holds: the response
of Stop-gradient is more linear (prediction-change $R^2$ of 0.90--0.99) and its
one-step error is slightly lower for $K\le16$, yet its Jacobian explains only
36--50\% of the true residual that Full explains, and its AR5 is worse at
every budget. Training through inference therefore does not make the predictor
more linear in the condition. It aligns the directions in which predictions
respond to the condition with the directions in which real residuals occur.
This is precisely the readability of main-paper Sec.~4.2: training supplies no
new knowledge of the environment; it makes the knowledge the predictor already
has readable.

\subsubsection{What the Condition Encodes}
\label{app:c4-probe}

\paragraph{Setup.}
We freeze JaCA and PhysiCalWorld, give both the same images and the same $K=4$
real transitions, read out the condition $c$ (8-D for JaCA, 64-D for
PhysiCalWorld), and regress physical properties on it. Training, validation,
and test sets are split by physical configuration: 80/10/10 for Reacher and
PointMaze, 36/4/10 for Two-Puck, and 32/8/10 for PushT. Inputs and labels are
scaled with training statistics only. We compare a ridge probe and a
one-hidden-layer MLP probe whose predictions are averaged over three seeds;
both select hyperparameters on the validation set. JaCA uses initialization~0
for every task.

\paragraph{Four interactions expose damping and mass.}
On Reacher and PointMaze, every property is read out more accurately from
JaCA's condition than from PhysiCalWorld's descriptor (\cref{tab:c4-probe}).
With the MLP probe, JaCA reaches $R^2$ between 0.82 and 0.94, whereas
PhysiCalWorld gives negative $R^2$ for wrist damping, mass, and slider damping.
On PushT, JaCA reads the horizontal center of mass of the T-block better
(0.74 vs.\ 0.53), and neither model recovers the table friction. As a control,
image features alone give a macro-averaged $R^2$ of at most $-0.01$ on every
task, so these properties cannot be read from single frames: what JaCA's
condition encodes comes from interaction, not from appearance.

\paragraph{JaCA's condition is shaped for prediction, not for labels.}
On Two-Puck, whose test configurations lie outside the training range
(\cref{app:c-env}), total mass and mass ratio give negative $R^2$ for both
models, and PhysiCalWorld reads restitution (0.63 vs.\ 0.48) and table
friction better. One reason is the unit prior, which out of distribution pulls
$\hat c_K$ toward $c_0$ and compresses the differences a probe relies on
(\cref{app:c4-ablation}). Label readability, however, is not what JaCA
optimizes: its condition is trained only for prediction, and on the same task
it reaches 29.0\% planning success at $K=4$, 2.5 times the 11.7\% of
PhysiCalWorld (main-paper Tab.~1).

\begin{table}[!htb]
\centering\small
\caption{\textbf{Physical probes on the condition $c$} (test $R^2$, $K=4$).
Only properties that vary across test configurations are listed.}
\label{tab:c4-probe}
\footnotesize\setlength{\tabcolsep}{4pt}
\begin{tabular}{@{}ll rr rr@{}}
\toprule
& & \multicolumn{2}{c}{JaCA} & \multicolumn{2}{c}{PhysiCalWorld}\\
\cmidrule(lr){3-4}\cmidrule(l){5-6}
Task & Property & Ridge & MLP & Ridge & MLP\\
\midrule
Reacher   & Shoulder damping & 0.821 & 0.873 & 0.573 & 0.554\\
          & Wrist damping    & 0.562 & 0.911 & $-0.234$ & $-0.129$\\
\midrule
Two-Puck  & Table friction   & 0.076 & $-0.022$ & 0.121 & 0.123\\
          & Total mass       & $-0.213$ & $-0.265$ & $-0.227$ & $-0.244$\\
          & Mass ratio       & $-1.042$ & $-0.994$ & $-0.455$ & $-0.430$\\
          & Restitution      & 0.478 & 0.462 & 0.626 & 0.610\\
\midrule
PushT     & CoM $x$          & 0.735 & 0.694 & 0.526 & 0.520\\
          & CoM $y$          & 0.262 & 0.524 & 0.467 & 0.485\\
          & Table friction   & $-0.108$ & $-0.032$ & $-0.027$ & $-0.032$\\
\midrule
PointMaze & Mass             & 0.561 & 0.815 & $-0.030$ & $-0.266$\\
          & Slider damping   & 0.679 & 0.943 & $-0.073$ & $-0.206$\\
\bottomrule
\end{tabular}
\end{table}

\subsubsection{Low-Information and Complementary Evidence}
\label{app:c4-evidence}

\paragraph{The information score separates contact from no contact.}
From 10 PushT configurations we take 60 matched pairs. Each pair comes from one
episode with similar pusher displacement, and only one of its two transitions
moves the T-block. The information score $s_i=\operatorname{tr}(J_i^\top
W_iJ_i)$ separates the two with an AUROC of 0.936 [0.872, 0.986], whereas
pusher displacement alone gives 0.503 [0.472, 0.528], close to chance.

\paragraph{Low-information transitions cannot dilute existing evidence.}
In the closed-form update, each transition enters $\Lambda_K$ and $b_K$ through
$J_i$. A no-contact transition has a small $s_i$ and barely changes the
solution, so JaCA is robust to uninformative evidence by construction rather
than by tuning. We fix four informative contact transitions and append $m$
no-contact transitions from the same configuration. Up to $m=64$, sixteen
times the informative evidence, JaCA's AR5 changes by no more than 0.001,
less than 1.5\% of its base error
(\cref{tab:c4-lowinfo}). JEPA-TTT is likewise stable, whereas the error of
AdaJEPA grows with $m$ and reaches 2.9 times its base value at $m=64$. The
encoder of PhysiCalWorld accepts at most 12 input positions and can therefore
be tested only up to $m=4$, where its point estimate rises by 0.033 with an
interval that contains zero.

\begin{table}[!htb]
\centering\small
\caption{\textbf{AR5 change after appending no-contact transitions}
(PushT). $\Delta$AR5 is the paired difference from each method's own $m=0$,
over 10 configurations and 117 queries.}
\label{tab:c4-lowinfo}
\setlength{\tabcolsep}{5pt}
\begin{tabular}{@{}lr cl@{}}
\toprule
Method & $m$ & AR5\,$\downarrow$ & \multicolumn{1}{c}{$\Delta$AR5}\\
\midrule
JaCA          & 0  & 0.06471 & --\\
              & 4  & 0.06413 & $-0.00058$\ci{$-0.00142$, $-0.00003$}\\
              & 16 & 0.06373 & $-0.00098$\ci{$-0.00237$, 0.00020}\\
              & 64 & 0.06409 & $-0.00062$\ci{$-0.00330$, 0.00177}\\
\midrule
JEPA-TTT      & 0  & 0.11510 & --\\
              & 4  & 0.11431 & $-0.00079$\ci{$-0.00214$, 0.00026}\\
              & 16 & 0.11335 & $-0.00175$\ci{$-0.00391$, $-0.00000$}\\
              & 64 & 0.11305 & $-0.00205$\ci{$-0.00373$, $-0.00044$}\\
\midrule
AdaJEPA       & 0  & 0.12406 & --\\
              & 4  & 0.12903 & \phantom{$-$}0.00497\ci{$-0.00005$, 0.01186}\\
              & 16 & 0.15672 & \phantom{$-$}0.03266\ci{0.02303, 0.04213}\\
              & 64 & 0.35818 & \phantom{$-$}0.23412\ci{0.21653, 0.25166}\\
\midrule
PhysiCalWorld & 0  & 0.20069 & --\\
              & 4  & 0.23414 & \phantom{$-$}0.03345\ci{$-0.01303$, 0.08219}\\
\bottomrule
\end{tabular}
\end{table}

\begin{figure}[!htb]
\centering
\includegraphics[width=\linewidth]{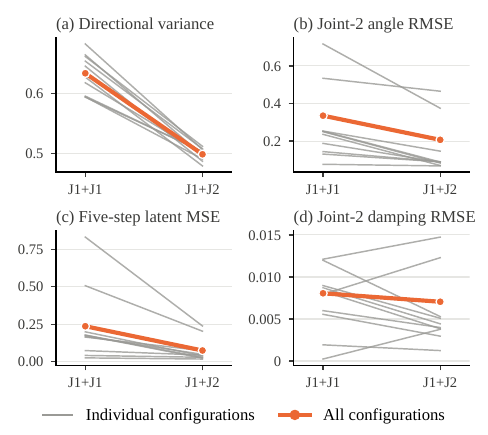}
\caption{\textbf{Complementary evidence per configuration} (Reacher). Gray
lines are the 10 test configurations; orange is the aggregate (mean variance;
RMSE pooled over squared errors). The latent MSE is the five-step
autonomous-rollout error on joint-2 queries.}
\label{fig:c4-comp}
\end{figure}

\paragraph{Complementary evidence narrows the missing direction and improves
the corresponding prediction.}
On Reacher, four transitions that actuate only joint~1 are followed, at equal
budget, by either four more joint-1 transitions (J1+J1) or four joint-2
transitions (J1+J2). The direction $v_2$ is the normalized coefficient
vector of a ridge probe that reads joint-2 damping from the condition, with the
regularization chosen on validation configurations. We compute the directional
variance $v_2^\top\Lambda_K^{-1}v_2$ as defined in the main paper and evaluate
predictions on independent joint-2 queries. Adding joint-2 transitions lowers
the directional variance, the joint-2 angle RMSE, and the latent error in all
10 configurations (\cref{fig:c4-comp}). The angle RMSE drops by 38.4\%
[21.2, 57.0], and the five-step latent error falls from 0.236 to 0.074, a
paired difference of $-0.162$ [$-0.278$, $-0.075$], a threefold reduction.
The joint-2 damping read out by the probe moves in the same direction; with a
probe $R^2$ of only 0.56 for this property (\cref{tab:c4-probe}), its interval
spans zero. The effect registers most sharply where it matters: in the
predictions that depend on this direction.

\subsubsection{Ablations of the Inference Settings}
\label{app:c4-ablation}
\begin{figure}[!htb]
\centering
\includegraphics[width=\linewidth]{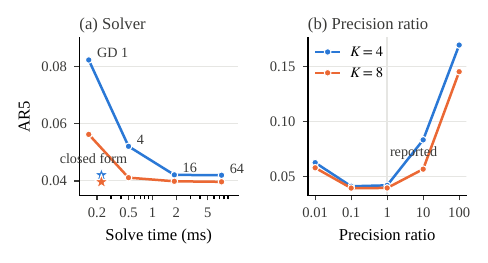}
\caption{\textbf{Solver and precision ratio} (Reacher). (a)~AR5 against the
median wall-clock time of one solve given $\Lambda_K$ and $b_K$, excluding the
Jacobian; labels give the number of GD steps. (b)~AR5 against the ratio of
prior to observation precision; 1 is the reported setting.}
\label{fig:c4-solver}
\end{figure}

All ablations use the same Full checkpoint (initialization~0, $p=8$), so the
default values differ slightly from the three-initialization means in
\cref{tab:c4-train}. \Cref{fig:c4-solver} shows the solver and
precision-ratio results, and \cref{tab:c4-abl} gives the paired difference of
each ablation from the default.

\paragraph{The closed-form solution is the optimum of the linearized objective
and the fastest way to reach it.}
Gradient descent (GD) starts at $c_0$ and iterates on the same linearized
quadratic objective with step size $1/\lambda_{\max}(\Lambda_K)$. After 16
steps its AR5 is close to that of the closed-form solution, and after 64 steps
the two differ by less than 0.0001. Given $\Lambda_K$ and $b_K$, the
closed-form solve takes 0.23\,ms (median), compared with 1.89\,ms for 16 GD
steps and 7.46\,ms for 64: the same answer, 8 and 32 times faster, with no
step size to choose.

\paragraph{The estimate depends only on the ratio of the two precisions.}
By \cref{eq:b-closed}, scaling $\Lambda_0$ and all $W_i$ by a common constant
leaves $\hat c_K$ unchanged, so we vary only their ratio, with the reported
setting (unit prior and learned residual precision) denoted~1. On Reacher, ratios of 0.1 and 1 do not differ
significantly. At 0.01 the prior is too weak and the estimate starts to fit
noise; at 10 and above the estimate is pulled back toward $c_0$, and the error
gradually returns to the unadapted level.

\paragraph{Out-of-distribution error stems mainly from the prior, not the
linearization.}
\Cref{eq:b-err} splits the estimation error into a prior term, a linearization
remainder, and a noise term. Lowering the precision ratio acts on the prior
term; relinearization acts on the remainder. The Two-Puck test configurations
lie outside the training range. There, lowering the ratio to 0.1 reduces AR5
by 22\% at $K=4$ and 21\% at $K=8$, with both paired intervals below zero. One
additional relinearization at $\hat c_K$, by contrast, brings no gain: on
Reacher the interval of the change spans zero, and on Two-Puck AR5 rises
slightly (by 0.0016 and 0.0029) with intervals above zero. Even on the three
Reacher configurations farthest from $c_0$ with 64 transitions, three
Gauss--Newton updates lower AR5 by only 0.002, with an interval spanning zero.
This is what training through inference predicts: it optimizes a single
read-out at $c_0$, so one linearization suffices, and the
out-of-distribution error arises mainly because the unit prior is too strong
relative to the residual precision learned on the training range. All
main-paper results use the default ratio. Because the prior enters only the
closed-form solve, it can be recalibrated at deployment without retraining,
and on Two-Puck this single scalar cuts AR5 by over 20\%.

\begin{table}[!htb]
\centering\small
\caption{\textbf{Paired $\Delta$AR5 of each ablation} ($\times10^{-3}$,
ablation minus default; positive is worse). Dimension ablations are trained
once per setting. Two-Puck relinearization uses one support draw per
configuration and central-difference Jacobians in both arms.}
\label{tab:c4-abl}
\footnotesize\setlength{\tabcolsep}{3.5pt}
\begin{tabular}{@{}lcccc@{}}
\toprule
& \multicolumn{2}{c}{Reacher} & \multicolumn{2}{c}{Two-Puck}\\
\cmidrule(lr){2-3}\cmidrule(l){4-5}
Ablation & $K=4$ & $K=8$ & $K=4$ & $K=8$\\
\midrule
Relinearization & \vci{4.0}{$-$0.4, 11.4} & \vci{2.2}{$-$0.6, 6.6} & \vci{1.6}{0.4, 3.5} & \vci{2.9}{0.7, 5.5}\\[3pt]
Ratio 0.1       & \vci{$-$0.9}{$-$2.3, 0.5} & \vci{$-$0.1}{$-$1.0, 0.9} & \vci{$-$38.9}{$-$87.4, $-$4.8} & \vci{$-$31.8}{$-$75.0, $-$2.8}\\[3pt]
$p=4$           & \vci{$-$0.2}{$-$1.1, 0.4} & \vci{0.0}{$-$0.6, 0.5} & -- & --\\[3pt]
$p=16$          & \vci{$-$1.3}{$-$2.7, $-$0.2} & \vci{$-$0.9}{$-$2.3, 0.0} & -- & --\\[3pt]
Learned head    & \vci{110.3}{34.9, 198.7} & \vci{104.5}{32.8, 191.1} & \vci{19.5}{$-$1.2, 39.7} & \vci{38.1}{25.5, 50.1}\\
\bottomrule
\end{tabular}
\end{table}

\paragraph{JaCA is insensitive to the condition dimension.}
Each dimension is trained once. For $p=4$ versus $p=8$, both intervals span
zero. With $p=16$, AR5 is lower by 0.0013 at $K=4$, with an interval just below
zero, and the interval spans zero at $K=8$. Halving or doubling the condition
thus changes AR5 by about 3\% at most and leaves the cost unchanged
(\cref{app:c6-cost}); $p$ need not be matched to the unknown number of
physical factors. The main paper uses $p=8$ throughout.

\paragraph{The model's own Jacobian outperforms a separately learned constraint
head.}
The constraint head reads up to three real states and actions and outputs a
$192\times8$ matrix that replaces $J_i$, adding about 139k parameters;
initialization, data, loss, and update budget match JaCA. On Reacher, AR5
rises to 3.6 times its value, and the one-step error also worsens
significantly. On Two-Puck, AR5 rises by 0.038 [0.025, 0.050] at $K=8$, while
the interval at $K=4$ spans zero. The model's own Jacobian is by construction
consistent with the predictor it conditions, whereas a separate head must learn
this correspondence and generalize it to new configurations.

\subsection{Interaction Efficiency and Planning Performance}
\label{app:c5}
\begin{figure*}[t]
\centering
\includegraphics[height=0.74\textheight]{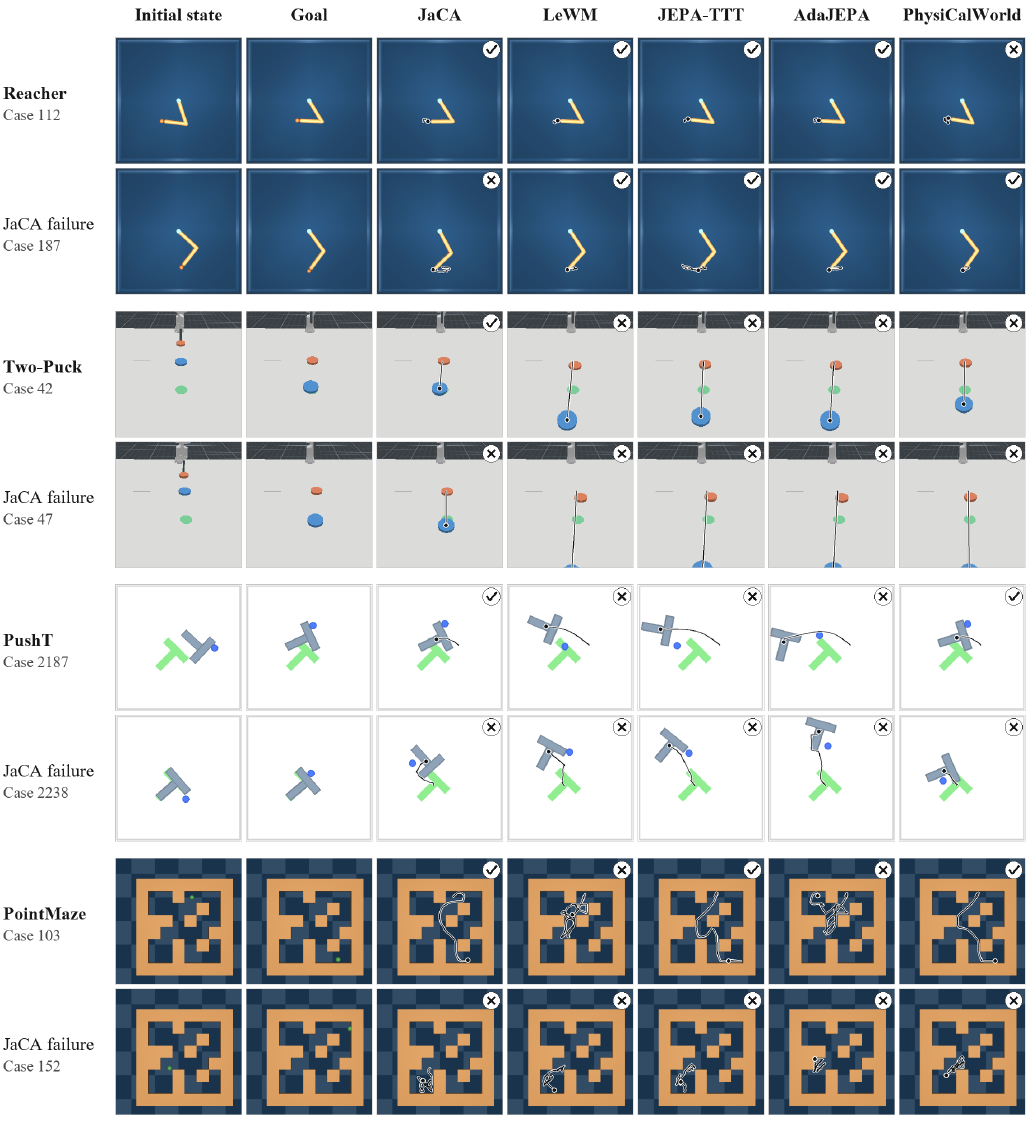}
\caption{\textbf{Executed trajectories on the four tasks.} Each task has two
rows: one case in which the methods differ and one in which JaCA fails. The
first two columns show the initial state and goal shared by all methods; the
remaining columns show each method's final executed frame with its executed
path overlaid (the Reacher fingertip, puck B, a fixed point on the T-block, or
the PointMaze particle), marked $\checkmark$ or $\times$ by the task's success
criterion. Adapted methods use $K=4$; LeWM is not adapted. For PointMaze, the
goal column shows the direct planning endpoint.}
\label{fig:c5-traj}
\end{figure*}

This section supplements main-paper Secs.~5.3--5.4. We report continued
refinement on Two-Puck (\cref{app:c5-budget}), test the robustness of
the planning advantage (\cref{app:c5-robust}), compare JaCA with a
training-matched baseline (\cref{app:c5-matched}), and explain why terminal error
and success rate rank the methods differently on Two-Puck
(\cref{app:c5-puck}). \Cref{fig:c5-traj} shows executed trajectories on all
four tasks.

\subsubsection{Continued Refinement on Two-Puck}
\label{app:c5-budget}

\paragraph{Setup.}
As in main-paper Fig.~8, we use 300 fixed queries and three support draws per
configuration, with nested support budgets. AR5 is computed in the shared LeWM
representation (\cref{app:c-protocol}).

\begin{figure}[!htb]
\centering
\includegraphics[width=\linewidth]{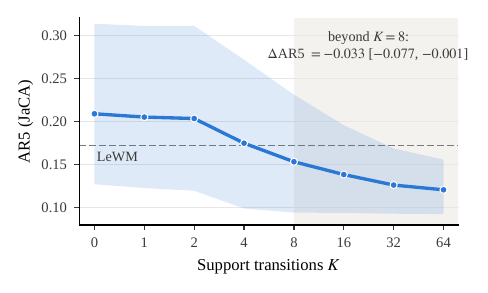}
\caption{\textbf{JaCA's AR5 against the number of support transitions on
Two-Puck.} Shading: 95\% intervals from resampling physical configurations
and support draws. The gray region marks $K>8$; the dashed line is LeWM.}
\label{fig:c5-budget}
\end{figure}

\paragraph{On Two-Puck, JaCA keeps improving well beyond eight transitions.}
As \cref{fig:c5-budget} shows, JaCA's AR5 falls from 0.209 at $K=0$ to 0.121
at $K=64$ and drops below LeWM from $K=8$ on. The paired difference from $K=8$
to $K=64$ is $-0.033$ [$-0.077$, $-0.001$]. The same closed-form aggregation
thus supports both rapid adaptation from a few interactions and continued
refinement as evidence accumulates.

\paragraph{Other methods.}
\Cref{tab:c5-budget} lists all methods. AdaJEPA stops improving after $K=16$,
and PhysiCalWorld is limited by its input length to $K\le8$. JEPA-TTT updates
the whole predictor for each support and attains lower five-step error, but
this does not lead to better action selection (\cref{app:c5-puck}).

\paragraph{Out of range, the true parameters do not help, but evidence does.}
The Two-Puck test configurations lie outside the training range, so the true
properties given to Known physics must also be extrapolated. Its error (0.223)
is higher even than that of LeWM (0.172), so $G_{\rm pred}$ has a negative
denominator and is not reported. JaCA instead reads the environment from its
own evidence: at $K=64$ its error is 30\% below LeWM and 46\% below Known
physics (\cref{tab:c5-budget}). The 96.6\% on Reacher in the main
paper comes from the same checkpoint: $(0.2073-0.0421)/(0.2073-0.0362)$.

\begin{table}[!htb]
\centering\small
\caption{\textbf{AR5 of all methods on Two-Puck.} LeWM and Known physics use no
support and reach 0.172 and 0.223. PhysiCalWorld has no context at $K=0$ and
is not listed there.}
\label{tab:c5-budget}
\footnotesize\setlength{\tabcolsep}{6pt}
\begin{tabular}{@{}rcccc@{}}
\toprule
$K$ & JaCA & JEPA-TTT & AdaJEPA & PhysiCalWorld\\
\midrule
0  & 0.209 & 0.172 & 0.172 & --\\
1  & 0.205 & 0.172 & 0.174 & 0.325\\
2  & 0.204 & 0.168 & 0.172 & 0.323\\
4  & 0.175 & 0.149 & 0.163 & 0.273\\
8  & 0.153 & 0.140 & 0.166 & 0.233\\
16 & 0.139 & 0.125 & 0.164 & --\\
32 & 0.126 & 0.114 & 0.164 & --\\
64 & 0.121 & 0.107 & 0.176 & --\\
\bottomrule
\end{tabular}
\end{table}

\subsubsection{Robustness of the Planning Results}
\label{app:c5-robust}

\paragraph{JaCA leads even against the best baseline of each task.}
The main paper compares against the single baseline with the highest mean
success rate. Here we use a stricter comparison: for every task and budget,
JaCA is compared with the method that has the highest success rate there,
using a paired bootstrap over the 300 goals (\cref{tab:c5-robust}). Averaged
over the four tasks, JaCA still leads by 6.2 [3.7, 8.7] points at $K=2$ and by
7.0 [4.4, 9.6] at $K=4$. Since the mean of the per-task best success rates is at
least the mean success rate of any single baseline, these values are lower
bounds on the margins of 7.9 and 9.6 points reported in the main paper.
Per task, the intervals lie above zero for Reacher and PointMaze at both
budgets and for Two-Puck at $K=4$; on PushT, PhysiCalWorld leads, as
main-paper Sec.~7 states and \cref{app:c6-pusht} analyzes. These intervals
resample goals; configuration-level intervals, which are wider, accompany
the controls in \cref{app:c5-matched}.

\begin{table}[!htb]
\centering\small
\caption{\textbf{Success-rate difference from the strongest baseline of each
task} (percentage points). Successes are given as JaCA\,/\,baseline; the
difference has a 95\% interval from paired bootstrap over the 300 goals.
Success counts are those of main-paper Tab.~1. PCW: PhysiCalWorld.}
\label{tab:c5-robust}
\footnotesize\setlength{\tabcolsep}{4pt}
\begin{tabular}{@{}lclcl@{}}
\toprule
Task & $K$ & Strongest baseline & Successes & \multicolumn{1}{c}{Difference}\\
\midrule
Reacher   & 2 & LeWM    & 290\,/\,232 & 19.3\ci{14.7, 24.3}\\
          & 4 & PCW     & 294\,/\,244 & 16.7\ci{12.7, 21.0}\\
Two-Puck  & 2 & AdaJEPA & 67\,/\,61   & 2.0\ci{$-$1.7, 5.7}\\
          & 4 & AdaJEPA & 87\,/\,65   & 7.3\ci{2.7, 12.0}\\
PushT     & 2 & PCW     & 128\,/\,138 & $-$3.3\ci{$-$9.0, 2.3}\\
          & 4 & PCW     & 122\,/\,147 & $-$8.3\ci{$-$13.7, $-$3.0}\\
PointMaze & 2 & AdaJEPA & 213\,/\,193 & 6.7\ci{0.7, 12.7}\\
          & 4 & LeWM    & 223\,/\,186 & 12.3\ci{6.3, 18.3}\\
\midrule
Mean      & 2 & per task & 698\,/\,624 & 6.2\ci{3.7, 8.7}\\
          & 4 & per task & 726\,/\,642 & 7.0\ci{4.4, 9.6}\\
\bottomrule
\end{tabular}
\end{table}

\subsubsection{A Training-Matched Baseline}
\label{app:c5-matched}

\paragraph{Setup.}
JaCA continues training from LeWM for ten epochs with a multi-step query
rollout loss, whereas LeWM and the adaptation baselines built on it are trained
for one-step prediction. To separate what inference adds, we train a
fixed-condition control with the same initialization, data, query rollout
loss, and update budget as JaCA (\cref{tab:a-config}), but with the condition
fixed at $c_0$ during both training and evaluation. We also evaluate the JaCA checkpoint
with a mismatched support, the four-transition support of the next test
configuration in sorted cyclic order, and plan with the Known physics
predictors of \cref{app:c-baselines}. All runs use the 300 frozen goals per task
of main-paper Tab.~1 with the same initial states, planner seeds, CEM
settings, and success criteria. Pooled intervals resample physical
configurations within each task 10,000 times, keeping goal pairs and
weighting tasks equally; $p$-values come from exact two-sided sign-flip tests
over the 40 configurations, obtained by enumerating the distribution of the
signed sum of the integer per-configuration differences in success counts.

\paragraph{Inference adds as much again as rollout training.}
The matched control is a strong baseline in its own right: averaged over the
four tasks it reaches 54.5\%, above PhysiCalWorld (50.9\%) and above the
strongest existing baseline of each task (53.5\%) (\cref{tab:c5-matched-sr}).
Rollout training lifts LeWM by 6.1 [3.5, 8.9] points, and inference from four
interactions adds a further 6.0 [1.8, 10.4] points on top ($p=0.024$,
\cref{tab:c5-matched-diff}).

\paragraph{The gain comes from evidence about the current environment.}
With the checkpoint fixed, replacing the support by one from another
configuration lowers success by 9.8 [4.9, 15.2] points ($p=0.003$), and by
28.0 points on Reacher (\cref{tab:c5-matched-diff}). The
improvement is therefore not a by-product of a better-trained predictor: JaCA
plans well because it reads the environment it is in.

\paragraph{Four interactions are worth knowing the physics.}
On the two tasks with a Known physics planner, JaCA with four transitions
matches a predictor given the true simulator parameters (98.0\% vs.\ 97.0\%
and 29.0\% vs.\ 27.7\%; pooled $+1.2$ [$-2.0$, 4.5]), without ever seeing a
physical label.

\begin{table}[!htb]
\centering\small
\caption{\textbf{Planning success (\%) with a training-matched baseline} on
the 300 goals per task of main-paper Tab.~1. Adapted methods use $K=4$.
$^\dagger$PhysiCalWorld, AdaJEPA, PhysiCalWorld, and LeWM, respectively.}
\label{tab:c5-matched-sr}
\footnotesize\setlength{\tabcolsep}{2.5pt}
\begin{tabular}{@{}lccccc@{}}
\toprule
Method & Reacher & Two-Puck & PushT & PointMaze & Mean\\
\midrule
LeWM                         & 77.3 & 19.7 & 34.7 & 62.0 & 48.4\\
PhysiCalWorld                & 81.3 & 11.7 & 49.0 & 61.7 & 50.9\\
Best existing$^\dagger$ & 81.3 & 21.7 & 49.0 & 62.0 & 53.5\\
Fixed-cond.\ control & 79.3 & 23.7 & 43.3 & 71.7 & 54.5\\
JaCA, mismatched & 70.0 & 22.0 & 41.7 & 69.0 & 50.7\\
JaCA                         & 98.0 & 29.0 & 40.7 & 74.3 & 60.5\\
Known physics                & 97.0 & 27.7 & --   & --   & --\\
\bottomrule
\end{tabular}
\end{table}

\begin{table*}[t]
\centering\small
\caption{\textbf{Paired success-rate differences} (percentage points) for the
comparisons of \cref{app:c5-matched}. Per-task intervals resample the 10
physical configurations of each task; pooled intervals and $p$-values are
described in the text. The pooled Known physics comparison uses Reacher and
Two-Puck only.}
\label{tab:c5-matched-diff}
\setlength{\tabcolsep}{5pt}
\begin{tabular}{@{}lccccc c@{}}
\toprule
Comparison & Reacher & Two-Puck & PushT & PointMaze & Pooled & $p$\\
\midrule
JaCA $-$ LeWM & $+20.7$\ci{8.7, 34.3} & $+9.3$\ci{1.7, 17.3} & $+6.0$\ci{$-$2.7, 14.3} & $+12.3$\ci{6.0, 19.0} & $+12.1$\ci{7.6, 16.8} & $<10^{-4}$\\
Control $-$ LeWM & $+2.0$\ci{$-$1.0, 4.7} & $+4.0$\ci{$-$0.7, 9.3} & $+8.7$\ci{1.7, 16.7} & $+9.7$\ci{4.7, 15.3} & $+6.1$\ci{3.5, 8.9} & $1.1\times10^{-4}$\\
JaCA $-$ control & $+18.7$\ci{7.7, 31.3} & $+5.3$\ci{$-$2.3, 14.0} & $-2.7$\ci{$-$7.3, 2.0} & $+2.7$\ci{$-$6.3, 10.0} & $+6.0$\ci{1.8, 10.4} & 0.024\\
Correct $-$ mismatched support & $+28.0$\ci{16.0, 40.3} & $+7.0$\ci{$-$0.3, 15.0} & $-1.0$\ci{$-$3.3, 1.7} & $+5.3$\ci{$-$8.0, 20.7} & $+9.8$\ci{4.9, 15.2} & 0.003\\
JaCA $-$ Known physics & $+1.0$\ci{$-$1.3, 3.0} & $+1.3$\ci{$-$4.7, 7.7} & -- & -- & $+1.2$\ci{$-$2.0, 4.5} & 0.59\\
\bottomrule
\end{tabular}
\end{table*}

\subsubsection{Two-Puck: Terminal Error and Success Rate}
\label{app:c5-puck}

\begin{figure}[!htb]
\centering
\includegraphics[width=\linewidth]{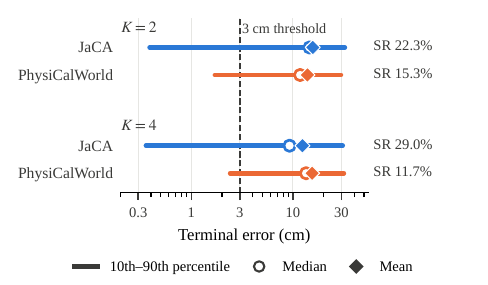}
\caption{\textbf{Terminal-error distribution on Two-Puck} (300 goals per
row). Lines span the 10th to 90th percentiles; the dashed line marks the
3\,cm success threshold, and the right column gives the success rate.}
\label{fig:c5-terminal}
\end{figure}

\paragraph{The two rankings differ because the error distributions differ in
shape.}
At $K=2$, PhysiCalWorld has a lower mean terminal error than JaCA (13.89 vs.\
15.67\,cm) and a lower median (11.76 vs.\ 14.56\,cm), yet its success rate is
lower (15.3\% vs.\ 22.3\%). \Cref{fig:c5-terminal} shows why: JaCA's error
distribution extends much further below the 3\,cm threshold, with a 10th
percentile of 0.39\,cm against 1.70\,cm. JaCA thus produces more near-exact
hits, whereas PhysiCalWorld more often lands at an intermediate distance. At
$K=4$, JaCA is better on every statistic: a median of 9.26 vs.\ 13.47\,cm, a
mean of 12.39 vs.\ 15.44\,cm, and a success rate of 29.0\% vs.\ 11.7\%.

\paragraph{PhysiCalWorld has larger long-horizon prediction error.}
PhysiCalWorld is trained with a three-frame history and one-step supervision,
without a direct objective for multi-step autoregressive prediction. Aligned
at the first collision, the autoregressive error of both models rises quickly
afterward; five steps after the collision, PhysiCalWorld's error exceeds
JaCA's (0.93 vs.\ 0.64 at $K=2$ and 0.69 vs.\ 0.38 at $K=4$). Planning a shot
requires predicting the trajectory after the collision, so this error directly
affects how candidate shots are scored. The terminal distribution above
in \cref{fig:c5-terminal} reflects this: PhysiCalWorld's shots mostly land
at an intermediate distance, and few hit the target precisely.

\paragraph{Lower prediction error does not mean better action selection.}
In a common-candidate diagnosis, each goal selects among the same 16 real
shots. The shots chosen by JEPA-TTT and by JaCA both succeed 33 times, but
JaCA's selection regret is lower by 0.87\,cm [0.17, 1.46]. The lower five-step
error of JEPA-TTT (\cref{tab:c5-budget}) does not translate into better action
selection.

\paragraph{The case in main-paper Fig.~7.}
\Cref{tab:c5-fig7} lists the values shown in main-paper Fig.~7. JaCA is the
only method whose executed shot succeeds, and its same-action prediction has
the lowest latent error.

\begin{table}[!htb]
\centering\small
\caption{\textbf{Values for the case in main-paper Fig.~7.} Adapted models use
$K=8$ and LeWM uses $K=0$. Dist.\ err.: final distance of the blue puck from
its goal after executing each method's own plan. Latent MSE: error of the
same-action prediction against the true encoding. $^\dagger$Computed in
PhysiCalWorld's native space and not comparable with the other rows.}
\label{tab:c5-fig7}
\footnotesize\setlength{\tabcolsep}{4pt}
\begin{tabular}{@{}lccc@{}}
\toprule
Method & Dist.\ err.\ (cm) & Success & Latent MSE\\
\midrule
JaCA          & 2.87  & yes & 0.847\\
LeWM          & 27.19 & no  & 2.412\\
JEPA-TTT      & 31.47 & no  & 3.191\\
AdaJEPA       & 27.56 & no  & 3.497\\
PhysiCalWorld & 18.29 & no  & 3.835$^\dagger$\\
\bottomrule
\end{tabular}
\end{table}

\subsection{Analysis of Limitations}
\label{app:c6}
This section supplements the limitations in main-paper Sec.~7. We
analyze the failure on PushT (\cref{app:c6-pusht}), behavior when physical
parameters leave the training range (\cref{app:c6-ood}), and computational
cost (\cref{app:c6-cost}).

\subsubsection{Diagnosing the Gap on PushT}
\label{app:c6-pusht}

\paragraph{The drop from $K=2$ to $K=4$ is not significant.}
In main-paper Tab.~1, JaCA's successes on PushT go from 128/300 at $K=2$ to
122/300 at $K=4$, a goal-paired difference of $-2.0$ [$-6.0$, 2.0] points,
statistically indistinguishable from zero.

\paragraph{Errors concentrate in contact and rotation.}
We stratify the 300 queries by their first transition: whether the pusher
touches the T-block, and whether the block rotates (peak angular speed of at
least $10^\circ$/s). At both budgets, JaCA's AR5 on contact queries is about
three times that on no-contact queries, and the gap between rotating and
non-rotating queries is similar (\cref{tab:c6-strata}). This supports the
main paper's view that contact nonlinearities contribute to the gap on PushT.

\begin{table}[!htb]
\centering\small
\caption{\textbf{JaCA's AR5 on PushT by query type.} Groups are defined by
the first transition of each query; the number of queries is in parentheses.}
\label{tab:c6-strata}
\footnotesize\setlength{\tabcolsep}{5pt}
\begin{tabular}{@{}ccccc@{}}
\toprule
$K$ & \begin{tabular}[c]{@{}c@{}}No contact\\(145)\end{tabular} &
\begin{tabular}[c]{@{}c@{}}Contact\\(155)\end{tabular} &
\begin{tabular}[c]{@{}c@{}}No rotation\\(221)\end{tabular} &
\begin{tabular}[c]{@{}c@{}}Rotation\\(79)\end{tabular}\\
\midrule
2 & 0.0189 & 0.0581 & 0.0246 & 0.0799\\
4 & 0.0175 & 0.0546 & 0.0228 & 0.0755\\
\bottomrule
\end{tabular}
\end{table}

\paragraph{At small budgets, the support carries little contact evidence.}
Of the 1,500 query transitions, 834 involve contact and 468 involve rotation.
In contrast, none of the 20 support transitions at $K=2$ involves contact or
rotation, and only 12 and 7 of the 40 at $K=4$ do. At small budgets, the
inferred condition thus receives almost no information about contact
properties. This is the case described in the main paper, where
insufficiently informative interactions leave some condition directions
unresolved.

\paragraph{Relinearization does not remove this error.}
One or two additional relinearizations after the closed-form estimate change
AR5 on PushT by at most 0.00002, so the remaining error does not stem from
linearizing the condition.

\begin{table*}[t]
\centering\small
\caption{\textbf{Decoded-image metrics on Reacher inside and outside the
training range.} Each column has 225 queries. ``+1'' denotes one additional
relinearization. JEPA-TTT and AdaJEPA coincide with LeWM at $K=0$ and are not
repeated.}
\label{tab:c6-ood}
\setlength{\tabcolsep}{6pt}
\begin{tabular}{@{}lc ccc ccc@{}}
\toprule
& & \multicolumn{3}{c}{In range} & \multicolumn{3}{c}{Out of range}\\
\cmidrule(lr){3-5}\cmidrule(l){6-8}
Method & $K$ & MSE\,$\downarrow$ & LPIPS\,$\downarrow$ & mIoU\,$\uparrow$ &
MSE\,$\downarrow$ & LPIPS\,$\downarrow$ & mIoU\,$\uparrow$\\
\midrule
JaCA          & 0    & 0.0104 & 0.041 & 0.588 & 0.0151 & 0.069 & 0.472\\
              & 4    & 0.0062 & 0.028 & 0.711 & 0.0095 & 0.047 & 0.620\\
              & 4\,+1& 0.0062 & 0.028 & 0.711 & 0.0091 & 0.046 & 0.634\\
              & 8    & 0.0056 & 0.026 & 0.730 & 0.0088 & 0.045 & 0.644\\
              & 8\,+1& 0.0055 & 0.026 & 0.732 & 0.0081 & 0.043 & 0.664\\
\midrule
LeWM          & 0    & 0.0100 & 0.040 & 0.601 & 0.0144 & 0.065 & 0.491\\
JEPA-TTT      & 4    & 0.0102 & 0.041 & 0.597 & 0.0142 & 0.064 & 0.495\\
              & 8    & 0.0100 & 0.040 & 0.602 & 0.0137 & 0.062 & 0.507\\
AdaJEPA       & 4    & 0.0107 & 0.043 & 0.584 & 0.0146 & 0.066 & 0.486\\
              & 8    & 0.0108 & 0.044 & 0.578 & 0.0146 & 0.066 & 0.488\\
PhysiCalWorld & 0    & 0.0129 & 0.117 & 0.451 & 0.0145 & 0.130 & 0.410\\
              & 4    & 0.0092 & 0.041 & 0.621 & 0.0122 & 0.058 & 0.545\\
              & 8    & 0.0081 & 0.037 & 0.653 & 0.0112 & 0.053 & 0.575\\
\bottomrule
\end{tabular}
\end{table*}

\begin{table*}[t]
\centering\small
\caption{\textbf{Parameters and test-time cost on Reacher.} Evidence
accumulates one transition at a time during a rollout: JaCA updates
incrementally by the recursive form, while JEPA-TTT and AdaJEPA re-adapt on the
entire support each time, following the protocol of \cref{app:c-baselines}.
Times are medians of 100 runs after 10 warm-up runs on an NVIDIA A800;
per-transition and cumulative times are derived from the measurements at
$K=4$, 16, and 64. CEM
replanning uses 5 steps, 300 candidates, and 30 iterations, excluding
environment execution.}
\label{tab:c6-cost}
\setlength{\tabcolsep}{5pt}
\begin{tabular}{@{}lccccc@{}}
\toprule
Method & \begin{tabular}[c]{@{}c@{}}Parameters\\(total / test-time)\end{tabular} &
\begin{tabular}[c]{@{}c@{}}First adaptation, $K=4$\\(ms / MiB)\end{tabular} &
\begin{tabular}[c]{@{}c@{}}Per new\\transition (ms)\end{tabular} &
\begin{tabular}[c]{@{}c@{}}Total up to\\$K=64$ (s)\end{tabular} &
\begin{tabular}[c]{@{}c@{}}CEM replanning\\(ms / MiB)\end{tabular}\\
\midrule
JaCA ($p=4$)  & 18.04\,M / 0     & 166 / 116 & 21 & 1.4 & --\\
JaCA ($p=8$)  & 18.04\,M / 0     & 168 / 116 & 21 & 1.4 & 1112 / 126\\
JaCA ($p=16$) & 18.04\,M / 0     & 167 / 116 & 21 & 1.4 & --\\
LeWM          & 18.03\,M / 0     & --        & -- & --  & 1111 / 127\\
JEPA-TTT      & 18.03\,M / 11.74\,M & 124 / 363 & 125--130 & 7.7 & 1116 / 206\\
AdaJEPA       & 18.03\,M / 2.60\,M  & 52 / 178  & ${\approx}13K$ & 27.8 & 1100 / 170\\
PhysiCalWorld & 42.13\,M / 0     & 7 / 225   & n/a & -- & 1559 / 336\\
\bottomrule
\end{tabular}
\end{table*}

\begin{table*}[t]
\centering\small
\caption{\textbf{Planning and prediction on the PhysiCalWorld release suite.}
SR is the planning success rate over 75 goals (\%). Err.\ is the mean terminal
error, in pixels for PushT, radians for Reacher, and meters for BeerPong and
FetchSlide. MSE is the mean pixel error over five-step fixed-action windows
($\times10^{-3}$). Bold marks the best value in each column.}
\label{tab:c7-release}
\setlength{\tabcolsep}{4pt}
\begin{tabular}{@{}l ccc ccc ccc ccc@{}}
\toprule
& \multicolumn{3}{c}{PushT} & \multicolumn{3}{c}{Reacher} &
\multicolumn{3}{c}{BeerPong} & \multicolumn{3}{c}{FetchSlide}\\
\cmidrule(lr){2-4}\cmidrule(lr){5-7}\cmidrule(lr){8-10}\cmidrule(l){11-13}
Method & SR\,$\uparrow$ & Err.\,$\downarrow$ & MSE\,$\downarrow$ &
SR\,$\uparrow$ & Err.\,$\downarrow$ & MSE\,$\downarrow$ &
SR\,$\uparrow$ & Err.\,$\downarrow$ & MSE\,$\downarrow$ &
SR\,$\uparrow$ & Err.\,$\downarrow$ & MSE\,$\downarrow$\\
\midrule
JaCA          & 50.7 & 44.45 & 3.77 & \textbf{100.0} & \textbf{0.045} & \textbf{7.12} & 85.3 & 0.106 & 1.28 & \textbf{28.0} & \textbf{0.063} & 1.18\\
LeWM          & 50.7 & 67.01 & 4.13 & 92.0 & 0.149 & 9.61 & 64.0 & 0.279 & 1.55 & 17.3 & 0.094 & 1.76\\
JEPA-TTT      & 50.7 & 39.14 & 4.40 & 88.0 & 0.149 & 9.40 & 42.7 & 0.377 & 1.67 & 14.7 & 0.094 & 1.89\\
AdaJEPA       & 54.7 & \textbf{36.67} & 5.22 & 88.0 & 0.173 & 9.96 & 66.7 & 0.259 & 2.10 & 20.0 & 0.083 & 2.14\\
PhysiCalWorld & \textbf{62.7} & 38.94 & \textbf{2.68} & 92.0 & 0.079 & 7.72 & \textbf{89.3} & \textbf{0.089} & \textbf{1.08} & 25.3 & 0.070 & \textbf{1.05}\\
\bottomrule
\end{tabular}
\end{table*}

\paragraph{The gap to PhysiCalWorld comes from ranking predicted outcomes.}
In a fixed-candidate diagnosis at $K=8$, the 300 initial states share the same
49 candidate actions. Ranking the candidates by the cost of the predicted
endpoint, the Spearman correlation with the true outcome is 0.635 for JaCA and
0.748 for PhysiCalWorld, with a paired difference interval of [$-0.156$,
$-0.070$]. Selecting by each model's predicted endpoint yields 96 and 103
successes; replacing the predicted endpoint with the encoding of the true
simulated endpoint yields 162 and 160. Because initial states, candidates,
and goals are fixed, this comparison shows that the gap on PushT lies mainly in
how predicted outcomes are ranked, not in search or endpoint scoring.

Taken together, these diagnostics locate the PushT gap in the evidence rather
than in the solver: short supports rarely contain contact, relinearization
changes nothing, and the deficit appears in the predicted outcomes of
contact-rich actions. This is the regime that main-paper Sec.~7 identifies,
in which insufficiently informative interactions leave condition directions
unresolved.

\subsubsection{Physical Parameters Outside the Training Range}
\label{app:c6-ood}

\paragraph{Setup.}
We use the Reacher task of the PhysiCalWorld release suite (\cref{app:c7}),
whose models are trained on joint damping in [0.005, 0.020]; this range differs
from that of our Reacher (\cref{tab:c-tasks}). Its six damping bins lie three
inside and three outside this range, each with 75 queries. Metrics are computed between the true images and the images
decoded from model predictions.

\paragraph{JaCA is best both inside and outside the training range.}
All methods degrade outside the training range, where pixel MSE rises by
about 40\% (\cref{tab:c6-ood}), and JaCA stays on top: at $K=4$, its
out-of-range MSE is 0.0095, 34\% below LeWM
(0.0144) and 22\% below PhysiCalWorld (0.0122), and LPIPS and foreground mIoU
give the same ranking. Without support, JaCA is on par with LeWM.

\paragraph{Outside the training range, relinearization brings a small gain.}
One additional relinearization lowers the out-of-range MSE from 0.0095 to
0.0091 at $K=4$ and from 0.0088 to 0.0081 at $K=8$, while the in-range values
are essentially unchanged. The farther the true condition lies from $c_0$, the
larger the linearization error, in line with the main paper's statement that
strong nonlinearities can bias the estimate. Two-Puck behaves differently:
there, the out-of-distribution error stems mainly from the prior, and
relinearization brings no gain (\cref{app:c4-ablation}).

\subsubsection{Computational Cost}
\label{app:c6-cost}

\paragraph{At test time, JaCA updates only the condition state.}
Given evidence, JaCA updates only the condition and its precision matrix,
$p+p(p+1)/2$ numbers in total (44 for $p=8$), and changes no network weights.
JEPA-TTT and AdaJEPA, by contrast, rewrite 11.74\,M and 2.60\,M parameters
for every support (\cref{tab:c6-cost}).
With diagonal $W_i$, each transition requires the Jacobian with respect to the
$p$ condition coordinates and is added to the normal equations at cost
$O(dp^2)$; the solve costs $O(p^3)$.

\paragraph{When evidence arrives one transition at a time, JaCA's cost per step
is constant.}
JaCA naturally handles streaming evidence. By the recursive form
(\cref{eq:b-rec}), a new transition requires only its
Jacobian, an update of $\Lambda_K$ and $b_K$, and a new solve, and the result
equals that of processing all evidence at once. During a rollout, each step
therefore costs JaCA about 21\,ms regardless of how much evidence has
accumulated, less than 2\% of one CEM replanning step of about 1.1\,s
(\cref{tab:c6-cost}). JEPA-TTT and AdaJEPA instead re-adapt on the entire
support each time: JEPA-TTT takes about 125\,ms per update, and the cost of
AdaJEPA grows linearly with $K$. Accumulating 64 transitions takes about
1.4\,s, 7.7\,s, and 27.8\,s in total for the three methods: JaCA is 5.5 and
20 times faster, and its first adaptation needs the least memory of all
adaptive methods (116\,MiB). PhysiCalWorld accepts at most 12 input positions and
cannot keep accumulating evidence.

\paragraph{The condition dimension does not drive the cost.}
As $p$ grows from 4 to 16, time and memory per step remain nearly unchanged
(\cref{tab:c6-cost}). The cost concern raised in main-paper Sec.~7 does not
materialize for $p\le16$.

\paragraph{Training through inference adds about 60\% to the cost of a
training step.}
The computation graph must retain the mixed derivatives returned to the
predictor through the closed-form condition. One update of Full takes 438\,ms,
against 274\,ms for Stop-gradient, with peak memory of 1,884\,MiB and
1,707\,MiB.

\subsection{Evaluation on the PhysiCalWorld Benchmark}
\label{app:c7}
The four tasks of the main paper are our own. We now move to a benchmark
built by others and compare all five methods on the evaluation suite released
with PhysiCalWorld, our strongest baseline, using its released models.

\paragraph{Setup.}
The released suite contains four tasks. PushT and Reacher are the released
versions of the tasks with the same names in the main paper; in BeerPong a ball
must be thrown into a target cup; in FetchSlide an object must be pushed so
that it slides to a target position on the table. LeWM and PhysiCalWorld use
the released models, and JaCA, JEPA-TTT, and AdaJEPA follow the released input
format and planning conventions. Each adapted method uses the adaptation
budget prescribed by the released tasks rather than the $K=2,4$ of the main
paper. For planning, each task
has 75 goals and success follows the released criteria. Terminal error is the
joint position distance of the pusher and the T-block for PushT, the joint-angle
error for Reacher, and the end-effector geometric distance defined by the suite
for BeerPong and FetchSlide. For prediction, each task uses 75 five-step
fixed-action windows, and we report the mean five-step pixel MSE.

\paragraph{JaCA carries over to PhysiCalWorld's own benchmark.}
With no change to the method, JaCA plans best on two of the four tasks and
second-best on a third. It attains the highest success rate on
Reacher and FetchSlide (100\% and
28.0\%), together with the lowest terminal error (\cref{tab:c7-release}); on
Reacher it solves every goal and cuts the terminal error of PhysiCalWorld by
43\%. On BeerPong, its success rate is second only to PhysiCalWorld (85.3\%
vs.\ 89.3\%). On PushT, PhysiCalWorld has the highest success rate (62.7\%),
and JaCA ties with LeWM and JEPA-TTT (50.7\%), the same pattern as on our
PushT; \cref{app:c6-pusht} traces it to prediction during contact and to how
the outcomes of candidate actions are ranked.

\paragraph{JaCA predicts best among LeWM-based methods on every task.}
Compared with LeWM and the two adaptation methods built on it, JaCA has the
lowest five-step error on all four tasks; on FetchSlide it is 37\% below
JEPA-TTT and 45\% below AdaJEPA. PhysiCalWorld, which was designed for this
suite and trains its own encoder, has the lowest error on PushT, BeerPong, and
FetchSlide, yet on Reacher JaCA's error is lower still ($7.12$ vs.\
$7.72\times10^{-3}$).

\end{document}